\RequirePackage{fix-cm}
\documentclass{article}

\usepackage[T1]{fontenc}
\usepackage[protrusion=false,expansion=false]{microtype}
\usepackage{graphicx}
\usepackage{subcaption}
\usepackage{booktabs}
\usepackage{hyperref}

\usepackage[preprint]{icml2027}

\usepackage{amsmath}
\usepackage{amssymb}
\usepackage{mathtools}
\usepackage{amsthm}
\usepackage[capitalize,noabbrev]{cleveref}
\usepackage{pifont}
\usepackage{array}
\usepackage{tabularx}
\usepackage{multirow}
\usepackage{makecell}
\usepackage{colortbl}
\usepackage{enumitem}
\usepackage{upquote}
\usepackage{listings}
\usepackage{multicol}
\usepackage[skins,breakable,listings]{tcolorbox}

\definecolor{slBlueBg}{HTML}{EEF4FA}
\definecolor{slBlueTint}{HTML}{E1EDF7}
\definecolor{slBlueAcc}{HTML}{3B74A6}
\definecolor{slBlueInk}{HTML}{163A59}

\definecolor{slJadeBg}{HTML}{ECF8F2}
\definecolor{slJadeTint}{HTML}{D8F1E5}
\definecolor{slJadeAcc}{HTML}{1D8060}
\definecolor{slJadeInk}{HTML}{0E4433}

\definecolor{slCoralBg}{HTML}{FDF3EB}
\definecolor{slCoralTint}{HTML}{FDE6D4}
\definecolor{slCoralAcc}{HTML}{D46F4D}
\definecolor{slCoralInk}{HTML}{7A321C}

\definecolor{slSlateBg}{HTML}{F5F7FA}
\definecolor{slRule}{HTML}{D4DEE8}
\definecolor{slRoseMuted}{HTML}{C25B5B}
\definecolor{slGrayMuted}{HTML}{64748B}

\definecolor{tblStageOne}{HTML}{F4FAF7}
\definecolor{tblStageTwo}{HTML}{E5F3EC}
\definecolor{tblPosLo}{HTML}{F0F8F4}
\definecolor{tblPosMid}{HTML}{D8EFE3}
\definecolor{tblPosHi}{HTML}{BEE3D1}
\definecolor{tblNegLo}{HTML}{FDF4EE}
\definecolor{tblNegMid}{HTML}{FAE0CE}
\definecolor{tblNegHi}{HTML}{F3C5AA}
\definecolor{tblRuleHair}{HTML}{CBD5E1}

\newcommand{\cmark}{\textcolor{slJadeAcc}{\ding{51}}}
\newcommand{\xmark}{\textcolor{slRoseMuted}{\ding{55}}}

\newcommand{\fldmark}[1]{\textcolor{#1}{\ding{82}}}
\newcommand{\taskmark}[1]{\textcolor{#1}{\ding{72}}}

\newcommand{\fieldblue}[1]{\textcolor{slBlueInk}{\textbf{\emph{#1}}}}
\newcommand{\fieldjade}[1]{\textcolor{slJadeInk}{\textbf{\emph{#1}}}}
\newcommand{\fieldcoral}[1]{\textcolor{slCoralInk}{\textbf{\emph{#1}}}}

\newcommand{\hlstageone}{\rowcolor{tblStageOne}}
\newcommand{\hlstagetwo}{\rowcolor{tblStageTwo}}

\newcommand{\cposA}{\cellcolor{tblPosLo}}
\newcommand{\cposB}{\cellcolor{tblPosMid}}
\newcommand{\cposC}{\cellcolor{tblPosHi}}
\newcommand{\cposAr}{\cellcolor{tblPosLo}}
\newcommand{\cposCr}{\cellcolor{tblPosHi}}
\newcommand{\cnegA}{\cellcolor{tblNegLo}}
\newcommand{\cnegB}{\cellcolor{tblNegMid}}
\newcommand{\cnegC}{\cellcolor{tblNegHi}}
\newcommand{\cnegAr}{\cellcolor{tblNegLo}}
\newcommand{\cnegBr}{\cellcolor{tblNegMid}}
\newcommand{\cnegCr}{\cellcolor{tblNegHi}}
\newcommand{\tblhdr}[1]{\textbf{#1}}

\newcommand{\tblsub}[1]{\textcolor{black!78}{#1}}
\newcommand{\ts}{\rlap{\textsuperscript{$*$}}}
\newcommand{\tmid}{\arrayrulecolor{tblRuleHair}\specialrule{0.35pt}{0pt}{0pt}\arrayrulecolor{black}}
\newcommand{\tmidpad}{\arrayrulecolor{tblRuleHair}\specialrule{0.35pt}{2.2pt}{2.2pt}\arrayrulecolor{black}}
\newcommand{\tblflush}{%
  \setlength{\aboverulesep}{0pt}%
  \setlength{\belowrulesep}{0pt}%
  \setlength{\extrarowheight}{1.4pt}%
}
\newcommand{\tblclean}{%
  \setlength{\aboverulesep}{0.38ex}%
  \setlength{\belowrulesep}{0.42ex}%
  \setlength{\extrarowheight}{0.6pt}%
}
\newcommand{\scopetag}[2]{\textcolor{#1}{\textsc{\bfseries #2}}}
\newcommand{\sw}[1]{{\setlength{\fboxsep}{0pt}\setlength{\fboxrule}{0.3pt}\raisebox{-0.06ex}{\fcolorbox{black!28}{#1}{\rule{0pt}{0.54em}\rule{0.62em}{0pt}}}}}
\newcommand{\swramp}[3]{{\setlength{\fboxsep}{0pt}\setlength{\fboxrule}{0.3pt}\raisebox{-0.06ex}{\fcolorbox{black!28}{#1}{\rule{0pt}{0.54em}\rule{0.46em}{0pt}}\hspace{-0.3pt}\fcolorbox{black!28}{#2}{\rule{0pt}{0.54em}\rule{0.46em}{0pt}}\hspace{-0.3pt}\fcolorbox{black!28}{#3}{\rule{0pt}{0.54em}\rule{0.46em}{0pt}}}}}
\newcommand{\mlogo}[1]{\raisebox{-0.18ex}{\includegraphics[height=0.92em]{assets/logos/#1.pdf}}\,}

\renewcommand{\topfraction}{0.80}
\renewcommand{\bottomfraction}{0.45}
\renewcommand{\textfraction}{0.14}

\newcolumntype{L}[1]{>{\raggedright\arraybackslash}p{#1}}
\newcolumntype{Y}{>{\raggedright\arraybackslash}X}

\newlist{contriblist}{itemize}{1}
\ifdefined\ispreprint
\setlist[contriblist]{%
  leftmargin=1.05em,
  labelsep=0.4em,
  itemsep=1.6pt,
  topsep=2.1pt,
  parsep=0pt,
  partopsep=0pt
}
\else
\setlist[contriblist]{%
  leftmargin=1.05em,
  labelsep=0.4em,
  itemsep=1.2pt,
  topsep=1.5pt,
  parsep=0pt,
  partopsep=0pt
}
\fi

\newtcolorbox{corequestion}{%
  blanker,
  breakable,
  borderline west={1.6pt}{0pt}{slBlueAcc},
  left=8.5pt,
  right=0pt,
  top=1pt,
  bottom=1pt,
  before skip=\ifdefined\ispreprint 6.5pt\else 4.5pt\fi,
  after skip=\ifdefined\ispreprint 7pt\else 5pt\fi,
  fontupper=\color{slBlueInk}\itshape
}

\newcommand{\projectpagebadge}[2]{%
  \par\vskip 0.06in%
  \centerline{%
    \tcbox[%
      on line,%
      arc=7.5pt,%
      colback=slBlueBg!55!white,%
      colframe=slBlueAcc!28!white,%
      boxrule=0.45pt,%
      left=9pt, right=9pt, top=2.2pt, bottom=2.2pt,%
      boxsep=0pt%
    ]{\href{#1}{%
      \raisebox{0.06ex}{\textcolor{slCoralAcc}{\scriptsize$\bullet$}}\hspace{0.50em}%
      {\fontfamily{qag}\fontsize{8.0pt}{9pt}\selectfont\textcolor{slBlueInk}{#2}}%
      \hspace{0.38em}{\scriptsize\textcolor{slBlueAcc}{$\nearrow$}}%
    }}%
  }%
  \vskip 0.11in%
}

\newtcolorbox{taskcard}[2]{%
  enhanced,
  colback=#1!55!white,
  colframe=white,
  boxrule=0pt,
  frame hidden,
  borderline west={1.8pt}{0pt}{#2},
  sharp corners,
  left=6.5pt,
  right=5pt,
  top=\ifdefined\ispreprint 4pt\else 3.2pt\fi,
  bottom=\ifdefined\ispreprint 4pt\else 3.2pt\fi,
  boxsep=0pt,
  before skip=\ifdefined\ispreprint 4.5pt\else 3.2pt\fi,
  after skip=\ifdefined\ispreprint 4.5pt\else 3.2pt\fi,
  fontupper=\small
}

\newtcblisting{promptbox}[2][slBlueAcc]{%
  enhanced,
  breakable,
  listing only,
  frame hidden,
  colback=white,
  colbacktitle=white,
  colframe=white,
  boxrule=0pt,
  sharp corners,
  borderline north={0.75pt}{0pt}{black!78},
  borderline south={0.55pt}{0pt}{black!65},
  titlerule=0.35pt,
  titlerule style={black!22},
  title={\textbf{#2}},
  coltitle=black!90,
  fonttitle=\footnotesize,
  left=2pt,
  right=2pt,
  top=4pt,
  bottom=4pt,
  toptitle=3.2pt,
  bottomtitle=2.4pt,
  before skip=5.5pt,
  after skip=6pt,
  listing options={
    basicstyle=\ttfamily\fontsize{7.5pt}{8.9pt}\selectfont\color{black!86},
    breaklines=true,
    breakatwhitespace=true,
    breakindent=0pt,
    aboveskip=0pt,
    belowskip=0pt,
    columns=flexible,
    keepspaces=true,
    showstringspaces=false,
    upquote=true
  }
}

\newcommand{\algphase}[3]{%
  \item[]\vspace{1.5pt}\hspace*{-\leftmargin}%
  \colorbox{#1}{\parbox{\dimexpr\linewidth+\leftmargin-2\fboxsep\relax}{%
    \scriptsize\bfseries\textcolor{#2}{\ding{228}\hspace{0.35em}#3}}}%
  \vspace{1pt}%
}
\newcommand{\algphaseblue}[1]{\algphase{slBlueBg}{slBlueInk}{#1}}
\newcommand{\algphasejade}[1]{\algphase{slJadeBg}{slJadeInk}{#1}}
\newcommand{\algphasecoral}[1]{\algphase{slCoralBg}{slCoralInk}{#1}}
\newcommand{\algpill}[3]{{\setlength{\fboxsep}{1.2pt}\colorbox{#1}{\textcolor{#2}{\textbf{#3}}}}}
\newcommand{\pillblue}[1]{\algpill{slBlueBg}{slBlueInk}{#1}}
\newcommand{\pilljade}[1]{\algpill{slJadeBg}{slJadeInk}{#1}}
\newcommand{\pillcoral}[1]{\algpill{slCoralBg}{slCoralInk}{#1}}
\newcommand{\algcmt}[1]{\hfill\textcolor{slGrayMuted}{\scriptsize$\triangleright$\,#1}}

\newtcolorbox{takeawaybox}[1][Finding]{%
  enhanced,
  colback=slJadeBg!65!white,
  colframe=white,
  boxrule=0pt,
  frame hidden,
  borderline north={1.1pt}{0pt}{slJadeAcc},
  borderline south={0.45pt}{0pt}{slJadeAcc!35!white},
  sharp corners,
  left=4.5pt,
  right=4.5pt,
  top=3.5pt,
  bottom=3.5pt,
  boxsep=0pt,
  before skip=4.5pt,
  after skip=5.5pt,
  fontupper=\small,
  before upper={\noindent\textcolor{slJadeInk}{\textbf{\ding{228}\hspace{0.35em}#1.}}\hspace{0.4em}}
}

\newtcolorbox{limitbox}[1][Error Note]{%
  enhanced,
  colback=slCoralBg!70!white,
  colframe=white,
  boxrule=0pt,
  frame hidden,
  borderline north={1.2pt}{0pt}{slCoralAcc},
  borderline south={0.45pt}{0pt}{slCoralAcc!35!white},
  sharp corners,
  left=5pt,
  right=5pt,
  top=5pt,
  bottom=5pt,
  boxsep=0pt,
  before skip=6pt,
  after skip=6pt,
  fontupper=\small,
  before upper={\noindent\textcolor{slCoralInk}{\textbf{\ding{228}\hspace{0.35em}#1.}}\hspace{0.45em}}
}

\newcommand{\tocdotfill}{\leavevmode\xleaders\hbox to 0.52em{\hss\textcolor{black!35}{.}\hss}\hfill\kern0pt}
\newcommand{\tocgroup}[1]{%
  \par\vspace{9pt}%
  \noindent{\footnotesize\bfseries\scshape\textcolor{slBlueInk}{#1}}\\[-4.5pt]%
  \noindent\textcolor{black!22}{\rule{\linewidth}{0.45pt}}\par\vspace{5.5pt}%
}
\newcommand{\tocsec}[4]{%
  \par\noindent\hyperref[#2]{%
    \makebox[2.1em][l]{\small\bfseries\textcolor{black!88}{#1}}%
    \parbox[t]{\dimexpr\linewidth-2.1em\relax}{%
      {\small\bfseries\textcolor{black!92}{#3}}\hspace{0.45em}\tocdotfill\hspace{0.55em}{\small\textcolor{black!88}{\pageref{#2}}}\\[1.2pt]%
      {\footnotesize\textcolor{black!56}{#4}}%
    }%
  }\par\vspace{3.8pt}%
}
\newcommand{\tocsubsec}[3]{%
  \par\noindent\hspace*{2.1em}\hyperref[#2]{%
    \makebox[2.0em][l]{\footnotesize\textcolor{black!68}{#1}}%
    {\footnotesize\textcolor{black!82}{#3}}\hspace{0.45em}\tocdotfill\hspace{0.55em}{\footnotesize\textcolor{black!75}{\pageref{#2}}}%
  }\par\vspace{3.0pt}%
}

\newtcolorbox{tracebox}[2][slBlueAcc]{%
  enhanced,
  breakable,
  frame hidden,
  colback=white,
  colbacktitle=white,
  colframe=white,
  boxrule=0pt,
  sharp corners,
  borderline north={0.75pt}{0pt}{black!78},
  borderline south={0.55pt}{0pt}{black!65},
  titlerule=0.35pt,
  titlerule style={black!22},
  halign title=flush left,
  title={\textbf{#2}},
  coltitle=black!90,
  fonttitle=\footnotesize,
  left=2pt,
  right=2pt,
  top=4pt,
  bottom=4.5pt,
  toptitle=3.2pt,
  bottomtitle=2.4pt,
  before skip=5.5pt,
  after skip=6pt,
  fontupper=\fontsize{7.9pt}{9.6pt}\selectfont\raggedright
}
\newtcolorbox{walkthroughbox}[2][slBlueAcc]{%
  enhanced,
  unbreakable,
  frame hidden,
  colback=white,
  colbacktitle=white,
  colframe=white,
  boxrule=0pt,
  sharp corners,
  borderline north={0.75pt}{0pt}{black!78},
  borderline south={0.55pt}{0pt}{black!65},
  titlerule=0.35pt,
  titlerule style={black!22},
  halign title=flush left,
  title={\textbf{#2}},
  coltitle=black!90,
  fonttitle=\footnotesize,
  left=2pt,
  right=2pt,
  top=4pt,
  bottom=4.5pt,
  toptitle=3.2pt,
  bottomtitle=2.4pt,
  before skip=5.5pt,
  after skip=6pt,
  fontupper=\fontsize{7.9pt}{9.6pt}\selectfont\raggedright
}
\newlist{tracelist}{description}{1}
\setlist[tracelist]{%
  leftmargin=0.72in,
  labelwidth=0.66in,
  labelsep=0.06in,
  itemsep=2.0pt,
  topsep=2pt,
  parsep=0.7pt,
  partopsep=0pt,
  align=left,
  font=\normalfont
}
\newcommand{\trmeta}[1]{%
  \noindent{\fontsize{7.6pt}{9.4pt}\selectfont\textcolor{black!56}{#1}}\\[-2pt]%
  \noindent\textcolor{black!16}{\rule{\linewidth}{0.32pt}}\par\vspace{1.8pt}%
}
\newcommand{\trtag}[2]{\makebox[0.66in][l]{\fontsize{6.9pt}{8pt}\selectfont\bfseries\scshape\textcolor{#1}{#2}}}
\newcommand{\trcode}[1]{{\ttfamily\fontsize{7.2pt}{8.8pt}\selectfont\color{black!86}#1}}
\newcommand{\trelide}[1]{{\ttfamily\fontsize{7.1pt}{8.6pt}\selectfont\color{slGrayMuted}#1}}
\newcommand{\trthought}[1]{{\itshape\color{black!82}``#1''}}

\newcommand{\listingbanner}[3]{%
  \par\vspace{4.5pt}\noindent%
  \textcolor{black!75}{\rule{\linewidth}{0.65pt}}\\[-1.5pt]%
  \noindent{\fontsize{6.6pt}{8.0pt}\selectfont\bfseries\textcolor{black!90}{#3}}\\[-4.2pt]%
  \noindent\textcolor{black!22}{\rule{\linewidth}{0.32pt}}\par\nopagebreak\vspace{1.2pt}%
}
\newcommand{\listingfooter}{%
  \par\nopagebreak\vspace{-2.5pt}\noindent\textcolor{black!42}{\rule{\linewidth}{0.42pt}}\par\vspace{3.5pt}%
}
\lstnewenvironment{harnessmd}[2][slBlueAcc]{%
  \listingbanner{#1}{white}{#2}%
  \lstset{%
    basicstyle=\ttfamily\fontsize{5.20pt}{6.10pt}\selectfont\color{black!88},%
    frame=none,%
    xleftmargin=0.5pt,xrightmargin=0.5pt,%
    aboveskip=0pt,belowskip=1.5pt,%
    breaklines=true,breakatwhitespace=true,breakindent=0.9em,%
    columns=flexible,keepspaces=true,showstringspaces=false,upquote=true%
  }%
}{\listingfooter}
\lstnewenvironment{harnesspy}[2][slJadeAcc]{%
  \listingbanner{#1}{white}{#2}%
  \lstset{%
    language=Python,%
    basicstyle=\ttfamily\fontsize{4.92pt}{5.64pt}\selectfont\color{black!86},%
    keywordstyle=\color{slBlueInk}\bfseries,%
    commentstyle=\color{slGrayMuted}\itshape,%
    stringstyle=\color{slJadeInk},%
    frame=none,%
    xleftmargin=0.5pt,xrightmargin=0.5pt,%
    aboveskip=0pt,belowskip=1.5pt,%
    breaklines=true,breakatwhitespace=false,breakindent=1.0em,%
    columns=flexible,keepspaces=true,showstringspaces=false,upquote=true%
  }%
}{\listingfooter}

\theoremstyle{plain}

\theoremstyle{definition}

\theoremstyle{remark}

\icmltitlerunning{Agentic Behavioral Perception with SubtleLens: Evolving Harnesses for Nonverbal Shifts in Dyadic Interaction}

\begin{document}

\twocolumn[
  \icmltitle{\texorpdfstring{\raisebox{-.42\baselineskip}{\includegraphics[height=1.4\baselineskip]{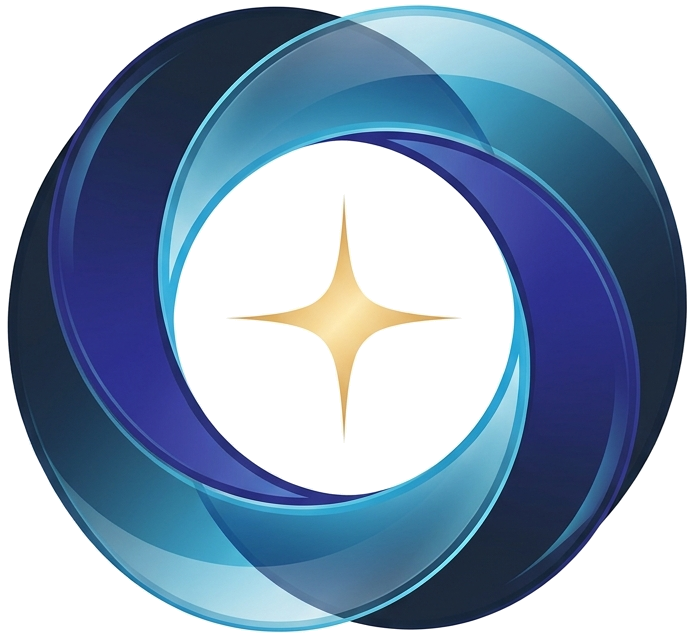}}~}{}Agentic Behavioral Perception with SubtleLens:\texorpdfstring{\\}{ }Evolving Harnesses for Nonverbal Shifts in Dyadic Interaction}

  \icmlsetsymbol{equal}{*}

  \begin{icmlauthorlist}
    \icmlauthor{Junjie Chen}{hfut}
    \icmlauthor{Yanbin Hao}{hfut}
    \icmlauthor{Pengyu Liu}{hfut}
    \icmlauthor{Meng Wang}{hfut}
  \end{icmlauthorlist}

  \icmlaffiliation{hfut}{Hefei University of Technology}

  \icmlcorrespondingauthor{Yanbin Hao}{haoyanbin@hotmail.com}
  \icmlcorrespondingauthor{Meng Wang}{eric.mengwang@gmail.com}

  \icmlkeywords{Machine Learning, ICML, Agentic Behavioral Perception, Multimodal Agents, Harness Evolution, Dyadic Interaction}

  \ifdefined\ispreprint
    \projectpagebadge{https://junjie-chen.info/agentic-behavioral-perception}{junjie-chen.info/agentic-behavioral-perception}
  \else
    \vskip 0.21in
  \fi
]

\printAffiliationsAndNotice{}

\begin{abstract}
In face-to-face conversation, unspoken meaning often surfaces through \emph{fleeting nonverbal shifts}: brief visual or vocal departures from personal baselines in dyadic context.
Prior paradigms treat behavior as fixed-label clip classification or generic video QA, missing dyadic interaction.
We introduce \textbf{\emph{Agentic Behavioral Perception}}, framing behavioral observation as active, context-grounded investigation over full dyadic streams.
We build \textsc{DyadKit}, a multimodal extraction and query engine for dyadic video, and \textsc{SubtleLens}, a controlled testbed for harness evolution.
Across cost-efficient frontier LLMs on held-out dialogues, our study reveals consistent patterns.
Unguided agents \textbf{\emph{agree far more with peers than with humans}}, missing most human shifts.
Exposing all multimodal signals without guidance \textbf{\emph{fails to lift attribution}} over video alone, while motion cues alone still keep most video timing recall.
Under controlled evolution, an editor co-evolves \textbf{\emph{concise guidelines and Python tools}} lifting both discovery and attribution.
Frozen harnesses evolved on a single base model \textbf{\emph{transfer zero-shot across held-out families}}, lifting third-person shifts and hidden private self-reports alike.
Evolved workflows \textbf{\emph{unify detector use and visual batching}}, while broad shift discovery and tight-budget salience ranking remain unresolved open challenges.
\end{abstract}

\section{Introduction}
\label{sec:intro}

\begin{figure}[t]
  \centering
  \includegraphics[width=\columnwidth]{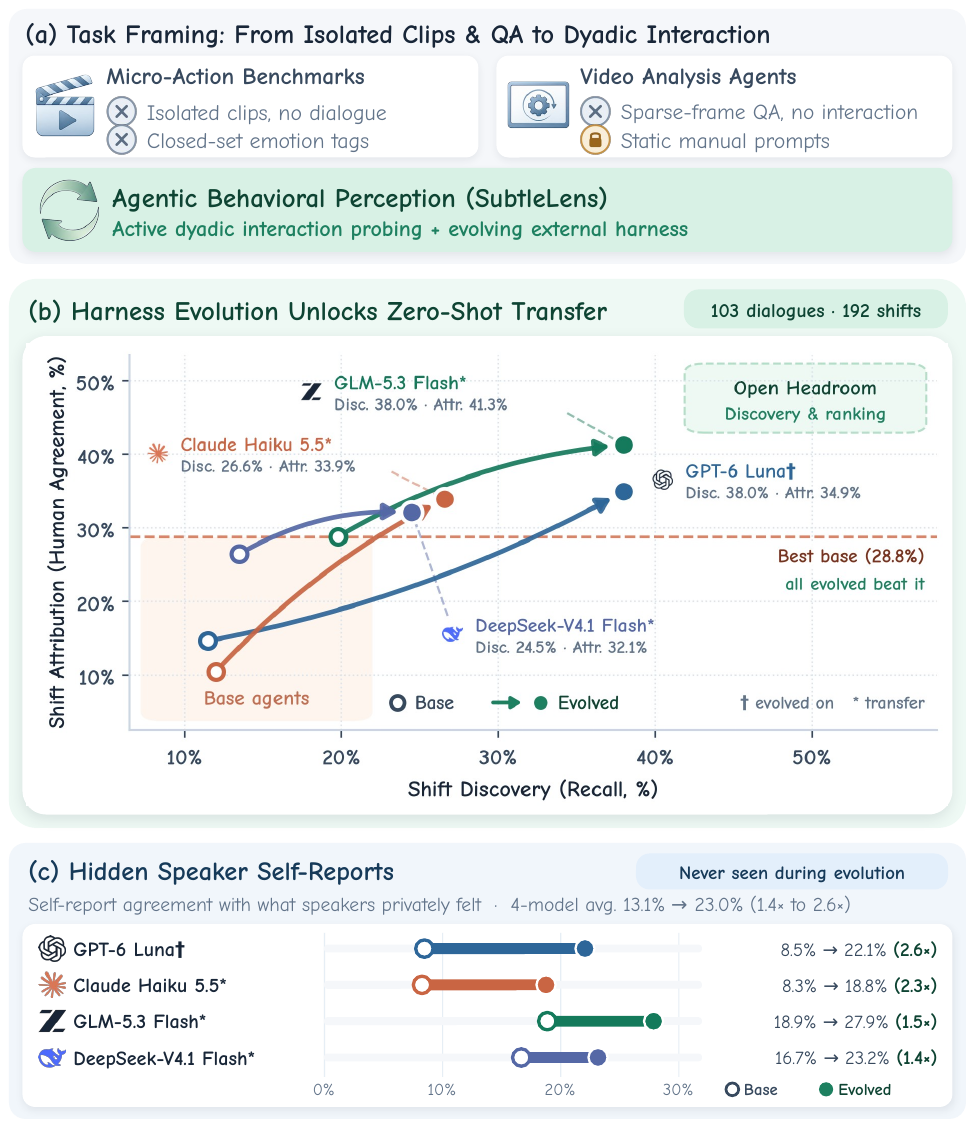}
  \caption{\emph{Agentic Behavioral Perception} overview. \textbf{(a)}~Unlike isolated clips or video QA, \textsc{SubtleLens} probes dyadic interaction via active multimodal investigation (\cref{sec:testbed}). \textbf{(b)}~On 103 test dialogues (192 shifts), a harness evolved on GPT-6 Luna$^\dagger$ (\cref{sec:evolution}) transfers zero-shot to other families ($^*$), raising discovery recall and attribution above all base models. \textbf{(c)}~Never seen during evolution, hidden private self-report agreement rises $1.4\times$--$2.6\times$ across all four evaluated frontier LLM families (\cref{sec:experiments}).}
  \label{fig:motivation}
\end{figure}

In face-to-face conversation, interpersonal meaning often goes unspoken.
A silent listener gives a brief nervous chuckle, twists their mouth, and tilts their head after a partner shares something uncomfortable, then settles back seconds later \citep{bavelas2000listeners}.
Because facial cues lack fixed emotion mappings \citep{barrett2019emotional} and such \emph{fleeting nonverbal shifts} last only moments against a speaker's usual demeanor, reading them defies a single-frame glance.
Instead, it calls for \textbf{\emph{Agentic Behavioral Perception}}: actively inspecting multimodal cues, checking departures against a person's baseline, zooming into key moments, and grounding explanations in conversational context.
This capability matters for clinical counseling, behavioral science, interpersonal coaching, accessibility, and socially aware human-AI interaction across real dialogue \citep{sharma2023human,stade2024large,you2026empathy}.

Yet prior paradigms leave this capability unaddressed (\cref{fig:motivation}a, \cref{sec:related}).
Micro-action benchmarks slice video into isolated clips under fixed emotion tags outside dialogue \citep{liu2021imigue,guo2024benchmarking,li2025mmad,hao2026new}, while dyadic corpora target motion generation over interpretation \citep{agrawal2025seamless}.
Video agents treat footage as sparse-frame QA under static prompts \citep{fan2024videoagent,wang2025videotree,ma2025drvideo,chen2025lvagent}, overlooking fleeting interactive shifts and local social context \citep{mathur2024social,zeng2026emotionhallucinations}.

\begin{figure*}[t]
  \centering
  \includegraphics[width=\textwidth]{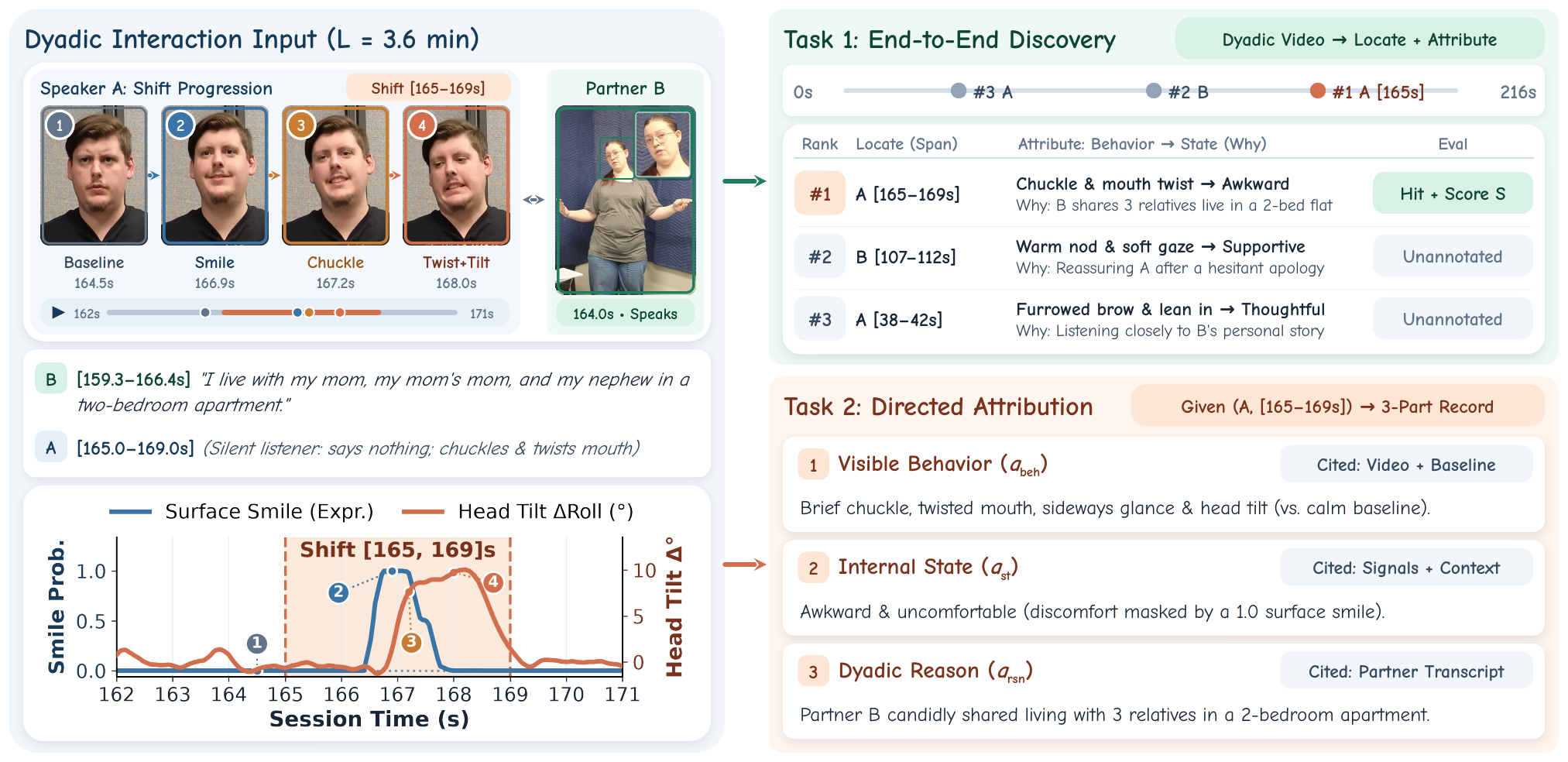}
  \caption{Walkthrough of the two \textsc{SubtleLens} tasks on a full-body dyadic interaction ($L = 3.6$\,min). \textbf{Left~(blue):} While partner~B mentions living with three relatives in a two-bedroom flat, silent speaker~A gives a nervous chuckle (spiking surface smile probability to $1.00$) followed by a twisted mouth and $+10^\circ$ head tilt, fooling both text-only and expression-only classifiers. \textbf{Top right~(green):} \emph{End-to-end discovery} scans the full dyadic interaction to localize, rank, and attribute shifts across both speakers. \textbf{Bottom right~(coral):} \emph{Directed attribution} supplies $(A, [165, 169]\,\text{s})$ to isolate grounded three-part attribution and cited observations from search errors.}
  \label{fig:tasks}
\end{figure*}

Closing this gap faces a practical bottleneck: scarce dyadic labels limit fine-tuning \citep{agrawal2025seamless}, and exposing frontier models to multimodal tools alone does not yield reliable investigation.
The limiting factor may lie not in the base model, but in the external workflow of code, guidelines, and checks guiding perception.
Trace-driven harness evolution \citep{lee2026metaharness,xu2026harness} refines that workflow from prior execution failures (\cref{sec:evolution}), motivating the central research question we investigate here:
\begin{corequestion}
With the base model and tools fixed, can evolving an external harness improve \textbf{\emph{Agentic Behavioral Perception}} on fleeting nonverbal shifts in dialogue, how do gains arise, and do they transfer across LLM families?
\end{corequestion}
\noindent To test this, we build \textsc{DyadKit} and \textsc{SubtleLens} for shift \emph{discovery} and \emph{attribution} (\cref{fig:tasks}, \cref{sec:testbed}), evolving a harness on a single base model (\cref{fig:framework}, \cref{sec:evolution}).
On 103 held-out dialogues (192 shifts) across four LLM families, it transfers zero-shot to three other models: every evolved model beats the best base ($28.8\%$), reaching $41.3\%$ attribution agreement and $38.0\%$ discovery recall (\cref{fig:motivation}b), while lifting private self-report agreement $1.4\times$--$2.6\times$ (\cref{fig:motivation}c, \cref{sec:experiments}). This study yields five empirical findings and four concrete contributions:
\begin{contriblist}
  \item[\textcolor{slBlueAcc}{\ding{228}}] \textbf{\textsc{DyadKit}: Dyadic Perception Infrastructure.} Extraction and query engine turning dual-view dyadic video into synchronized streams and contact sheets for active agent inspection (\cref{sec:testbed}, \cref{app:dyadkit}).
  \item[\textcolor{slJadeAcc}{\ding{228}}] \textbf{\textsc{SubtleLens}: Controlled Testbed.} Paired \emph{discovery} and \emph{attribution} benchmarks over 162 dialogues with bounded visual checks, three-judge scoring, and hidden speaker self-reports (\cref{fig:tasks}, \cref{sec:testbed}, \cref{app:verifier}).
  \item[\textcolor{slCoralAcc}{\ding{228}}] \textbf{Controlled Harness Evolution.} Paired-task multi-branch editing and strict split isolation selecting on aggregate validation scores while leaving all held-out test dialogues untouched (\cref{fig:framework}, \cref{sec:evolution}, \cref{app:h0_prompt}).
  \item[\textcolor{slBlueAcc}{\ding{228}}] \textbf{Cross-Family Transfer and Empirical Analysis.} Controlled signal ablations, zero-shot transfer to held-out backbones and private speaker self-reports, native multimodal controls, and open discovery and ranking headroom (\cref{fig:motivation}b,c, \cref{sec:experiments}, \cref{app:base_ablation,app:evo_transfer,app:exec_frontiers}).
\end{contriblist}

\section{Related Work}
\label{sec:related}

\paragraph{Nonverbal Behavior in Dyadic Interaction.}
Psychology showed that fleeting facial movements, prosody, and turn-taking carry conversational signals \citep{ekman1969nonverbal,porter2008reading,stivers2009universals}, while isolated faces lack reliable emotion mappings without context \citep{barrett2019emotional}.
Vision datasets test micro-gestures via closed-set clips \citep{liu2021imigue,guo2024benchmarking,li2025mmad,li2026mabench,hao2026new}, while multimodal models tune affect via RL or motion tokens \citep{chaubey2026avere,han2026oppo,wang2026gmot} yet still hallucinate emotions \citep{zeng2026emotionhallucinations}.
Dyadic modeling spans listener motion synthesis, full-duplex generation, and counseling agents \citep{ng2022learning,zhu2025infp,agrawal2025seamless,nagano2026dyaplex,you2026empathy,quan2026pair,yan2026psyevo}.
Yet no prior work formulates open-ended discovery and attribution of fleeting shifts in naturalistic dyadic dialogue, leaving this task unaddressed; \textsc{DyadKit} and \textsc{SubtleLens} ground multimodal observation in speaker baselines and local context.

\paragraph{Multimodal Video Agents.}
Building on interleaved reasoning and tool use \citep{yao2023react}, long-video agents subsample sparse keyframes via memory selection, tree indexing, or multi-agent pipelines \citep{fan2024videoagent,wang2025videotree,ma2025drvideo,chen2025lvagent}.
Active perception casts video QA as iterative evidence seeking or agentic RL \citep{wang2025activevideoperception,ma2026videoactiveperception,xing2026native}, while full-duplex agents probe cue responsiveness \citep{mazumdar2026videofdb,2611.psychevolve}.
Existing video agents target coarse event QA on sparse keyframes, missing two demands of social perception: fleeting cues unfold as sub-second multi-channel shifts against a personal baseline, and their meaning hinges on live dyadic interplay rather than isolated frames; \textsc{DyadKit} provides synchronized multimodal inspection for live dyadic interaction.

\paragraph{Harness Optimization for Foundation Models.}
Improving fixed base models spans verbal reflection, program compilation, textual gradients, and automated workflows \citep{shinn2023reflexion,khattab2024dspy,yuksekgonul2025textgrad,hu2025automated,zhang2025aflow,wang2025agent}.
Recent work advances skill optimizers \citep{agrawal2026gepa,yang2026skillopt,xia2026skillrl}, automated harness editing \citep{lee2026metaharness,ursekar2026vero,xu2026harness}, trajectory audits \citep{fan2026harness}, and agentic judging \citep{zhuge2025agent}.
Prior harness optimizers largely target text and code benchmarks, leaving multimodal social perception unexplored.
In dyadic analysis, human labels are costly to scale, and agents must balance full-dialogue discovery with fine-grained attribution without overfitting small splits.
We bring trace-driven evolution to this low-resource multimodal setting via paired-task editing and split isolation, yielding portable tools and rules that transfer zero-shot across other model families.

\section{The \textsc{SubtleLens} Evaluation Framework}
\label{sec:testbed}

\subsection{Task Formulation and Perceptual Interface}
\label{sec:task}

\paragraph{Perceptual Substrate.}
Fleeting shifts unfold at sub-second timescales relative to multi-minute baselines, demanding dense measurements rather than sparse snapshots.
Through \textsc{DyadKit}, our synchronized multimodal extraction and query engine (\cref{app:dyadkit}), each dialogue $D = (\mathcal{V}, \mathcal{X}, T)$ ($L = T / 60$\,min, speakers $p \in \{A, B\}$) aligns dual video $\mathcal{V} = (V_A, V_B)$ at 25\,Hz with six dense signal groups $\mathcal{X} = \{\mathcal{X}^{(g)}\}_{g=1}^{6}$ (transcripts and frames, turns, prosody and audio events, facial AUs and gaze, SMPL-X and FLAME kinematics \citep{pavlakos2019expressive,li2017flame}, and flow).
Agents query sessions via 15 read-only \texttt{dyadkit query} commands on a blind view (\cref{tab:signals_tools}), pairing scans with visual checks via one frozen \texttt{look} tool ($\le 4$ sheets/call, $\mathcal{L}_{\phi}$).
Because visible and vocal shifts ($25.5\%$ silent) are often misread \citep{zeng2026emotionhallucinations}, every query, \texttt{look}, or Python run logs a citable handle in $\mathcal{E}$.

\paragraph{Human-Grounded Shift Representation.}
Drawing on Brunswik's lens model and expectancy-violation theory \citep{brunswik1956perception,scherer2003vocal,russell2003core,moors2013appraisal,burgoon1993interpersonal}, a \emph{fleeting nonverbal shift} is a brief visible or audible departure from speaker $p$'s own baseline in local dyadic context, spanning spontaneous expressions, gestures, and thin-slice episodes \citep{ambady1992thin,ekman2003emotions,kendon2004gesture,dael2012emotionexpr} rather than closed-set clips \citep{yan2014casme,guo2024benchmarking,li2025mmad,li2026mabench}.
We use Seamless Interaction's moments of interest \citep{agrawal2025seamless}, pairing \textbf{\emph{third-person}}~(\pillblue{3P}, observer) and \textbf{\emph{first-person}}~(\pilljade{1P}, self-report) labels (test median $4.0$\,s, $95.8\% \le 10$\,s: $25.5\%$ silent listening, $22.9\%$ handoffs, $51.6\%$ solo turns; \cref{tab:duration_strat}).
Because mixing cues with emotion terms conflates perception and attribution, each record $y = (p, \tau, \mathbf{a}, \mathcal{C})$ ($\tau = [t_s, t_e]$, $\mathcal{C} \subseteq \mathcal{E}$) splits $\mathbf{a} = (a_{\mathrm{beh}}, a_{\mathrm{st}}, a_{\mathrm{rsn}})$ into \fldmark{slBlueAcc}~\fieldblue{visible behavior} ($a_{\mathrm{beh}}$, physical departure), \fldmark{slJadeAcc}~\fieldjade{internal state} ($a_{\mathrm{st}}$, inferred affect), and \fldmark{slCoralAcc}~\fieldcoral{dyadic reason} ($a_{\mathrm{rsn}}$, conversational antecedent and appraisal).
Because dense 3P and 1P labels across multi-minute videos are expensive to scale, reusable harnesses are needed across new speakers.

\begin{figure*}[t]
  \centering
  \includegraphics[width=\textwidth]{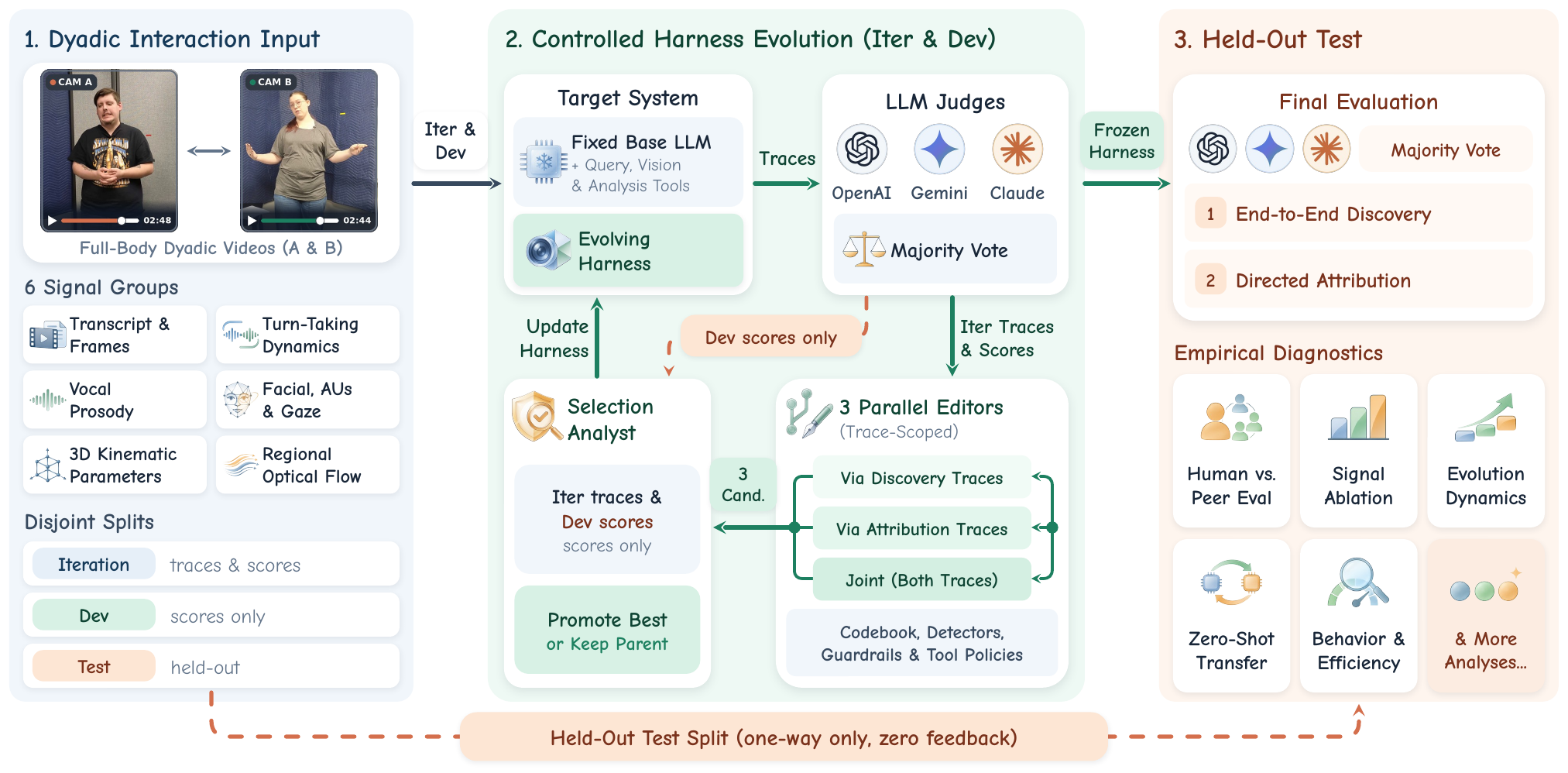}
  \caption{Overview of \textsc{SubtleLens} evaluation and harness evolution. \textbf{Left~(blue):} Dyadic videos and six signal groups split into disjoint \emph{iteration}, \emph{validation}, and \emph{test} sets. \textbf{Center~(green):} With base LLM and tools fixed, a three-model judge ensemble guides parallel trace-scoped editors on \emph{iteration}, while strict split isolation exposes only aggregate \emph{validation} scores (dashed coral) to an independent \emph{selection analyst}. \textbf{Right~(coral):} The selected harness $H^\star$ runs one-way on untouched \emph{test} dialogues across both tasks.}
  \label{fig:framework}
\end{figure*}

\paragraph{Paired Tasks and Basic Checks.}
Discovery alone conflates locating a shift with explaining it, so we pair two tasks under frozen rules (\cref{fig:tasks}, \cref{app:h0_prompt}):
\begin{taskcard}{slJadeBg}{slJadeAcc}
\noindent\taskmark{slJadeAcc}~\fieldjade{Task 1: End-to-End Discovery.} Given full dialogue $D$, scan both speakers to output a salience-ranked list $\hat{\mathbf{Y}} = (\hat{y}_1, \dots, \hat{y}_K)$ ($K \le K_{\max}$), jointly testing shift detection, boundary localization, salience ranking, and attribution.
\end{taskcard}
\begin{taskcard}{slCoralBg}{slCoralAcc}
\noindent\taskmark{slCoralAcc}~\fieldcoral{Task 2: Directed Attribution.} Given speaker and window $(p, \tau)$, output $(\hat{\mathbf{a}}, \hat{\mathcal{C}})$ (or abstain), isolating cross-modal attribution from full-session search and salience ranking.
\end{taskcard}
\noindent Before semantic scoring, check script $\Phi(\hat{\mathbf{Y}}, \mathcal{E})$ validates schema, citations, baselines, and anonymity (\cref{tab:verifier_rules}).

\subsection{Evaluation Protocol and Metrics}
\label{sec:eval}

\paragraph{Salience-Ranked Matching and Semantic Judging.}
Human observers mark only salient shifts in multi-minute dialogue, so labels are sparse: precision penalizes valid unannotated cues, while unbounded recall invites dense guessing.
Ranking shifts \emph{by salience} across density budgets resolves both issues, curbing flooding while measuring breadth and prioritization.
Let $\mathcal{R}$ pool all reference shifts.
On an $L$-minute dialogue $D$ at budget $\rho$ shifts per minute, only the top $n_D = \max(1, \lceil \rho L \rceil)$ predictions enter scoring.
In rank order, each greedily claims the highest-overlap unmatched same-speaker reference meeting temporal IoU $\ge \gamma$ ($\mathrm{tIoU} = |\tau \cap \tau'| / |\tau \cup \tau'|$, \citealp{caba2015activitynet}), setting $m(r) = 1$ (else $0$), while attribution fixes each target window ($m(r) = 1$ if the submission passes $\Phi$ without abstaining).
When $m(r) = 1$, ensemble $\mathcal{J}$ of $M$ independent frontier text-only judges \citep{zheng2023judging} votes on each 3P field $c \in \Omega = \{\mathrm{beh}, \mathrm{st}, \mathrm{rsn}\}$ for majority verdict $a(r, c) \in \{0, 1\}$, yielding shift credit $s(r) = \frac{1}{|\Omega|}\sum_{c \in \Omega} a(r, c)$ (and $0$ when $m(r) = 0$).
Ties break deterministically by reference index, and multi-judge reliability is tracked via nominal Krippendorff's $\alpha$ (\citealp{hayes2007answering}; full protocol in \cref{app:verifier}).
Pooling all shifts over our $18$-cell discovery grid ($\rho \in \{0.5, 1, 2, 3, 4, 6\}$, $\gamma \in \{0.1, 0.3, 0.5\}$) yields three core evaluation scores:
\begin{equation}
\begin{aligned}
  F &= \frac{1}{|\mathcal{R}|}\sum_{r \in \mathcal{R}} m(r), \quad
  A_c = \frac{\sum_{r \in \mathcal{R}} m(r)\,a(r, c)}{\sum_{r \in \mathcal{R}} m(r)}, \\
  S &= \frac{1}{|\mathcal{R}|}\sum_{r \in \mathcal{R}} s(r) = F \cdot \frac{1}{|\Omega|}\sum_{c \in \Omega} A_c,
\end{aligned}
  \label{eq:pooled_metrics}
\end{equation}
scoring recall $F$, accuracy $A_c$, and credit $S$ (\cref{tab:metric_guide}).
Against hidden 1P reports, the same formula evaluates $\Omega_{\mathrm{self}} = \{\mathrm{st}, \mathrm{rsn}\}$ into \fldmark{slJadeAcc}~\fieldjade{$A_{\mathrm{self}}$} for valence compatibility, audited on video (\cref{sec:experiments,app:human_grounding}).

\paragraph{Separating Detection Capacity from Ranking.}
Tight $\rho$ conflates missing a shift with ranking it below $n_D$.
Let $u_D$ be the max references matched in $D$ across \emph{all} unranked outputs at $\gamma$.
An oracle keeps $\min(u_D, n_D)$ hits, giving full/budgeted capacity and the ordering-and-greedy gap:
\begin{equation}
\begin{aligned}
  \mathrm{Cap}^{\mathrm{full}}_{\gamma} &= \frac{1}{|\mathcal{R}|}\sum_D u_D, \;\;
  \mathrm{Cap}_{\rho,\gamma} = \frac{1}{|\mathcal{R}|}\sum_D \min(u_D, n_D), \\
  \Delta^{\mathrm{rank}}_{\rho,\gamma} &= \mathrm{Cap}_{\rho,\gamma} - F_{\rho,\gamma}.
\end{aligned}
  \label{eq:cap_rank}
\end{equation}
Since $F_{\rho,\gamma} \le \mathrm{Cap}_{\rho,\gamma} \le \mathrm{Cap}^{\mathrm{full}}_{\gamma}$, misses ($1 - F_{\rho,\gamma}$) split into undetected ($1 - \mathrm{Cap}^{\mathrm{full}}_{\gamma}$), budget truncation ($\mathrm{Cap}^{\mathrm{full}}_{\gamma} - \mathrm{Cap}_{\rho,\gamma}$), and ranking loss ($\Delta^{\mathrm{rank}}_{\rho,\gamma}$; \cref{tab:metric_guide}, \cref{app:verifier}).

\section{Evolving Agent Harnesses in \textsc{SubtleLens}}
\label{sec:evolution}

\paragraph{Fixed Substrate vs.\ Editable Harness Space.}
We adapt trace-driven optimization \citep{lee2026metaharness,xu2026harness} to dyadic perception via paired-task editing and split isolation ($\Psi$).
Inside our sandbox (\cref{fig:framework}, \cref{app:dyadkit}), evolution tunes $H = (H_{\mathrm{cb}}, H_{\mathrm{det}}, H_{\mathrm{guard}}, H_{\mathrm{tool}})$:
\begin{equation}
  (\hat{\mathbf{Y}}, \xi) = \mathrm{Exec}\!\bigl(\pi_{\theta},\, \mathcal{L}_{\phi},\, \mathcal{T},\, H,\, D\bigr).
  \label{eq:harness_system}
\end{equation}
Fixed across runs are $\pi_{\theta}$ under frozen rules (\cref{app:h0_prompt}), shared vision $\mathcal{L}_{\phi}$ via \texttt{look} ($\le 4$ sheets), and tools $\mathcal{T}$ (15 queries, \texttt{look}, Python, $\Phi$, \cref{tab:signals_tools}).
Space $\mathcal{H}$ starts minimal in $H^{(0)}$ across \fldmark{slJadeAcc}~\fieldjade{codebook} ($H_{\mathrm{cb}}$), \fldmark{slJadeAcc}~\fieldjade{Python detectors} ($H_{\mathrm{det}}$), \fldmark{slJadeAcc}~\fieldjade{guardrails} ($H_{\mathrm{guard}}$), and \fldmark{slJadeAcc}~\fieldjade{tool guidance} ($H_{\mathrm{tool}}$), enabling structured multi-round harness edits.

\begin{algorithm}[t]
  \caption{Controlled Multi-Branch Harness Evolution}
  \label{alg:evolve}
  {\footnotesize
  \begin{algorithmic}[1]
    \STATE {\bfseries Input:} Base harness $H^{(0)}$, \pillblue{fixed substrate $(\pi_{\theta}, \mathcal{L}_{\phi}, \mathcal{T})$}, judges $\mathcal{J}$, splits $(\mathcal{D}_{\mathrm{iter}}, \mathcal{D}_{\mathrm{dev}}, \mathcal{D}_{\mathrm{test}})$, evolution rounds $R$.
    \algphaseblue{Phase 1: Baseline Evaluation on Fixed Substrate}
    \STATE Evaluate $H^{(0)}$ on $\mathcal{D}_{\mathrm{iter}}, \mathcal{D}_{\mathrm{dev}}$ via $\mathrm{Exec}$ and score with $\mathcal{J}$.
    \FOR{$t = 1$ {\bfseries to} $R$}
      \algphasejade{Phase 2: Parallel Branch Editing (Iter Only)}
      \FOR{{\bfseries each} $k \in \{\mathrm{disc}, \mathrm{attr}, \mathrm{joint}\}$ {\bfseries in parallel}}
        \STATE $(H_k^{(t)}, \hat{\delta}_k^{(t)}) \leftarrow E_k(H^{(t-1)}, \mathcal{F}_k^{(t)})$ \algcmt{patch \& forecast}
        \IF{$H_k^{(t)} \in \mathcal{H}$ passes admission checks}
          \STATE Score $H_k^{(t)}$ on $\mathcal{D}_{\mathrm{iter}}, \mathcal{D}_{\mathrm{dev}}$ \algcmt{deltas $\Delta_k^{(t)}$, cost $\kappa_k^{(t)}$}
        \ENDIF
      \ENDFOR
      \algphasecoral{Phase 3: Validation Selection}
      \STATE $H^{(t)} \leftarrow \Psi(H^{(t-1)}, \{H_k^{(t)}, \hat{\delta}_k^{(t)}, \Delta_k^{(t)}, \kappa_k^{(t)}\})$ \algcmt{\pillcoral{Dev}}
    \ENDFOR
    \STATE \textbf{Final test:} freeze $H^{\star}\!\leftarrow\!H^{(R)}$, run \pillcoral{one-way} on $\mathcal{D}_{\mathrm{test}}$ \algcmt{zero feedback}
  \end{algorithmic}}
\end{algorithm}

\paragraph{Controlled Multi-Branch Evolution.}
Reading validation traces overfits modest splits, while single-task edits degrade the paired task.
We partition dialogues into disjoint splits (\cref{fig:framework}, \cref{alg:evolve}, \cref{tab:splits}): stage-specific \fieldblue{iteration} ($\mathcal{D}_{\mathrm{iter}}^{(1)}, \mathcal{D}_{\mathrm{iter}}^{(2)}$), \fieldcoral{validation} ($\mathcal{D}_{\mathrm{dev}}$) exposing aggregate scores without dev traces, and untouched \fieldcoral{test} ($\mathcal{D}_{\mathrm{test}}$).
Across two $R$-round stages ($R=5$ each, yielding $H^{(1)}, H^{(2)}$), three parallel editors $E_k$ ($k \in \{\mathrm{disc}, \mathrm{attr}, \mathrm{joint}\}$) inspect only $\mathcal{D}_{\mathrm{iter}}$ feedback $\mathcal{F}_k^{(t)}$ (traces, verdicts, prior diffs) to propose $H_k^{(t)} \in \mathcal{H}$ with forecast $\hat{\delta}_k^{(t)}$.
Admitted patches are scored by $\mathcal{J}$ on $\mathcal{D}_{\mathrm{iter}}$ and $\mathcal{D}_{\mathrm{dev}}$ for deltas $\Delta_k^{(t)}$ and cost $\kappa_k^{(t)}$.
A read-only \fldmark{slJadeAcc}~\fieldjade{analyst} $\Psi$ reviews diffs, $\hat{\delta}_k^{(t)}$, $\mathcal{D}_{\mathrm{iter}}$ traces, and aggregate $\mathcal{D}_{\mathrm{dev}}$ deltas with 95\% CIs, promoting $H^{(t)}$ only when gains transfer without cross-task drops, stricter-tIoU regressions, or excess cost (\cref{app:verifier}), before freezing $H^{\star} = H^{(R)}$ for one-way held-out evaluation on $\mathcal{D}_{\mathrm{test}}$ (\cref{sec:experiments}).

\section{Empirical Evaluation and Analysis}
\label{sec:experiments}

\paragraph{Experimental Setup.}
We evaluate four speaker-pair-disjoint Seamless Interaction splits \citep{agrawal2025seamless} covering 162 dialogues (583.9\,min, 1.75\,M frames, 289 shifts), holding out 103 dialogues (192 shifts) for testing (\cref{tab:splits}).
Trajectories execute in \textbf{OpenCode} (\texttt{v2.3.0}) on the same multimodal substrate (\cref{app:dyadkit}), base protocol ($H^{(0)}$, \cref{app:h0_prompt}), check script $\Phi$ (\cref{app:verifier}), and bounded \texttt{look} (\mlogo{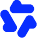}Qwen3.8-Flash, low effort, $\le 4$ sheets/call).
Across 3,540 main trajectories ($4\times3\times295$ tasks), we test four cost-efficient LLMs at high effort: \mlogo{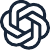}GPT-6 Luna (evolution backbone), \mlogo{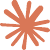}Claude Haiku 5.5, \mlogo{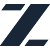}GLM-5.3 Flash, and \mlogo{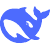}DeepSeek-V4.1 Flash.
Editing and selection run in \textbf{AGY} (Antigravity CLI) using \mlogo{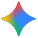}Gemini-4 Neon (high effort); three text-only judges (\mlogo{gemini}Gemini-4 Hydrogen, \mlogo{claude}Claude Sonnet 5.5, \mlogo{openai}GPT-6.2 Sol) vote on 3P cues, states, and reasons plus hidden 1P self-reports (\cref{tab:impl_details}, \cref{app:verifier}).
Discovery reports 18-grid means ($\overline{F}_{\mathrm{grid}}, \overline{S}_{\mathrm{grid}}$) with $\mathrm{tIoU}=0.3$, $\rho\in\{2,6\}$ (\cref{app:base_ablation}).

\begin{figure*}[t]
  \centering
  \includegraphics[width=\textwidth]{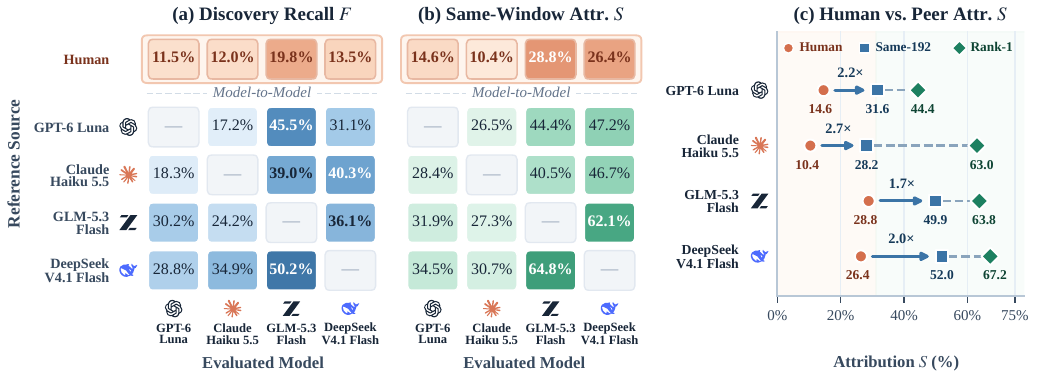}
  \caption{Base ($H^{(0)}$) human alignment vs.\ peer scoring across 12 ordered pairs on 103 test dialogues (192 shifts). \textbf{(a)}~Discovery recall $F$ ($\rho=6$, $\mathrm{tIoU}=0.3$; \cref{fig:app_cross_grid}) against humans vs.\ full peers (density-matched peers: $2.9\times$--$4.2\times$, \cref{tab:cross_controls}). \textbf{(b)}~Attribution $S$ on the \emph{same 192 human windows}. \textbf{(c)}~Human $S$ vs.\ same-window peers ($1.7\times$--$2.7\times$) and peers' rank-1 spans ($2.2\times$--$6.0\times$).}
  \label{fig:h0_cross_eval}
\end{figure*}

\paragraph{How closely do unguided frontier agents align with humans versus peers?}
Under $H^{(0)}$ (\cref{tab:h0_human}), all four models pass verification with steady multi-judge agreement, yet human alignment stays low: attribution remains below $29\%$, hidden 1P self-reports sit lower, and discovery recovers fewer than one in five shifts.
\Cref{fig:h0_cross_eval} separates this gap from execution noise across all 12 ordered cross-model peer pairs.
On discovery (\cref{fig:h0_cross_eval}a, \cref{tab:cross_controls}), models recall peers far above human labels across every threshold and budget ($2.9\times$--$4.2\times$ under density-matched peer references).
On the \emph{same 192 human windows} (\cref{fig:h0_cross_eval}b,c), cross-family attribution stays $1.7\times$--$2.7\times$ above human scores ($2.2\times$--$6.0\times$ on rank-1 spans), consistent with a \textbf{\emph{shared cross-family perceptual prior}} across LLMs.
\begin{takeawaybox}[Finding 1]
\textbf{Unguided agents agree with peers, not humans.} Distinct LLM families select overlapping moments and similar readings, yet miss most human-annotated shifts.
\end{takeawaybox}

\begin{figure}[b!]
  \centering
  \includegraphics[width=\columnwidth]{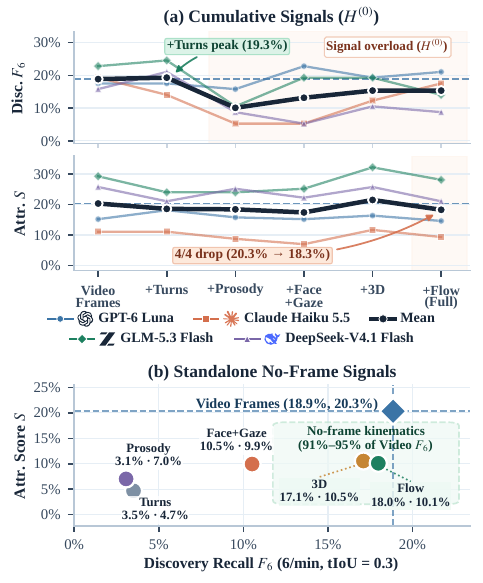}
  \caption{Signal ablation at $H^{(0)}$ (27 dialogues, 57 shifts; \cref{fig:app_ablation_grid}). \textbf{(a)}~Over \textsc{Video Frames}, \textsc{+Turns} peaks $F_{6}$ ($19.3\%$, $\rho=6$, $\mathrm{tIoU}=0.3$); full signals add no attribution gain. \textbf{(b)}~No-frame \textsc{3D}/\textsc{Flow} keep $91\%$--$95\%$ $F_6$ ($84\%$--$90\%$ grid) at half $S$.}
  \label{fig:signal_ablation}
\end{figure}

\paragraph{How much value do multimodal signals carry before workflow evolution?}
Starting from \textsc{Video Frames} on 27 test dialogues, adding turn-taking (\textsc{+Turns}) gives the largest unguided discovery gain (\cref{fig:signal_ablation}a, \cref{tab:signal_ablation}).
Without screening workflows, exposing all multimodal groups (\textsc{Full}) \textbf{\emph{yields no attribution gain}} ($-0.6$ to $-4.7$\,pp; CIs cross zero, \cref{app:signal_ablation_full}).
In no-frame runs (\cref{fig:signal_ablation}b, \cref{app:signal_ablation_full}), pixel-free \textsc{3D} and \textsc{Flow} retain $84\%$--$90\%$ of 18-grid recall ($91\%$--$95\%$ at $F_6$) at half score.
\begin{table}[t!]
  \caption{Signal ablation (27 dial., 57 shifts): \textsc{Frames} (Frm.), \textsc{+Turns}, \textsc{Full} on $S_{6}$ ($\rho\!=\!6,\gamma\!=\!0.3$), $F, S$ (Fig.~\ref{fig:app_ablation_grid}). Mint (\swramp{tblPosLo}{tblPosMid}{tblPosHi}) gain, coral (\swramp{tblNegLo}{tblNegMid}{tblNegHi}) drop, \textbf{bold} best, $^*$95\% CI; unrounded $\Delta$.}
  \label{tab:signal_ablation}
  \centering
  \scriptsize
  \tblflush
  \renewcommand{\arraystretch}{1.14}
  \setlength{\tabcolsep}{1.8pt}
  \begin{tabularx}{\columnwidth}{@{}Yw{r}{1.75em}w{r}{2.65em}w{r}{1.75em}@{\hspace{4.5pt}}w{r}{2.20em}w{r}{2.40em}@{\hspace{6.5pt}}w{r}{1.90em}w{r}{1.90em}}
    \toprule
    & \multicolumn{3}{c}{\tblhdr{Disc.\ $S_{6}$}} & \multicolumn{2}{c}{\tblhdr{Attr.\ $F$}} & \multicolumn{2}{c}{\tblhdr{Attr.\ $S$}} \\
    \cmidrule(lr){2-4} \cmidrule(lr){5-6} \cmidrule(l){7-8}
    \tblhdr{Model} & \tblsub{Frm.} & \tblsub{+Turns} & \tblsub{Full} & \tblsub{Frm.} & \tblsub{Full} & \tblsub{Frm.} & \tblsub{Full} \\
    \midrule
    \mlogo{openai}GPT-6 Luna & 2.9 & \cposB\textbf{5.3} & \cposA 3.5 & 82.5 & \cposB\textbf{93.0}\ts & \textbf{15.2} & \cnegAr 14.6 \\
    \mlogo{claude}Claude Haiku 5.5 & \textbf{3.5} & \textbf{3.5} & \cnegB 1.8 & 57.9 & \cposC\textbf{82.5}\ts & \textbf{11.1} & \cnegBr 9.4 \\
    \mlogo{zai}GLM-5.3 Flash & \textbf{6.4} & \textbf{6.4} & \cnegB 4.7 & \textbf{98.2} & \cnegA 94.7 & \textbf{29.2} & \cnegAr 28.1 \\
    \mlogo{deepseek}DeepSeek-V4.1 Flash & 1.8 & \cposC\textbf{5.3}\ts & 1.8 & \textbf{100.0} & \textbf{100.0} & \textbf{25.7} & \cnegCr 21.1 \\
    \bottomrule
  \end{tabularx}
\end{table}

\begin{table*}[t]
  \caption{Test results across $H^{(0)}, H^{(1)}, H^{(2)}$ on 103 dialogues (192 shifts), evolved on Luna$^{\dagger}$ and transferred zero-shot. Discovery reports 18-grid ($\overline{F}_{\mathrm{grid}}, \overline{S}_{\mathrm{grid}}$), $\mathrm{tIoU}=0.3$ ($F_{2}, F_{6}, S_{6}$), and $\Delta^{\mathrm{rank}}_{2}$ (\cref{fig:app_evolve_F,fig:app_evolve_S,tab:trajectory_audit}); attribution reports $F$, 3P $S$, $(A_{\mathrm{beh}}, A_{\mathrm{st}}, A_{\mathrm{rsn}})$, and hidden 1P $A_{\mathrm{self}}$. Stars ($^*$) mark 95\% clustered CIs vs.\ $H^{(0)}$ excluding zero ($19/20$; $26/28$ in \cref{tab:evolution_ci}). White $H^{(0)}$, light (\sw{tblStageOne}) $H^{(1)}$, mint (\sw{tblStageTwo}) $H^{(2)}$; deep mint (\sw{tblPosHi}) best, coral (\swramp{tblNegLo}{tblNegMid}{tblNegHi}) $\Delta^{\mathrm{rank}}_{2}$ ($\ge 10, 15, 18$), \textbf{bold} best stage (rounded independently).}
  \label{tab:evolution_main}
  \centering
  \scriptsize
  \tblflush
  \renewcommand{\arraystretch}{1.12}
  \setlength{\tabcolsep}{3.4pt}
  \begin{tabularx}{\textwidth}{@{}Yw{c}{2.3em}*{6}{w{r}{2.95em}}@{\hspace{6pt}}*{6}{w{r}{2.95em}}}
    \toprule
    & & \multicolumn{6}{c}{\tblhdr{End-to-End Discovery (18-Grid \& $\mathrm{tIoU}=0.3$)}} & \multicolumn{6}{c}{\tblhdr{Directed Attribution (Given Window, $N=192$)}} \\
    \cmidrule(lr){3-8} \cmidrule(l){9-14}
    \tblhdr{Model} & \tblhdr{Harn.} & \tblsub{$\overline{F}_{\mathrm{grid}}$} & \tblsub{$\overline{S}_{\mathrm{grid}}$} & \tblsub{$F_{2}$} & \tblsub{$F_{6}$} & \tblsub{$S_{6}$} & \tblsub{$\Delta^{\mathrm{rank}}_{2}$} & \tblsub{$F$} & \tblsub{$S$} & \tblsub{$A_{\mathrm{beh}}$} & \tblsub{$A_{\mathrm{st}}$} & \tblsub{$A_{\mathrm{rsn}}$} & \tblsub{$A_{\mathrm{self}}$} \\
    \midrule
    & $H^{(0)}$ & 9.6 & 2.3 & 7.3 & 11.5 & 2.6 & 4.2 & 89.1 & 14.6 & 24.6 & 9.9 & 14.6 & 8.5 \\
    \hlstageone
    \cellcolor{white} & $H^{(1)}$ & 13.8 & \textbf{6.6} & 14.1\ts & 17.2 & 8.0\ts & 3.1 & 100.0 & 33.3\ts & \textbf{40.6} & \textbf{27.1} & 32.3 & \textbf{24.2}\ts \\
    \hlstagetwo
    \cellcolor{white}\multirow{-3}{*}{\mlogo{openai}GPT-6 Luna$^{\dagger}$} & $H^{(2)}$ & \textbf{22.3} & 6.3 & \cposC\textbf{21.9}\ts & \cposC\textbf{38.0}\ts & \textbf{10.1}\ts & \cnegB 16.1 & 100.0 & \textbf{34.9}\ts & 39.6 & 26.0 & \textbf{39.1} & 22.1\ts \\
    \tmid
    & $H^{(0)}$ & 9.1 & 2.1 & 9.4 & 12.0 & 2.3 & 2.6 & 81.8 & 10.4 & 8.3 & 16.6 & 13.4 & 8.3 \\
    \hlstageone
    \cellcolor{white} & $H^{(1)}$ & 9.5 & 3.7 & 7.8 & 13.0 & 4.7\ts & 5.2 & 100.0 & 26.0\ts & 30.2 & 21.4 & 26.6 & 16.1\ts \\
    \hlstagetwo
    \cellcolor{white}\multirow{-3}{*}{\mlogo{claude}Claude Haiku 5.5} & $H^{(2)}$ & \textbf{15.3} & \textbf{5.5} & \textbf{15.1}\ts & \textbf{26.6}\ts & \textbf{9.9}\ts & \cnegA 11.5 & 100.0 & \textbf{33.9}\ts & \textbf{40.6} & \textbf{27.1} & \textbf{33.9} & \textbf{18.8}\ts \\
    \tmid
    & $H^{(0)}$ & 14.0 & 4.0 & 12.5 & 19.8 & 5.4 & 7.3 & 97.9 & 28.8 & 30.9 & 27.7 & 29.8 & 18.9 \\
    \hlstageone
    \cellcolor{white} & $H^{(1)}$ & 15.8 & 5.6 & 15.6 & 25.0 & 9.0\ts & 9.4 & 100.0 & 34.4\ts & 38.0 & 31.8 & 33.3 & 25.5\ts \\
    \hlstagetwo
    \cellcolor{white}\multirow{-3}{*}{\mlogo{zai}GLM-5.3 Flash} & $H^{(2)}$ & \cposC\textbf{22.6} & \cposC\textbf{8.1} & \textbf{19.3}\ts & \cposC\textbf{38.0}\ts & \cposC\textbf{13.5}\ts & \cnegC 18.8 & 100.0 & \cposC\textbf{41.3}\ts & \cposC\textbf{43.2} & \cposC\textbf{35.9} & \cposC\textbf{44.8} & \cposCr\textbf{27.9}\ts \\
    \tmid
    & $H^{(0)}$ & 10.3 & 3.6 & 10.9 & 13.5 & 4.7 & 2.6 & 100.0 & 26.4 & 29.7 & 24.0 & 25.5 & 16.7 \\
    \hlstageone
    \cellcolor{white} & $H^{(1)}$ & \textbf{16.5} & 5.2 & \textbf{18.2}\ts & 21.4\ts & 6.4 & 3.1 & 100.0 & 29.3 & 35.9 & 23.4 & 28.6 & 20.1 \\
    \hlstagetwo
    \cellcolor{white}\multirow{-3}{*}{\mlogo{deepseek}DeepSeek-V4.1 Flash} & $H^{(2)}$ & 14.8 & \textbf{5.4} & 13.5 & \textbf{24.5}\ts & \textbf{8.5}\ts & \cnegA 10.9 & 100.0 & \textbf{32.1}\ts & \textbf{39.6} & \textbf{24.0} & \textbf{32.8} & \textbf{23.2}\ts \\
    \bottomrule
  \end{tabularx}
\end{table*}

\begin{takeawaybox}[Finding 2]
\textbf{Extra signals fail to lift attribution, yet motion finds timing.} All-signal access gives no attribution gain over frames, while pixel-free motion keeps most recall.
\end{takeawaybox}

\begin{figure}[b!]
  \centering
  \includegraphics[width=\columnwidth]{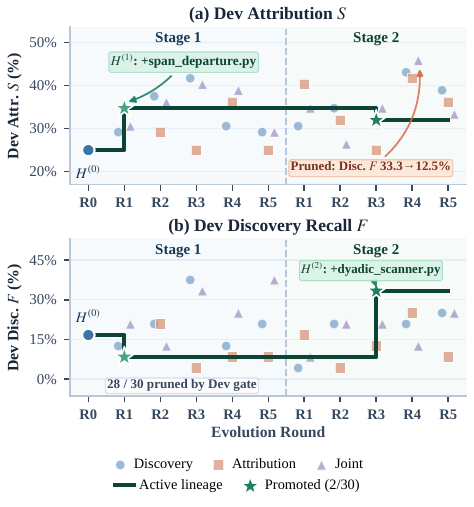}
  \caption{Evolution over 10 rounds (30 candidates) on GPT-6 Luna (S1--S2, R1--R5). \textbf{(a)}~Dev attribution $S$ and \textbf{(b)}~dev $F$ ($\rho=6, \mathrm{tIoU}=0.3$). Analyst $\Psi$ promotes two edits ($H^{(1)}$ S1 R1, $H^{(2)}$ S2 R3) and prunes 28, incl.\ S2 R4 ($45.8\%$ $S$, $F$ $33.3\%\!\to\!12.5\%$).}
  \label{fig:evolution_trajectory}
\end{figure}

\paragraph{Can controlled evolution synthesize reusable workflows without overfitting?}
Across 10 rounds on GPT-6 Luna (\cref{fig:evolution_trajectory}; 42 iter, 17 dev dialogues), analyst $\Psi$ admits 2 of 30 candidates: Stage~1 adds guidelines and \texttt{span\_departure.py} ($H^{(1)}$) for attribution, and Stage~2 adds \texttt{dyadic\_scanner.py} and \texttt{moment\_profiler.py} ($H^{(2)}$), doubling dev recall ($33.3\%$) while pruning 28 branches, including one collapsing discovery.
A $2\times 2$ ablation (\cref{fig:app_harness_ablation,tab:harness_ablation}) shows guidelines drive attribution while detectors unlock cross-family discovery on GLM ($+21.1$\,pp$^*$); $H^{(2)}$ also beats one-shot synthesis ($H_{\mathrm{one}}$) on Luna ($S$ $+8.0$\,pp$^*$, $F_6$ $+13.5$\,pp$^*$) and transferred GLM ($+5.7$\,pp$^*$, \cref{tab:oneshot_control}).
\begin{takeawaybox}[Finding 3]
\textbf{Controlled evolution curbs overfitting and pairs guidelines with Python tools.} Promoting 2 of 30 edits from aggregate dev scores preserves transfer: guidelines lift attribution, while Python detectors unlock discovery.
\end{takeawaybox}

\begin{figure*}[t]
  \centering
  \includegraphics[width=\textwidth]{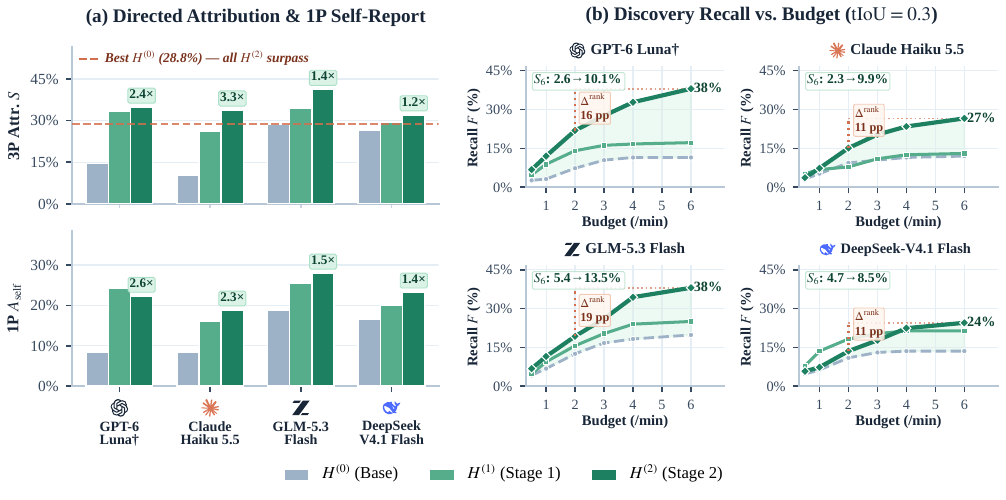}
  \caption{Evolution on GPT-6 Luna$^{\dagger}$ and zero-shot transfer (103 dialogues, 192 shifts). \textbf{(a)}~3P $S$ (top) and 1P $A_{\mathrm{self}}$ (bottom): all $H^{(2)}$ clear base ($28.8\%$). \textbf{(b)}~Discovery $F$ over $\rho\in\{0.5,\dots,6\}$ ($\mathrm{tIoU}=0.3$) and $\Delta^{\mathrm{rank}}_{2}$ (\cref{tab:evolution_main,fig:app_evolve_F,fig:app_evolve_S}).}
  \label{fig:evolution_transfer}
\end{figure*}

\paragraph{Do harnesses evolved on one frontier model transfer zero-shot across families?}
On all 103 test dialogues (\cref{tab:evolution_main,fig:evolution_transfer}a), every $H^{(2)}$ model clears the strongest base on 3P attribution at full coverage, while hidden self-reports ($A_{\mathrm{self}}$, never in evolution) rise $1.4\times$--$2.6\times$ ($1.4\times$--$2.3\times$ on others) even where observers and speakers diverge (\cref{tab:duration_strat}).
On discovery (\cref{fig:evolution_transfer}b, \cref{app:evo_transfer}), $H^{(2)}$ lifts recall $1.8\times$--$3.3\times$ (68/72 cells; $1.9\times$--$2.3\times$ over equal-density random, $1.8\times$--$3.4\times$ interior; \cref{tab:controls_4_3}), trading breadth vs.\ ranking ($\Delta^{\mathrm{rank}}_{2}$), while $H^{(1)}$ stays competitive on DeepSeek $F_2$ and Luna $\overline{S}_{\mathrm{grid}}$/$A_{\mathrm{self}}$.
Clustered 95\% CIs exclude zero on $26/28$ $H^{(0)}\!\to\!H^{(2)}$ metrics (\cref{tab:evolution_ci}), all judges agree ($24/24$, \cref{tab:judge_audit}), and $H^{(2)}$ exceeds native A/V (\mlogo{gemini}Gemini-3.6 Flash, \cref{tab:native_multimodal_controls}).
A three-rater blinded video audit on 160 cases (\cref{app:human_grounding}) matches judges $88.5\%$ ($\kappa=0.744$), replicates $H^{(0)}\!\to\!H^{(2)}$ gains (3P $+15.0$\,pp$^*$, 1P $+16.7$\,pp$^*$), and finds $87.5\%$ of 40 unannotated hits real ($97.5\%$ accurate, $0.0\%$ overreach; \cref{tab:human_grounding}).
\begin{takeawaybox}[Finding 4]
\textbf{A single evolved workflow transfers zero-shot across LLM families.} Every other model beats the strongest base model on observer shifts and lifts hidden self-reports.
\end{takeawaybox}

\begin{figure}[b!]
  \centering
  \includegraphics[width=\columnwidth]{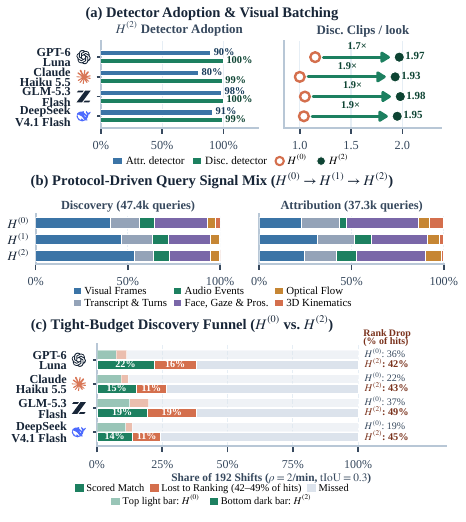}
  \vspace{-6pt}
  \caption{Audit of 3,540 trajectories (\cref{app:exec_frontiers}). \textbf{(a)}~$H^{(2)}$ adoption (\cref{tab:detector_roles}) and clips/\texttt{look}. \textbf{(b)}~Frames/audio over 3D. \textbf{(c)}~Funnel ($\rho\!=\!2, \gamma\!=\!0.3$): ranking drops $42\%$--$49\%$ of hits.}
  \label{fig:behavioral_efficiency}
\end{figure}

\paragraph{How do evolved harnesses reshape execution and compute efficiency?}
Auditing 3,540 trajectories (84.7\,k queries, 219\,k actions; \cref{fig:behavioral_efficiency,app:exec_frontiers}) shows $H^{(2)}$ standardizes inspection: every family adopts detectors zero-shot ($79.7\%$--$100.0\%$, \cref{fig:behavioral_efficiency}a) and \textbf{\emph{nearly doubles clip batching}} ($1.93$--$1.98$ clips/\texttt{look}), cutting visual calls $10\%$--$32\%$ (disc.) and $32\%$--$45\%$ (attr.) vs.\ $H^{(1)}$, and disc.\ compute $67\%$--$73\%$ on transferred models.
Agents follow \textbf{\emph{baseline-to-zoom decoupling}} (\cref{fig:app_inner_trajectory}b), converging on five core groups ($99\%$--$100\%$ of dialogues), shifting to full baselines ($77.8\%$ attr., $88.0\%$ disc.) and narrow zooms ($99.85\%$, $99.5\%$), and cutting non-frame attr.\ 3D $85\%$ (\cref{fig:behavioral_efficiency}b); vs.\ $H^{(1)}$, \textbf{\emph{three of four families cut tokens}} (vs.\ $H^{(0)}$ disc.: GLM $0.90\times$, DeepSeek $0.72\times$; Luna $2.46\times$, Haiku $3.86\times$, \cref{tab:behavioral_efficiency}).
On GLM-5.3 Flash, native sheets sharpen cues ($A_{\mathrm{beh}}$ $+3.6$\,pp to $46.9\%$) yet lower state/reason ($A_{\mathrm{st}}$ $-7.3$\,pp$^*$, $A_{\mathrm{rsn}}$ $-13.0$\,pp$^*$), 1P ($-6.2$\,pp$^*$), and $H^{(2)}$ discovery ($F_6$ $-10.4$\,pp$^*$; \cref{tab:native_multimodal_controls}), consistent with decoupling on both benchmark tasks.

\paragraph{Where does evolution effort go, and where is remaining headroom?}
Across 30 editor runs and 10 selections (\cref{app:exec_frontiers}), editors spend $66.4\%$ of actions on traces and parent files, adding $15.5\times$ more Python than Markdown ($10.9\times$ gross; 3,122 vs.\ 202 lines) in $<10$\,h (editor/analyst) while pruning 28 candidates (11 cross-task, 7 both-down, 3 describe ties, 7 both-positive on dev) and hitting $53.2\%$ on 124 quality forecasts ($80.0\%$ on attribution coverage, $60.0\%$ on discovery capacity).
On attribution, unmatched misses drop to $0.0\%$ and full 3/3 matches rise $1.9\times$--$21\times$, leaving $56.8\%$--$60.4\%$ cue and $27.6\%$--$29.7\%$ state/reason errors (\cref{app:frontiers_traces}); under tight budgets (\cref{fig:behavioral_efficiency}c), $62\%$--$76\%$ stay undetected and \textbf{\emph{ranking drops $42\%$--$49\%$ of hits}}, as only 2/30 edits targeted ranking (none after Stage~2 Round~3 widened discovery recall).
\begin{takeawaybox}[Finding 5]
\textbf{Inspection unifies; discovery and ranking stay open.} Other LLMs share detectors and batching; most shifts go missed, and tight budgets drop nearly half.
\end{takeawaybox}

\section{Conclusion}
\label{sec:conclusion}

We introduced \textbf{\emph{Agentic Behavioral Perception}} for reading fleeting nonverbal shifts in dialogue via \textsc{DyadKit} and \textsc{SubtleLens}.
Rather than scoring isolated clips or sparse frames with fixed prompts, agents actively inspect multi-minute dialogue, contrast cues against personal baselines, zoom into key moments, and cite multimodal observations.
Controlled evolution on one model builds compact Python detectors and guidelines that transfer zero-shot across other families, lifting discovery, attribution, and private self-reports while reducing redundant visual calls.
Externalizing observation into readable code and concise rules provides a reusable, sample-efficient foundation for dyadic behavioral analysis across model families, while broad shift discovery and tight-budget ranking remain open.

\paragraph{Limitations and Future Work.}
External nonverbal cues inherently underdetermine private internal states: a brief smile or pause can carry very different meanings across speakers, relationships, and social norms, and third-person observers naturally diverge from speakers' own accounts.
Our evaluation focuses on offline English dyadic conversations with session-local baselines rather than open-ended live interaction across long-term relationships.
Looking ahead, advancing behavioral perception invites richer cross-cultural and multi-party settings, deeper integration between native multimodal foundation models and inspectable reasoning workflows, and human-centered governance frameworks for responsible social AI (\cref{app:limitations}).

\section*{Software and Data}
We will release the \textsc{DyadKit} toolkit, the \textsc{SubtleLens} evaluation and harness-evolution codebase, and all evolved harnesses ($H^{(0)}, H^{(1)}, H^{(2)}$) upon publication, while the underlying Seamless Interaction dataset remains available under its original \href{https://creativecommons.org/licenses/by-nc/4.0/}{CC-BY-NC 4.0} research license.

\section*{AI Use Statement}
Beyond the models evaluated in this work (Sections~3--5, Appendices~B and~F), AI tools were used to assist with manuscript preparation, language refinement, and code development.
The authors take full responsibility for all technical content, experimental results, code, and conclusions.

\section*{Impact Statement}
This work frames subtle nonverbal shifts in face-to-face dialogue as an inspectable, context-grounded investigation problem rather than opaque clip classification.
Grounded dyadic analysis can support consented behavioral science, clinical and communication training, accessibility tools that explain subtle conversational cues, and interactive systems that detect hesitation or misunderstanding from full dialogue context.
Our results also identify three deployment risks.
Strong cross-model agreement paired with low human alignment under unguided harnesses shows that automated observers can corroborate one another while missing human-meaningful behavior.
Because pixel-free motion streams retain over $90\%$ of video timing recall, removing RGB frames does not remove behavioral sensitivity; privacy governance must cover derived kinematic and acoustic streams alongside raw video.
Even with evolved harnesses, external cues underdetermine internal states, making unconsented monitoring or high-stakes screening (such as hiring, surveillance, or deception detection) scientifically unsupported and ethically unacceptable.
Externalizing inspection into readable rules, compact Python detectors, and cited multimodal observations allows practitioners to audit, constrain, or disable specific perceptual routines alongside anonymity and anti-stereotyping guardrails, complementing informed consent, cross-cultural validation, and institutional limits against coercive use.

\bibliography{reference}

\begin{thebibliography}{84}
\providecommand{\natexlab}[1]{#1}
\providecommand{\url}[1]{\texttt{#1}}
\expandafter\ifx\csname urlstyle\endcsname\relax
  \providecommand{\doi}[1]{doi: #1}\else
  \providecommand{\doi}{doi: \begingroup \urlstyle{rm}\Url}\fi

\bibitem[Abdelrahman et~al.(2023)Abdelrahman, Hempel, Khalifa, Al-Hamadi, and Dinges]{abdelrahman2022l2cs}
Abdelrahman, A.~A., Hempel, T., Khalifa, A., Al-Hamadi, A., and Dinges, L.
\newblock {L2CS-Net}: Fine-grained gaze estimation in unconstrained environments.
\newblock In \emph{Proceedings of the International Conference on Frontiers of Signal Processing (ICFSP)}, pp.\  98--102, 2023.

\bibitem[Agrawal et~al.(2026)Agrawal, Tan, Soylu, Ziems, Khare, Opsahl-Ong, Singhvi, Shandilya, Ryan, Jiang, Potts, Sen, Dimakis, Stoica, Klein, Zaharia, and Khattab]{agrawal2026gepa}
Agrawal, L.~A., Tan, S., Soylu, D., Ziems, N., Khare, R., Opsahl-Ong, K., Singhvi, A., Shandilya, H., Ryan, M.~J., Jiang, M., Potts, C., Sen, K., Dimakis, A.~G., Stoica, I., Klein, D., Zaharia, M., and Khattab, O.
\newblock {GEPA}: Reflective prompt evolution can outperform reinforcement learning.
\newblock In \emph{International Conference on Learning Representations (ICLR)}, 2026.

\bibitem[Agrawal et~al.(2025)Agrawal, Akinyemi, Alvero, Behrooz, Buffalini, Carlucci, Chen, Chen, Chen, Cheng, Chowdary, Chuang, D'Avirro, Daly, Dong, Duppenthaler, Gao, Girard, Gleize, Gomez, Gong, Govindarajan, Han, He, Hernandez, Hristov, Huang, Inaguma, Jain, Janardhan, Jia, Klaiber, Kovachev, Kumar, Li, Li, Litvin, Liu, Ma, Ma, Ma, Ma, Mantovani, Miglani, Mohan, Morency, Ng, Ng, Nguyen, Oberai, Peloquin, Pino, Popovic, Poursaeed, Prada, Rakotoarison, Ranjan, Richard, Ropers, Saleem, Sharma, Shcherbyna, Shen, Shen, Stathopoulos, Sun, Tomasello, Tran, Turkatenko, Wan, Wang, Wang, Williamson, Wood, Xiang, Yang, Yao, Zhang, Zhang, Zhang, Zheng, Zhyzheria, Zikes, and Zollhoefer]{agrawal2025seamless}
Agrawal, V., Akinyemi, A., Alvero, K., Behrooz, M., Buffalini, J., Carlucci, F.~M., Chen, J., Chen, J., Chen, Z., Cheng, S., Chowdary, P., Chuang, J., D'Avirro, A., Daly, J., Dong, N., Duppenthaler, M., Gao, C., Girard, J., Gleize, M., Gomez, S., Gong, H., Govindarajan, S., Han, B., He, S., Hernandez, D., Hristov, Y., Huang, R., Inaguma, H., Jain, S., Janardhan, R., Jia, Q., Klaiber, C., Kovachev, D., Kumar, M., Li, H., Li, Y., Litvin, P., Liu, W., Ma, G., Ma, J., Ma, M., Ma, X., Mantovani, L., Miglani, S., Mohan, S., Morency, L.-P., Ng, E., Ng, K.-W., Nguyen, T.~A., Oberai, A., Peloquin, B., Pino, J., Popovic, J., Poursaeed, O., Prada, F., Rakotoarison, A., Ranjan, R., Richard, A., Ropers, C., Saleem, S., Sharma, V., Shcherbyna, A., Shen, J., Shen, J., Stathopoulos, A., Sun, A., Tomasello, P., Tran, T., Turkatenko, A., Wan, B., Wang, C., Wang, J., Williamson, M., Wood, C., Xiang, T., Yang, Y., Yao, J., Zhang, C., Zhang, J., Zhang, X., Zheng, J., Zhyzheria, P., Zikes, J., and Zollhoefer, M.
\newblock Seamless interaction: Dyadic audiovisual motion modeling and large-scale dataset.
\newblock \emph{arXiv preprint arXiv:2506.22554}, 2025.

\bibitem[Ambady \& Rosenthal(1992)Ambady and Rosenthal]{ambady1992thin}
Ambady, N. and Rosenthal, R.
\newblock Thin slices of expressive behavior as predictors of interpersonal consequences: A meta-analysis.
\newblock \emph{Psychological Bulletin}, 111\penalty0 (2):\penalty0 256--274, 1992.

\bibitem[Baevski et~al.(2020)Baevski, Zhou, Mohamed, and Auli]{baevski2020wav2vec}
Baevski, A., Zhou, H., Mohamed, A., and Auli, M.
\newblock wav2vec 2.0: A framework for self-supervised learning of speech representations.
\newblock In \emph{Advances in Neural Information Processing Systems (NeurIPS)}, volume~33, pp.\  12449--12460, 2020.

\bibitem[Barrett et~al.(2019)Barrett, Adolphs, Marsella, Martinez, and Pollak]{barrett2019emotional}
Barrett, L.~F., Adolphs, R., Marsella, S., Martinez, A.~M., and Pollak, S.~D.
\newblock Emotional expressions reconsidered: Challenges to inferring emotion from human facial movements.
\newblock \emph{Psychological Science in the Public Interest}, 20\penalty0 (1):\penalty0 1--68, 2019.

\bibitem[Bavelas et~al.(2000)Bavelas, Coates, and Johnson]{bavelas2000listeners}
Bavelas, J.~B., Coates, L., and Johnson, T.
\newblock Listeners as co-narrators.
\newblock \emph{Journal of Personality and Social Psychology}, 79\penalty0 (6):\penalty0 941--952, 2000.

\bibitem[Bazarevsky et~al.(2019)Bazarevsky, Kartynnik, Vakunov, Raveendran, and Grundmann]{bazarevsky2019blazeface}
Bazarevsky, V., Kartynnik, Y., Vakunov, A., Raveendran, K., and Grundmann, M.
\newblock {BlazeFace}: Sub-millisecond neural face detection on mobile {GPUs}.
\newblock \emph{arXiv preprint arXiv:1907.05047}, 2019.

\bibitem[Brunswik(1956)]{brunswik1956perception}
Brunswik, E.
\newblock \emph{Perception and the Representative Design of Psychological Experiments}.
\newblock University of California Press, 2nd edition, 1956.

\bibitem[Burgoon(1993)]{burgoon1993interpersonal}
Burgoon, J.~K.
\newblock Interpersonal expectations, expectancy violations, and emotional communication.
\newblock \emph{Journal of Language and Social Psychology}, 12\penalty0 (1--2):\penalty0 30--48, 1993.

\bibitem[Caba~Heilbron et~al.(2015)Caba~Heilbron, Escorcia, Ghanem, and Carlos~Niebles]{caba2015activitynet}
Caba~Heilbron, F., Escorcia, V., Ghanem, B., and Carlos~Niebles, J.
\newblock {ActivityNet}: A large-scale video benchmark for human activity understanding.
\newblock In \emph{Proceedings of the IEEE Conference on Computer Vision and Pattern Recognition (CVPR)}, pp.\  961--970, 2015.

\bibitem[Chang et~al.(2024)Chang, Yin, Li, Tran, and Soleymani]{chang2024libreface}
Chang, D., Yin, Y., Li, Z., Tran, M., and Soleymani, M.
\newblock {LibreFace}: An open-source toolkit for deep facial expression analysis.
\newblock In \emph{Proceedings of the IEEE/CVF Winter Conference on Applications of Computer Vision (WACV)}, 2024.

\bibitem[Chaubey et~al.(2026)Chaubey, Pang, Siniukov, and Soleymani]{chaubey2026avere}
Chaubey, A., Pang, J., Siniukov, M., and Soleymani, M.
\newblock {AVERE}: Improving audiovisual emotion reasoning with preference optimization.
\newblock In \emph{International Conference on Learning Representations (ICLR)}, 2026.

\bibitem[Chen et~al.(2025)Chen, Yue, Chen, Wang, Liu, Li, and Wang]{chen2025lvagent}
Chen, B., Yue, Z., Chen, S., Wang, Z., Liu, Y., Li, P., and Wang, Y.
\newblock {LVAgent}: Long video understanding by multi-round dynamical collaboration of {MLLM} agents.
\newblock In \emph{Proceedings of the IEEE/CVF International Conference on Computer Vision (ICCV)}, pp.\  20237--20246, 2025.

\bibitem[Chen et~al.(2026)Chen, Li, Hao, Tan, Niu, Chen, Liu, Zhang, and Wang]{2611.psychevolve}
Chen, J., Li, W., Hao, Y., Tan, Y., Niu, T., Chen, Y., Liu, P., Zhang, L., and Wang, M.
\newblock {PsychEvolve}: Subtle cues must keep earning their influence if full-duplex agents are to reason psychologically and evolve.
\newblock alphaXiv, 2026.
\newblock URL \url{https://www.alphaxiv.org/abs/2611.psychevolve}.
\newblock DOI: 10.83249/synd-5681.

\bibitem[Dael et~al.(2012)Dael, Mortillaro, and Scherer]{dael2012emotionexpr}
Dael, N., Mortillaro, M., and Scherer, K.~R.
\newblock Emotion expression in body action and posture.
\newblock \emph{Emotion}, 12\penalty0 (5):\penalty0 1085--1101, 2012.

\bibitem[Dan{\v{e}}{\v{c}}ek et~al.(2022)Dan{\v{e}}{\v{c}}ek, Black, and Bolkart]{danecek2022emoca}
Dan{\v{e}}{\v{c}}ek, R., Black, M.~J., and Bolkart, T.
\newblock {EMOCA}: Emotion driven monocular face capture and animation.
\newblock In \emph{Proceedings of the IEEE/CVF Conference on Computer Vision and Pattern Recognition (CVPR)}, 2022.

\bibitem[Ding et~al.(2021)Ding, Zhang, Ma, Han, Ding, and Sun]{ding2021repvgg}
Ding, X., Zhang, X., Ma, N., Han, J., Ding, G., and Sun, J.
\newblock {RepVGG}: Making {VGG}-style {ConvNets} great again.
\newblock In \emph{Proceedings of the IEEE/CVF Conference on Computer Vision and Pattern Recognition (CVPR)}, 2021.

\bibitem[Ekman(2003)]{ekman2003emotions}
Ekman, P.
\newblock \emph{Emotions Revealed: Recognizing Faces and Feelings to Improve Communication and Emotional Life}.
\newblock Times Books, 2003.

\bibitem[Ekman \& Friesen(1969)Ekman and Friesen]{ekman1969nonverbal}
Ekman, P. and Friesen, W.~V.
\newblock Nonverbal leakage and clues to deception.
\newblock \emph{Psychiatry}, 32\penalty0 (1):\penalty0 88--106, 1969.

\bibitem[Fan et~al.(2026)Fan, Zhang, Ma, Hu, Wang, Song, Liu, Zamani, and Wang]{fan2026harness}
Fan, R.-Z., Zhang, Z., Ma, S., Hu, Y., Wang, S., Song, K., Liu, F., Zamani, H., and Wang, X.
\newblock An empirical study of harness design for coding agents.
\newblock \emph{arXiv preprint arXiv:2609.20804}, 2026.

\bibitem[Fan et~al.(2024)Fan, Ma, Wu, Du, Li, Gao, and Li]{fan2024videoagent}
Fan, Y., Ma, X., Wu, R., Du, Y., Li, J., Gao, Z., and Li, Q.
\newblock {VideoAgent}: A memory-augmented multimodal agent for video understanding.
\newblock In \emph{European Conference on Computer Vision (ECCV)}, 2024.

\bibitem[Gemmeke et~al.(2017)Gemmeke, Ellis, Freedman, Jansen, Lawrence, Moore, Plakal, and Ritter]{gemmeke2017audioset}
Gemmeke, J.~F., Ellis, D. P.~W., Freedman, D., Jansen, A., Lawrence, W., Moore, R.~C., Plakal, M., and Ritter, M.
\newblock Audio set: An ontology and human-labeled dataset for audio events.
\newblock In \emph{Proceedings of the IEEE International Conference on Acoustics, Speech and Signal Processing (ICASSP)}, pp.\  776--780, 2017.

\bibitem[Guo et~al.(2024)Guo, Li, Hu, Zhang, and Wang]{guo2024benchmarking}
Guo, D., Li, K., Hu, B., Zhang, Y., and Wang, M.
\newblock Benchmarking micro-action recognition: Dataset, methods, and applications.
\newblock \emph{IEEE Transactions on Circuits and Systems for Video Technology}, 34\penalty0 (7):\penalty0 6238--6252, 2024.

\bibitem[Guo et~al.(2022)Guo, Deng, Lattas, and Zafeiriou]{guo2022scrfd}
Guo, J., Deng, J., Lattas, A., and Zafeiriou, S.
\newblock Sample and computation redistribution for efficient face detection.
\newblock In \emph{International Conference on Learning Representations (ICLR)}, 2022.

\bibitem[Han et~al.(2026)Han, Zhu, Tong, Shao, Song, Wang, Chen, Lu, and Yang]{han2026oppo}
Han, Z., Zhu, B., Tong, W., Shao, P., Song, P., Wang, X., Chen, J., Lu, L., and Yang, X.
\newblock Omni-perception policy optimization for multimodal emotion reasoning.
\newblock In \emph{Proceedings of the International Conference on Machine Learning (ICML)}, volume 306, pp.\  40269--40294, 2026.

\bibitem[Hao et~al.(2026)Hao, Liu, Wei, Yang, Guo, and Wang]{hao2026new}
Hao, Y., Liu, P., Wei, X., Yang, X., Guo, D., and Wang, M.
\newblock A new multi-domain benchmark for micro-action recognition and detection.
\newblock \emph{arXiv preprint arXiv:2606.14096}, 2026.

\bibitem[Hayes \& Krippendorff(2007)Hayes and Krippendorff]{hayes2007answering}
Hayes, A.~F. and Krippendorff, K.
\newblock Answering the call for a standard reliability measure for coding data.
\newblock \emph{Communication Methods and Measures}, 1\penalty0 (1):\penalty0 77--89, 2007.

\bibitem[Hu et~al.(2025)Hu, Lu, and Clune]{hu2025automated}
Hu, S., Lu, C., and Clune, J.
\newblock Automated design of agentic systems.
\newblock In \emph{International Conference on Learning Representations (ICLR)}, 2025.

\bibitem[Jadoul et~al.(2018)Jadoul, Thompson, and de~Boer]{jadoul2018parselmouth}
Jadoul, Y., Thompson, B., and de~Boer, B.
\newblock Introducing {Parselmouth}: A {Python} interface to {Praat}.
\newblock \emph{Journal of Phonetics}, 71:\penalty0 1--15, 2018.

\bibitem[Jung et~al.(2024)Jung, Lee, Nam, Rho, Kim, Jang, and Chung]{jung2024talknce}
Jung, C., Lee, S., Nam, K., Rho, K., Kim, Y.~J., Jang, Y., and Chung, J.~S.
\newblock {TalkNCE}: Improving active speaker detection with talk-aware contrastive learning.
\newblock In \emph{Proceedings of the IEEE International Conference on Acoustics, Speech and Signal Processing (ICASSP)}, 2024.

\bibitem[Kartynnik et~al.(2019)Kartynnik, Ablavatski, Grishchenko, and Grundmann]{kartynnik2019facemesh}
Kartynnik, Y., Ablavatski, A., Grishchenko, I., and Grundmann, M.
\newblock Real-time facial surface geometry from monocular video on mobile {GPUs}.
\newblock \emph{arXiv preprint arXiv:1907.06724}, 2019.

\bibitem[Kellnhofer et~al.(2019)Kellnhofer, Recasens, Stent, Matusik, and Torralba]{kellnhofer2019gaze360}
Kellnhofer, P., Recasens, A., Stent, S., Matusik, W., and Torralba, A.
\newblock {Gaze360}: Physically unconstrained gaze estimation in the wild.
\newblock In \emph{Proceedings of the IEEE/CVF International Conference on Computer Vision (ICCV)}, pp.\  6912--6921, 2019.

\bibitem[Kendon(2004)]{kendon2004gesture}
Kendon, A.
\newblock \emph{Gesture: Visible Action as Utterance}.
\newblock Cambridge University Press, 2004.

\bibitem[Khattab et~al.(2024)Khattab, Singhvi, Maheshwari, Zhang, Santhanam, Vardhamanan, Haq, Sharma, Joshi, Moazam, Miller, Zaharia, and Potts]{khattab2024dspy}
Khattab, O., Singhvi, A., Maheshwari, P., Zhang, Z., Santhanam, K., Vardhamanan, S., Haq, S., Sharma, A., Joshi, T., Moazam, H., Miller, H., Zaharia, M., and Potts, C.
\newblock {DSPy}: Compiling declarative language model calls into state-of-the-art pipelines.
\newblock In \emph{International Conference on Learning Representations (ICLR)}, 2024.

\bibitem[Kong et~al.(2020)Kong, Cao, Iqbal, Wang, Wang, and Plumbley]{kong2020panns}
Kong, Q., Cao, Y., Iqbal, T., Wang, Y., Wang, W., and Plumbley, M.~D.
\newblock {PANNs}: Large-scale pretrained audio neural networks for audio pattern recognition.
\newblock \emph{IEEE/ACM Transactions on Audio, Speech, and Language Processing}, 28:\penalty0 2880--2894, 2020.

\bibitem[Kroeger et~al.(2016)Kroeger, Timofte, Dai, and Van~Gool]{kroeger2016dis}
Kroeger, T., Timofte, R., Dai, D., and Van~Gool, L.
\newblock Fast optical flow using dense inverse search.
\newblock In \emph{European Conference on Computer Vision (ECCV)}, pp.\  471--488, 2016.

\bibitem[Lee et~al.(2026)Lee, Nair, Zhang, Lee, Khattab, and Finn]{lee2026metaharness}
Lee, Y., Nair, R., Zhang, Q., Lee, K., Khattab, O., and Finn, C.
\newblock {Meta-Harness}: End-to-end optimization of model harnesses.
\newblock In \emph{Conference on Language Models (COLM)}, 2026.

\bibitem[Li et~al.(2025)Li, Liu, Guo, Wang, Wu, Fan, and Wang]{li2025mmad}
Li, K., Liu, P., Guo, D., Wang, F., Wu, Z., Fan, H., and Wang, M.
\newblock {MMAD}: Multi-label micro-action detection in videos.
\newblock In \emph{Proceedings of the IEEE/CVF International Conference on Computer Vision (ICCV)}, pp.\  13225--13236, 2025.

\bibitem[Li et~al.(2026)Li, Gu, Wang, Wu, Fan, and Guo]{li2026mabench}
Li, K., Gu, J., Wang, F., Wu, Z., Fan, H., and Guo, D.
\newblock {MA-Bench}: Towards fine-grained micro-action understanding.
\newblock In \emph{Proceedings of the IEEE/CVF Conference on Computer Vision and Pattern Recognition (CVPR)}, pp.\  20118--20128, 2026.

\bibitem[Li et~al.(2017)Li, Bolkart, Black, Li, and Romero]{li2017flame}
Li, T., Bolkart, T., Black, M.~J., Li, H., and Romero, J.
\newblock Learning a model of facial shape and expression from {4D} scans.
\newblock \emph{ACM Transactions on Graphics}, 36\penalty0 (6):\penalty0 194:1--194:17, 2017.

\bibitem[Liu et~al.(2021)Liu, Shi, Chen, Yu, Li, and Zhao]{liu2021imigue}
Liu, X., Shi, H., Chen, H., Yu, Z., Li, X., and Zhao, G.
\newblock {iMiGUE}: An identity-free video dataset for micro-gesture understanding and emotion analysis.
\newblock In \emph{Proceedings of the IEEE/CVF Conference on Computer Vision and Pattern Recognition (CVPR)}, pp.\  10626--10637, 2021.

\bibitem[Lugaresi et~al.(2019)Lugaresi, Tang, Nash, McClanahan, Uboweja, Hays, Zhang, Chang, Yong, Lee, Chang, Hua, Georg, and Grundmann]{lugaresi2019mediapipe}
Lugaresi, C., Tang, J., Nash, H., McClanahan, C., Uboweja, E., Hays, M., Zhang, F., Chang, C.-L., Yong, M.~G., Lee, J., Chang, W.-T., Hua, W., Georg, M., and Grundmann, M.
\newblock {MediaPipe}: A framework for building perception pipelines.
\newblock \emph{arXiv preprint arXiv:1906.08172}, 2019.

\bibitem[Ma et~al.(2026)Ma, Guo, Agrawal, Gupta, Liang, Salakhutdinov, and Morency]{ma2026videoactiveperception}
Ma, M.~Q., Guo, W., Agrawal, A., Gupta, A., Liang, P.~P., Salakhutdinov, R., and Morency, L.-P.
\newblock Video active perception: Effective inference-time long-form video understanding with vision-language models.
\newblock \emph{arXiv preprint arXiv:2605.01662}, 2026.

\bibitem[Ma et~al.(2025)Ma, Gou, Shi, Sun, Li, Rezatofighi, and Cai]{ma2025drvideo}
Ma, Z., Gou, C., Shi, H., Sun, B., Li, S., Rezatofighi, H., and Cai, J.
\newblock {DrVideo}: Document retrieval based long video understanding.
\newblock In \emph{Proceedings of the IEEE/CVF Conference on Computer Vision and Pattern Recognition (CVPR)}, 2025.

\bibitem[Mathur et~al.(2024)Mathur, Liang, and Morency]{mathur2024social}
Mathur, L., Liang, P.~P., and Morency, L.-P.
\newblock Advancing social intelligence in {AI} agents: Technical challenges and open questions.
\newblock In \emph{Proceedings of the Conference on Empirical Methods in Natural Language Processing (EMNLP)}, pp.\  20541--20560, 2024.

\bibitem[Mavadati et~al.(2013)Mavadati, Mahoor, Bartlett, Trinh, and Cohn]{mavadati2013disfa}
Mavadati, S.~M., Mahoor, M.~H., Bartlett, K., Trinh, P., and Cohn, J.~F.
\newblock {DISFA}: A spontaneous facial action intensity database.
\newblock \emph{IEEE Transactions on Affective Computing}, 4\penalty0 (2):\penalty0 151--160, 2013.

\bibitem[Mazumdar et~al.(2026)Mazumdar, Park, Roy, Srihari, Wang, Zhou, Wang, Nagano, and De~Mello]{mazumdar2026videofdb}
Mazumdar, A., Park, S., Roy, R., Srihari, N., Wang, S., Zhou, Y., Wang, J., Nagano, K., and De~Mello, S.
\newblock {VideoFDB}: Evaluating full-duplex vision-speech capabilities in conversational agents.
\newblock \emph{arXiv preprint arXiv:2605.30256}, 2026.

\bibitem[Mollahosseini et~al.(2019)Mollahosseini, Hasani, and Mahoor]{mollahosseini2019affectnet}
Mollahosseini, A., Hasani, B., and Mahoor, M.~H.
\newblock {AffectNet}: A database for facial expression, valence, and arousal computing in the wild.
\newblock \emph{IEEE Transactions on Affective Computing}, 10\penalty0 (1):\penalty0 18--31, 2019.

\bibitem[Moors et~al.(2013)Moors, Ellsworth, Scherer, and Frijda]{moors2013appraisal}
Moors, A., Ellsworth, P.~C., Scherer, K.~R., and Frijda, N.~H.
\newblock Appraisal theories of emotion: State of the art and future development.
\newblock \emph{Emotion Review}, 5\penalty0 (2):\penalty0 119--124, 2013.

\bibitem[Nagano et~al.(2026)Nagano, Liu, Park, Li, Mazumdar, Jacobsen, Wang, Stengel, Roy, Cheung, See, and De~Mello]{nagano2026dyaplex}
Nagano, K., Liu, H., Park, S., Li, T., Mazumdar, A., Jacobsen, C., Wang, S., Stengel, M., Roy, R., Cheung, K.~C., See, S., and De~Mello, S.
\newblock {DyaPlex}: Full-duplex speech-motion model for dyadic interaction.
\newblock In \emph{Advances in Neural Information Processing Systems (NeurIPS)}, 2026.

\bibitem[Ng et~al.(2022)Ng, Joo, Hu, Li, Darrell, Kanazawa, and Ginosar]{ng2022learning}
Ng, E., Joo, H., Hu, L., Li, H., Darrell, T., Kanazawa, A., and Ginosar, S.
\newblock Learning to listen: Modeling non-deterministic dyadic facial motion.
\newblock In \emph{Proceedings of the IEEE/CVF Conference on Computer Vision and Pattern Recognition (CVPR)}, pp.\  20363--20373, 2022.

\bibitem[Pavlakos et~al.(2019)Pavlakos, Choutas, Ghorbani, Bolkart, Osman, Tzionas, and Black]{pavlakos2019expressive}
Pavlakos, G., Choutas, V., Ghorbani, N., Bolkart, T., Osman, A. A.~A., Tzionas, D., and Black, M.~J.
\newblock Expressive body capture: {3D} hands, face, and body from a single image.
\newblock In \emph{Proceedings of the IEEE/CVF Conference on Computer Vision and Pattern Recognition (CVPR)}, pp.\  10975--10985, 2019.

\bibitem[Porter \& ten Brinke(2008)Porter and ten Brinke]{porter2008reading}
Porter, S. and ten Brinke, L.
\newblock Reading between the lies: Identifying concealed and falsified emotions in universal facial expressions.
\newblock \emph{Psychological Science}, 19\penalty0 (5):\penalty0 508--514, 2008.

\bibitem[Quan et~al.(2026)Quan, Ding, Yong, Zhang, Wang, and Chin]{quan2026pair}
Quan, K., Ding, Z., Yong, J., Zhang, Q., Wang, D., and Chin, J.
\newblock {PAIR}: Perceptual affective inference and regulation in a real-time multimodal conversational agent.
\newblock \emph{arXiv preprint arXiv:2610.07523}, 2026.

\bibitem[Radford et~al.(2023)Radford, Kim, Xu, Brockman, McLeavey, and Sutskever]{radford2023whisper}
Radford, A., Kim, J.~W., Xu, T., Brockman, G., McLeavey, C., and Sutskever, I.
\newblock Robust speech recognition via large-scale weak supervision.
\newblock In \emph{Proceedings of the International Conference on Machine Learning (ICML)}, volume 202, pp.\  28492--28518, 2023.

\bibitem[Russell(2003)]{russell2003core}
Russell, J.~A.
\newblock Core affect and the psychological construction of emotion.
\newblock \emph{Psychological Review}, 110\penalty0 (1):\penalty0 145--172, 2003.

\bibitem[Scherer(2003)]{scherer2003vocal}
Scherer, K.~R.
\newblock Vocal communication of emotion: A review of research paradigms.
\newblock \emph{Speech Communication}, 40\penalty0 (1--2):\penalty0 227--256, 2003.

\bibitem[Sharma et~al.(2023)Sharma, Lin, Miner, Atkins, and Althoff]{sharma2023human}
Sharma, A., Lin, I.~W., Miner, A.~S., Atkins, D.~C., and Althoff, T.
\newblock Human--{AI} collaboration enables more empathic conversations in text-based peer-to-peer mental health support.
\newblock \emph{Nature Machine Intelligence}, 5\penalty0 (1):\penalty0 46--57, 2023.

\bibitem[Shinn et~al.(2023)Shinn, Cassano, Gopinath, Narasimhan, and Yao]{shinn2023reflexion}
Shinn, N., Cassano, F., Gopinath, A., Narasimhan, K., and Yao, S.
\newblock Reflexion: Language agents with verbal reinforcement learning.
\newblock In \emph{Advances in Neural Information Processing Systems (NeurIPS)}, volume~36, pp.\  8634--8652, 2023.

\bibitem[Stade et~al.(2024)Stade, Stirman, Ungar, Boland, Schwartz, Yaden, Sedoc, DeRubeis, Willer, and Eichstaedt]{stade2024large}
Stade, E.~C., Stirman, S.~W., Ungar, L.~H., Boland, C.~L., Schwartz, H.~A., Yaden, D.~B., Sedoc, J., DeRubeis, R.~J., Willer, R., and Eichstaedt, J.~C.
\newblock Large language models could change the future of behavioral healthcare: A proposal for responsible development and evaluation.
\newblock \emph{npj Mental Health Research}, 3\penalty0 (1):\penalty0 12, 2024.

\bibitem[Stivers et~al.(2009)Stivers, Enfield, Brown, Englert, Hayashi, Heinemann, Hoymann, Rossano, de~Ruiter, Yoon, and Levinson]{stivers2009universals}
Stivers, T., Enfield, N.~J., Brown, P., Englert, C., Hayashi, M., Heinemann, T., Hoymann, G., Rossano, F., de~Ruiter, J.~P., Yoon, K.-E., and Levinson, S.~C.
\newblock Universals and cultural variation in turn-taking in conversation.
\newblock \emph{Proceedings of the National Academy of Sciences (PNAS)}, 106\penalty0 (26):\penalty0 10587--10592, 2009.

\bibitem[Ursekar et~al.(2026)Ursekar, Shanker, Chatrath, Xue, and Denton]{ursekar2026vero}
Ursekar, V., Shanker, A., Chatrath, V., Xue, Y., and Denton, S.~M.
\newblock {VeRO}: A harness for agents to optimize agents.
\newblock In \emph{Proceedings of the International Conference on Machine Learning (ICML)}, 2026.

\bibitem[Wang et~al.(2026{\natexlab{a}})Wang, Xia, Ma, Song, Zhang, Wang, Xu, and Yu]{wang2026gmot}
Wang, T., Xia, W., Ma, H., Song, Z., Zhang, J., Wang, Z., Xu, Y., and Yu, Z.
\newblock {GMoT}: Gated motion-aware tokenization for fine-grained micro-gesture video reasoning with multimodal {LLMs}.
\newblock In \emph{Proceedings of the ACM International Conference on Multimedia (ACM MM)}, pp.\  10596--10605, 2026{\natexlab{a}}.

\bibitem[Wang et~al.(2025{\natexlab{a}})Wang, Yu, Stengel-Eskin, Yoon, Cheng, Bertasius, and Bansal]{wang2025videotree}
Wang, Z., Yu, S., Stengel-Eskin, E., Yoon, J., Cheng, F., Bertasius, G., and Bansal, M.
\newblock {VideoTree}: Adaptive tree-based video representation for {LLM} reasoning on long videos.
\newblock In \emph{Proceedings of the IEEE/CVF Conference on Computer Vision and Pattern Recognition (CVPR)}, 2025{\natexlab{a}}.

\bibitem[Wang et~al.(2026{\natexlab{b}})Wang, Zhou, Wang, Li, Xiong, Savarese, Bansal, Ryoo, and Niebles]{wang2025activevideoperception}
Wang, Z., Zhou, H., Wang, S., Li, J., Xiong, C., Savarese, S., Bansal, M., Ryoo, M.~S., and Niebles, J.~C.
\newblock Active video perception: Iterative evidence seeking for agentic long video understanding.
\newblock In \emph{Proceedings of the IEEE/CVF Conference on Computer Vision and Pattern Recognition (CVPR) Findings}, 2026{\natexlab{b}}.

\bibitem[Wang et~al.(2025{\natexlab{b}})Wang, Mao, Fried, and Neubig]{wang2025agent}
Wang, Z.~Z., Mao, J., Fried, D., and Neubig, G.
\newblock Agent workflow memory.
\newblock In \emph{Proceedings of the International Conference on Machine Learning (ICML)}, volume 267, pp.\  63897--63911, 2025{\natexlab{b}}.

\bibitem[Wu et~al.(2026)Wu, Liu, Lin, Zhu, Zhu, Li, and Li]{wu2026pear}
Wu, J., Liu, Y., Lin, L., Zhu, Y., Zhu, L., Li, J., and Li, Y.
\newblock {PEAR}: Pixel-aligned expressive {humAn} mesh recovery.
\newblock In \emph{Proceedings of the ACM SIGGRAPH Conference Papers}, pp.\  1--12, 2026.

\bibitem[Xia et~al.(2026)Xia, Chen, Wang, Liu, Zeng, Wang, Han, Zhou, Zhao, Chen, Zheng, Xie, and Yao]{xia2026skillrl}
Xia, P., Chen, J., Wang, H., Liu, J., Zeng, K., Wang, Y., Han, S., Zhou, Y., Zhao, X., Chen, H., Zheng, Z., Xie, C., and Yao, H.
\newblock {SkillRL}: Evolving agents via recursive skill-augmented reinforcement learning.
\newblock In \emph{Advances in Neural Information Processing Systems (NeurIPS)}, 2026.

\bibitem[Xing et~al.(2026)Xing, Xu, Wang, He, Ma, Yang, Chu, Xu, Lin, Fu, and Heng]{xing2026native}
Xing, Z., Xu, R., Wang, Y., He, J., Ma, Z., Yang, Q., Chu, Y., Xu, J., Lin, J., Fu, C.-W., and Heng, P.-A.
\newblock Native active perception as reasoning for omni-modal understanding.
\newblock In \emph{Proceedings of the International Conference on Machine Learning (ICML)}, 2026.

\bibitem[Xu et~al.(2026)Xu, Chen, CuiZhu, Mishra, Ming, Yu, Han, Lee, and Pfister]{xu2026harness}
Xu, R., Chen, Y., CuiZhu, Z., Mishra, B.~D., Ming, Y., Yu, H., Han, R., Lee, C.-Y., and Pfister, T.
\newblock {Harness$^2$}: Recursive agent harnessing for an open world.
\newblock \emph{arXiv preprint arXiv:2610.14224}, 2026.

\bibitem[Yan et~al.(2014)Yan, Li, Wang, Zhao, Liu, Chen, and Fu]{yan2014casme}
Yan, W.-J., Li, X., Wang, S.-J., Zhao, G., Liu, Y.-J., Chen, Y.-H., and Fu, X.
\newblock {CASME II}: An improved spontaneous micro-expression database and the baseline evaluation.
\newblock \emph{PLoS ONE}, 9\penalty0 (1):\penalty0 e86041, 2014.

\bibitem[Yan et~al.(2026)Yan, Xu, Yu, Zuo, Chen, Xiang, Geng, Tao, and Wang]{yan2026psyevo}
Yan, Y., Xu, S., Yu, J., Zuo, M., Chen, L., Xiang, N., Geng, H., Tao, D., and Wang, M.
\newblock {PsyEvo}: A personalized counseling agent that self-evolves at test time.
\newblock \emph{arXiv preprint arXiv:2610.02885}, 2026.

\bibitem[Yang et~al.(2026)Yang, Gong, Huang, Yang, Zhou, Huang, Li, Gao, Dai, Liu, Qiu, Yang, Chen, Yang, and Luo]{yang2026skillopt}
Yang, Y., Gong, Z., Huang, W., Yang, Q., Zhou, Z., Huang, Z., Li, Y., Gao, X., Dai, Q., Liu, B., Qiu, K., Yang, Y., Chen, D., Yang, X., and Luo, C.
\newblock {SkillOpt}: Executive strategy for self-evolving agent skills.
\newblock In \emph{Advances in Neural Information Processing Systems (NeurIPS)}, 2026.

\bibitem[Yao et~al.(2023)Yao, Zhao, Yu, Du, Shafran, Narasimhan, and Cao]{yao2023react}
Yao, S., Zhao, J., Yu, D., Du, N., Shafran, I., Narasimhan, K., and Cao, Y.
\newblock {ReAct}: Synergizing reasoning and acting in language models.
\newblock In \emph{International Conference on Learning Representations (ICLR)}, 2023.

\bibitem[You et~al.(2026)You, Huang, and Yu]{you2026empathy}
You, X., Huang, Q., and Yu, J.
\newblock Position: {LLMs} should incorporate explicit mechanisms for human empathy.
\newblock In \emph{Proceedings of the International Conference on Machine Learning (ICML)}, volume 306, pp.\  172835--172862, 2026.

\bibitem[Yuksekgonul et~al.(2025)Yuksekgonul, Bianchi, Boen, Liu, Lu, Huang, Guestrin, and Zou]{yuksekgonul2025textgrad}
Yuksekgonul, M., Bianchi, F., Boen, J., Liu, S., Lu, P., Huang, Z., Guestrin, C., and Zou, J.
\newblock Optimizing generative {AI} by backpropagating language model feedback.
\newblock \emph{Nature}, 639\penalty0 (8055):\penalty0 609--616, 2025.

\bibitem[Zeng et~al.(2026)Zeng, Song, Chen, Tang, Ye, Zhong, Zhu, and Yang]{zeng2026emotionhallucinations}
Zeng, B., Song, P., Chen, W., Tang, S., Ye, S., Zhong, Y., Zhu, B., and Yang, X.
\newblock Multi-faceted evaluation and mitigation of emotion hallucinations in {MLLMs}.
\newblock \emph{arXiv preprint arXiv:2609.11154}, 2026.

\bibitem[Zhang et~al.(2025{\natexlab{a}})Zhang, Xiang, Yu, Teng, Chen, Chen, Zhuge, Cheng, Hong, Wang, Zheng, Liu, Luo, and Wu]{zhang2025aflow}
Zhang, J., Xiang, J., Yu, Z., Teng, F., Chen, X.-H., Chen, J., Zhuge, M., Cheng, X., Hong, S., Wang, J., Zheng, B., Liu, B., Luo, Y., and Wu, C.
\newblock {AFlow}: Automating agentic workflow generation.
\newblock In \emph{International Conference on Learning Representations (ICLR)}, 2025{\natexlab{a}}.

\bibitem[Zhang et~al.(2025{\natexlab{b}})Zhang, Gupta, Jiang, and Singh]{zhang2024neuflow}
Zhang, Z., Gupta, A., Jiang, H., and Singh, H.
\newblock {NeuFlow-V2}: Push high-efficiency optical flow to the limit.
\newblock In \emph{Proceedings of the IEEE/RSJ International Conference on Intelligent Robots and Systems (IROS)}, pp.\  2479--2485, 2025{\natexlab{b}}.

\bibitem[Zheng et~al.(2023)Zheng, Chiang, Sheng, Zhuang, Wu, Zhuang, Lin, Li, Li, Xing, Zhang, Gonzalez, and Stoica]{zheng2023judging}
Zheng, L., Chiang, W.-L., Sheng, Y., Zhuang, S., Wu, Z., Zhuang, Y., Lin, Z., Li, Z., Li, D., Xing, E., Zhang, H., Gonzalez, J.~E., and Stoica, I.
\newblock Judging {LLM}-as-a-judge with {MT-Bench} and {Chatbot Arena}.
\newblock In \emph{Advances in Neural Information Processing Systems (NeurIPS)}, volume~36, pp.\  46595--46623, 2023.

\bibitem[Zhu et~al.(2025)Zhu, Zhang, Rong, Hu, Liang, and Ge]{zhu2025infp}
Zhu, Y., Zhang, L., Rong, Z., Hu, T., Liang, S., and Ge, Z.
\newblock {INFP}: Audio-driven interactive head generation in dyadic conversations.
\newblock In \emph{Proceedings of the IEEE/CVF Conference on Computer Vision and Pattern Recognition (CVPR)}, pp.\  10667--10677, 2025.

\bibitem[Zhuge et~al.(2025)Zhuge, Zhao, Ashley, Wang, Khizbullin, Xiong, Liu, Chang, Krishnamoorthi, Tian, Shi, Chandra, and Schmidhuber]{zhuge2025agent}
Zhuge, M., Zhao, C., Ashley, D.~R., Wang, W., Khizbullin, D., Xiong, Y., Liu, Z., Chang, E., Krishnamoorthi, R., Tian, Y., Shi, Y., Chandra, V., and Schmidhuber, J.
\newblock Agent-as-a-judge: Evaluate agents with agents.
\newblock In \emph{Proceedings of the International Conference on Machine Learning (ICML)}, volume 267, pp.\  80569--80611, 2025.

\bibitem[Zielonka et~al.(2022)Zielonka, Bolkart, and Thies]{zielonka2022mica}
Zielonka, W., Bolkart, T., and Thies, J.
\newblock Towards metrical reconstruction of human faces.
\newblock In \emph{European Conference on Computer Vision (ECCV)}, pp.\  250--269, 2022.

\end{thebibliography}
\bibliographystyle{icml2027}

\newpage
\appendix
\onecolumn
\widowpenalty=10000
\clubpenalty=10000
\displaywidowpenalty=10000
\renewcommand{\topfraction}{0.90}
\renewcommand{\bottomfraction}{0.88}
\renewcommand{\textfraction}{0.06}
\renewcommand{\floatpagefraction}{0.84}
\setcounter{topnumber}{4}
\setcounter{bottomnumber}{3}
\setcounter{totalnumber}{6}
\setlength{\floatsep}{10pt plus 2pt minus 2pt}
\setlength{\textfloatsep}{11pt plus 2pt minus 2pt}
\setlength{\intextsep}{10pt plus 2pt minus 2pt}
\makeatletter
\setlength{\@fpsep}{12pt plus 4pt minus 2pt}
\makeatother
\noindent{\large\bfseries Contents}\hfill{\footnotesize\scshape\textcolor{black!55}{Page}}\\[-4pt]
\noindent\textcolor{black!85}{\rule{\linewidth}{0.9pt}}\par\vspace{2pt}

\tocgroup{Main Paper}
\tocsec{1}{sec:intro}{Introduction}{Motivation for \emph{Agentic Behavioral Perception}, central research question, and contributions (Figure~\ref{fig:motivation}).}
\tocsec{2}{sec:related}{Related Work}{Dyadic nonverbal behavior, multimodal video agents, and harness optimization.}
\tocsec{3}{sec:testbed}{The \textsc{SubtleLens} Evaluation Framework}{Synchronized perceptual substrate, paired tasks, and rank-budgeted evaluation metrics (Figures~\ref{fig:tasks} and~\ref{fig:framework}).}
\tocsubsec{3.1}{sec:task}{Task Formulation and Perceptual Interface}
\tocsubsec{3.2}{sec:eval}{Evaluation Protocol and Metrics}
\vspace{2.5pt}
\tocsec{4}{sec:evolution}{Evolving Agent Harnesses in \textsc{SubtleLens}}{Fixed substrate versus four-layer editable harness space and controlled evolution loop (Algorithm~\ref{alg:evolve}).}
\tocsec{5}{sec:experiments}{Empirical Evaluation and Analysis}{Peer consensus, signal ablation, evolution, transfer, and audits (Findings~1 to 5, Figures~\ref{fig:h0_cross_eval} to \ref{fig:behavioral_efficiency}, Tables~\ref{tab:signal_ablation} and \ref{tab:evolution_main}).}
\tocsec{6}{sec:conclusion}{Conclusion}{Conceptual synthesis of the new task paradigm, inspection-structure insights, and open frontiers.}

\tocgroup{Appendix}
\tocsec{$\cdot$}{app:notation}{Summary of Notation}{Full symbol glossary across perceptual substrate, shifts, evaluation metrics, and harness evolution (Table~\ref{tab:notation}).}
\tocsec{A}{app:dyadkit}{\textsc{DyadKit}: Multimodal Extraction and Query Infrastructure}{Synchronized 25\,Hz backends, CLI queries, workstation, and bounded \texttt{look} inspection (Tables~\ref{tab:signals_tools} and \ref{tab:dyadkit_families}, Figures~\ref{fig:app_dyadkit_ui} to \ref{fig:app_look_examples}).}
\tocsec{B}{app:verifier}{Dataset Splits, Output Checks, and Harness Evolution Architecture}{Disjoint splits, check script $\Phi$, metric guide and worked walkthrough, split isolation, admission gates, and runtime (Tables~\ref{tab:splits} to \ref{tab:impl_details}).}
\tocsec{C}{app:base_ablation}{Base Alignment and Multimodal Signal Ablation (Findings~1 and 2)}{18-grid peer-vs.-human sweeps, density controls, full signal ablation, and case studies (Tables~\ref{tab:h0_human}--\ref{tab:cross_controls}, Figures~\ref{fig:app_cross_grid}--\ref{fig:app_cases_signals2}).}
\tocsec{D}{app:evo_transfer}{Harness Evolution Breakdown and Zero-Shot Transfer (Findings~3 and 4)}{Diffs, $2\times 2$ ablation, judge audits, 95\% CIs, controls, human validation, and 18-grid sweeps (Tables~\ref{tab:harness_evolution}--\ref{tab:human_grounding}, Figures~\ref{fig:app_harness_workspace}--\ref{fig:app_human_eval_ui}).}
\tocsec{E}{app:exec_frontiers}{Execution Behavior, Compute Efficiency, and Open Frontiers (Finding~5)}{Protocol convergence, visual batching, Stage~2 efficiency, failure funnels, and verbatim traces (Tables~\ref{tab:behavioral_efficiency} and \ref{tab:trajectory_audit}, Figures~\ref{fig:app_signal_visual} to \ref{fig:app_cases_frontiers}).}
\tocsec{F}{app:h0_prompt}{Fixed Substrate, Base Harness, and Verbatim Prompts}{Immutable rules, base harness $H^{(0)}$, harness editor and selection analyst prompts, and three-judge scoring prompts.}
\tocsec{G}{app:limitations}{Extended Limitations and Future Directions}{Interpretive uncertainty, contextual and cultural scope, multimodal synergy, and responsible social AI.}

\vspace{2pt}\noindent\textcolor{black!85}{\rule{\linewidth}{0.9pt}}
\clearpage

\section*{Summary of Notation}
\phantomsection
\label{app:notation}
\Cref{tab:notation} summarizes all formal symbols used across the main paper and appendices, color-coded by layer: perceptual substrate (\textcolor{slBlueInk}{blue}), shift representation (\textcolor{slJadeInk}{jade}), evaluation metrics (\textcolor{slCoralInk}{coral}), and controlled harness evolution (\textcolor{slBlueInk}{slate}).

\begin{taskcard}{slBlueBg}{slBlueAcc}
\textbf{\textcolor{slBlueInk}{Implementation Task Identifiers.}} Verbatim traces, CLI logs, verifier checks, harness files, detectors, and prompts below retain codebase identifiers: \texttt{\textbf{locate}} denotes \textbf{\emph{end-to-end discovery}}, \texttt{\textbf{describe}} denotes \textbf{\emph{directed attribution}}, and parallel branches $k \in \{\mathrm{locate}, \mathrm{describe}, \mathrm{joint}\}$ correspond to $\{\mathrm{disc}, \mathrm{attr}, \mathrm{joint}\}$.
\end{taskcard}

\begin{table}[h!]
  \caption{Summary of notation used throughout the paper, grouped into perceptual substrate, shift representation, evaluation metrics, and controlled harness evolution. Semantic accents match the visual coding of figures and tables across the manuscript.}
  \label{tab:notation}
  \centering
  \scriptsize
  \tblflush
  \renewcommand{\arraystretch}{1.60}
  \setlength{\tabcolsep}{5pt}
  \begin{tabularx}{\textwidth}{@{}L{1.62in}YL{0.82in}@{}}
    \toprule
    \tblhdr{Symbol} & \tblhdr{Definition} & \tblhdr{Section} \\
    \midrule
    \rowcolor{slBlueBg}
    \multicolumn{3}{@{}l@{}}{\scopetag{slBlueInk}{Dyadic Session and Perceptual Substrate (\textsc{DyadKit})}} \\
    \textcolor{slBlueInk}{$D = (\mathcal{V}, \mathcal{X}, T)$} & Synchronized dyadic dialogue with video $\mathcal{V}=(V_A, V_B)$, signals $\mathcal{X}$, duration $T$\,s ($L=T/60$\,min) & \cref{sec:task} \\
    \textcolor{slBlueInk}{$p \in \{A, B\}$} & Anonymized speaker label inside the blind session view (mapped from source participant IDs) & \cref{sec:task} \\
    \textcolor{slBlueInk}{$\mathcal{X} = \{\mathcal{X}^{(g)}\}_{g=1}^{6}$} & Six precomputed 25\,Hz multimodal signal groups (transcripts, turns, prosody, face/gaze, 3D, flow) & \cref{sec:task} \\
    \textcolor{slBlueInk}{$\mathcal{T},\; \mathcal{L}_{\phi}$} & Fixed agent toolset (15 read-only queries, \texttt{look}, Python, check script) and shared frozen vision model & \cref{sec:task} \\
    \textcolor{slBlueInk}{$\mathcal{E}$} & Observation store recording verifiable handles for every multimodal tool call & \cref{sec:task} \\
    \tmid
    \rowcolor{slJadeBg}
    \multicolumn{3}{@{}l@{}}{\scopetag{slJadeInk}{Nonverbal Shift Representation and Ground Truth}} \\
    \textcolor{slJadeInk}{$\tau = [t_s, t_e]$} & Onset-to-offset temporal interval of a fleeting nonverbal shift in session seconds & \cref{sec:task} \\
    \textcolor{slJadeInk}{$y = (p, \tau, \mathbf{a}, \mathcal{C})$} & Structured shift record pairing speaker $p$, span $\tau$, attribution $\mathbf{a}$, and cited observation subset $\mathcal{C} \subseteq \mathcal{E}$ & \cref{sec:task} \\
    \textcolor{slJadeInk}{$\mathbf{a} = (a_{\mathrm{beh}}, a_{\mathrm{st}}, a_{\mathrm{rsn}})$} & Three-part attribution: visible behavior ($a_{\mathrm{beh}}$), internal state ($a_{\mathrm{st}}$), and dyadic reason ($a_{\mathrm{rsn}}$) & \cref{sec:task} \\
    \textcolor{slJadeInk}{$\hat{\mathbf{Y}} = (\hat{y}_1, \dots, \hat{y}_K)$} & Salience-ranked agent prediction list ($K \le K_{\max}$) output in end-to-end discovery & \cref{sec:task} \\
    \textcolor{slJadeInk}{$\mathcal{R},\; \Omega,\; \Omega_{\mathrm{self}}$} & Pooled 3P shifts ($\mathcal{R}$), 3P field set $\Omega=\{\mathrm{beh},\mathrm{st},\mathrm{rsn}\}$, and 1P subset $\Omega_{\mathrm{self}}=\{\mathrm{st},\mathrm{rsn}\}$ & \cref{sec:eval} \\
    \textcolor{slJadeInk}{\texttt{locate},\; \texttt{describe}} & Codebase task names: \textbf{\emph{end-to-end discovery}} (\texttt{locate}) and \textbf{\emph{directed attribution}} (\texttt{describe}) & App.~B, E, F \\
    \tmid
    \rowcolor{slCoralBg}
    \multicolumn{3}{@{}l@{}}{\scopetag{slCoralInk}{Output Checks, Matching, and Evaluation Metrics}} \\
    \textcolor{slCoralInk}{$\Phi(\hat{\mathbf{Y}}, \mathcal{E})$} & Automated check script enforcing the output contract (schema, cited observations, baselines, wording) & \cref{sec:task} \\
    \textcolor{slCoralInk}{$\mathrm{tIoU},\; \gamma$} & Same-speaker temporal Intersection over Union ($|\tau \cap \tau'|/|\tau \cup \tau'|$) and overlap threshold & \cref{sec:eval} \\
    \textcolor{slCoralInk}{$\rho,\; n_D$} & Prediction density budget (shifts per minute) and per-dialogue cutoff $n_D = \max(1, \lceil \rho L \rceil)$ & \cref{sec:eval} \\
    \textcolor{slCoralInk}{$m(r),\; s(r)$} & Binary match indicator ($1$ if matched within budget at $\gamma$) and shift credit $\frac{m(r)}{|\Omega|}\sum_{c\in\Omega} a(r,c)$ & \cref{sec:eval} \\
    \textcolor{slCoralInk}{$M,\; \mathcal{J},\; a(r, c)$} & Ensemble $\mathcal{J}$ of $M=3$ independent frontier text-only judges and majority-vote field agreement & \cref{sec:eval} \\
    \textcolor{slCoralInk}{$F,\; A_c,\; S$} & Pooled recall ($F$), matched field accuracy ($A_c$), and joint credit ($S = F \cdot \frac{1}{|\Omega|}\sum_{c\in\Omega} A_c$) & \cref{sec:eval} \\
    \textcolor{slCoralInk}{$A_{\mathrm{self}},\; \alpha$} & Hidden 1P matched alignment $\frac{1}{|\Omega_{\mathrm{self}}|}\sum_{c\in\Omega_{\mathrm{self}}} A_{\mathrm{self}}^{c}$ and three-judge Krippendorff's $\alpha$ & Sec.~3.2, App.~B \\
    \textcolor{slCoralInk}{$\overline{F}_{\mathrm{grid}},\; \overline{S}_{\mathrm{grid}}$} & Threshold-averaged macro means of discovery $F$ and $S$ across the 18-cell $(\rho, \gamma)$ evaluation grid & \cref{sec:experiments} \\
    \textcolor{slCoralInk}{$F_2, F_6, S_6$} & Canonical midpoint discovery recall ($\rho\in\{2,6\}$) and joint score ($\rho=6$) evaluated at $\mathrm{tIoU}=0.3$ & \cref{sec:experiments} \\
    \textcolor{slCoralInk}{$u_D,\; \min(u_D, n_D)$} & Maximum unranked matches in dialogue $D$ at $\gamma$ and oracle budget-capped match count & \cref{sec:eval} \\
    \textcolor{slCoralInk}{$\mathrm{Cap}^{\mathrm{full}}_{\gamma},\; \mathrm{Cap}_{\rho,\gamma}$} & Pooled full detection capacity and budget-capped detection capacity across dialogues & \cref{sec:eval} \\
    \textcolor{slCoralInk}{$\Delta^{\mathrm{rank}}_{\rho,\gamma},\; \Delta^{\mathrm{rank}}_2$} & Salience-ranking loss $\mathrm{Cap}_{\rho,\gamma} - F_{\rho,\gamma}$ (found yet ranked past cutoff; $\Delta^{\mathrm{rank}}_2$ at $\rho=2, \gamma=0.3$) & \cref{sec:eval} \\
    \tmid
    \rowcolor{slSlateBg}
    \multicolumn{3}{@{}l@{}}{\scopetag{slBlueInk}{Editable Harness Space and Controlled Harness Evolution}} \\
    \textcolor{slBlueInk}{$\pi_{\theta},\; \mathrm{Exec},\; \xi$} & Fixed base LLM $\pi_{\theta}$, sandboxed execution $\mathrm{Exec}(\pi_{\theta}, \mathcal{L}_{\phi}, \mathcal{T}, H, D)$, and execution trajectory $\xi$ & \cref{sec:evolution} \\
    \textcolor{slBlueInk}{$\mathcal{H},\; H^{(0)}, H^{(1)}, H^{(2)}, H^{\star}$} & Editable harness space, minimal base harness, stage~1 and stage~2 promotions, and final harness & \cref{sec:evolution} \\
    \textcolor{slBlueInk}{$H_{\mathrm{cb}}, H_{\mathrm{det}}, H_{\mathrm{guard}}, H_{\mathrm{tool}}$} & Four modular harness layers: codebook, Python detectors, guardrails, and tool guidance & \cref{sec:evolution} \\
    \textcolor{slBlueInk}{$\mathcal{D}_{\mathrm{iter}}, \mathcal{D}_{\mathrm{dev}}, \mathcal{D}_{\mathrm{test}}$} & Disjoint iteration ($\mathcal{D}_{\mathrm{iter}}^{(1)}, \mathcal{D}_{\mathrm{iter}}^{(2)}$), aggregate-only validation, and untouched held-out test splits & \cref{sec:evolution} \\
    \textcolor{slBlueInk}{$R,\; E_k,\; \mathcal{F}_k^{(t)}$} & Rounds ($R$), branch editors ($k\in\{\mathrm{disc},\mathrm{attr},\mathrm{joint}\}$, \texttt{locate}/\texttt{describe}/\texttt{joint}), and feedback & \cref{sec:evolution} \\
    \textcolor{slBlueInk}{$\hat{\delta}_k^{(t)},\; \Delta_k^{(t)},\; \kappa_k^{(t)},\; \Psi$} & Pre-evaluation delta forecast, validation delta, execution overhead (turns, tokens, \texttt{look}), and analyst $\Psi$ & \cref{sec:evolution} \\
    \addlinespace[2pt]
    \bottomrule
  \end{tabularx}
\end{table}

\clearpage

\section{\textsc{DyadKit}: Multimodal Extraction and Query Infrastructure}
\label{app:dyadkit}

\textsc{DyadKit} aligns dual-camera interaction video onto a shared overlap interval at 25\,Hz and 16\,kHz mono PCM audio, storing extracted streams in content-addressed \texttt{.npz} blocks with JSON schemas and explicit per-frame validity masks (no silent interpolation).
Extractors run across parallel memory-bounded workers: word-timed transcripts use Whisper \citep{radford2023whisper} (\texttt{large-v3-turbo}\footnote{\label{fn:whisper_turbo}\url{https://huggingface.co/openai/whisper-large-v3-turbo}}) with wav2vec 2.0 alignment \citep{baevski2020wav2vec}; audio combines PANNs Cnn14 \citep{kong2020panns} on AudioSet \citep{gemmeke2017audioset}, Parselmouth \citep{jadoul2018parselmouth} wrapping Praat\footnote{\label{fn:praat}\url{https://www.fon.hum.uva.nl/praat/}}, Silero VAD\footnote{\label{fn:silero}\url{https://github.com/snakers4/silero-vad}}, and TalkNCE \citep{jung2024talknce}; face and gaze combine SCRFD \citep{guo2022scrfd}, BlazeFace \citep{bazarevsky2019blazeface}, MediaPipe FaceLandmarker \citep{lugaresi2019mediapipe,kartynnik2019facemesh}\footnote{\label{fn:mediapipe_fl}\url{https://ai.google.dev/edge/mediapipe/solutions/vision/face_landmarker}}, LibreFace \citep{chang2024libreface} (DISFA \citep{mavadati2013disfa}, RepVGG \citep{ding2021repvgg}, AffectNet \citep{mollahosseini2019affectnet}), and L2CS-Net \citep{abdelrahman2022l2cs} on Gaze360 \citep{kellnhofer2019gaze360}; kinematics pair MICA \citep{zielonka2022mica}, EMICA\footnote{\label{fn:emica}\url{https://github.com/radekd91/inferno}} (EMOCA \citep{danecek2022emoca}, FLAME \citep{li2017flame}), PEAR \citep{wu2026pear} (SMPL-X \citep{pavlakos2019expressive}, FLAME), NeuFlow v2 \citep{zhang2024neuflow}, and OpenCV DIS flow \citep{kroeger2016dis}\footnote{\label{fn:opencv}\url{https://opencv.org/}}.
\Cref{tab:signals_tools,tab:dyadkit_families} map the six ablation groups, 15 read-only queries, toolset $\mathcal{T}$, and all 12 signal families.

\begin{table}[ht]
  \caption{Inventory of the six multimodal signal groups in $\mathcal{X}$ (15 read-only \texttt{dyadkit query} interfaces) and the fixed agent toolset $\mathcal{T}$. Every signal query, visual frame inspection, and registered Python computation records an immutable entry in the observation store $\mathcal{E}$.}
  \label{tab:signals_tools}
  \centering
  \scriptsize
  \tblclean
  \renewcommand{\arraystretch}{1.28}
  \setlength{\tabcolsep}{5pt}
  \begin{tabularx}{\textwidth}{@{}L{1.42in}L{1.74in}Y@{}}
    \toprule
    \tblhdr{Layer / Group} & \tblhdr{Exposed Interfaces} & \tblhdr{Measurements and Operational Role} \\
    \midrule
    \multicolumn{3}{@{}l@{}}{\textbf{Data Layer}\enspace\textcolor{slGrayMuted}{\textbar}\enspace\textit{Six precomputed multimodal signal groups (15 read-only \texttt{dyadkit query} commands)}} \\
    \tmidpad
    \textbf{1.} Transcript \& Frames & \texttt{transcript}, \texttt{frames}, \texttt{source} & Word-timed utterances, timestamped frame grids, and session schemas \\
    \textbf{2.} Turn-Taking Dynamics & \texttt{turns} & Dual-speaker speaking activity, overlaps, silences, and turn transitions \\
    \textbf{3.} Vocal Prosody \& Events & \texttt{prosody}, \texttt{audio-events} & Pitch ($F_0$), intensity (dB), voicing mask, and 527 AudioSet events \\
    \textbf{4.} Facial Affect, AUs \& Gaze & \texttt{au}, \texttt{expression}, \texttt{blendshape}, \texttt{gaze} & Action-unit intensity/presence, AffectNet-8 scores, blendshapes, gaze \\
    \textbf{5.} 3D Kinematic Parameters & \texttt{smplx}, \texttt{flame}, \texttt{params}, \texttt{mesh} & 3D body joints, FLAME head/jaw/expression coefficients, and meshes \\
    \textbf{6.} Regional Optical Flow & \texttt{flow} & Regional optical flow across 16 body regions and crop flow field \\
    \midrule
    \multicolumn{3}{@{}l@{}}{\textbf{Tool Layer}\enspace\textcolor{slGrayMuted}{\textbar}\enspace\textit{Four fixed operational capabilities in $\mathcal{T}$ (invariant across all harnesses)}} \\
    \tmidpad
    Multimodal Query CLI & 15 read-only commands above & Evidence-logged temporal slice retrieval over blind view $(A, B)$ \\
    Visual Inspection ($\mathcal{L}_{\phi}$) & \texttt{look} & Shared frozen vision model inspecting bounded grids ($\le 4$ images) \\
    Sandboxed Computation & \texttt{compute}, \texttt{python} & Runs quantitative scripts and evolved \texttt{detectors/*.py} into $\mathcal{E}$ \\
    Output Checks \& Workspace & \texttt{schema}, \texttt{check}, file/notes & Runs automated check script $\Phi$, progress checkpoints, and sub-agents \\
    \bottomrule
  \end{tabularx}
\end{table}

\begin{table}[ht]
  \caption{Specification of all 12 precomputed \textsc{DyadKit} signal families stored on the synchronized 25\,Hz timeline, including their underlying extraction backends (with citations or footnote links), physical units, temporal resolution, and explicit validity masks.}
  \label{tab:dyadkit_families}
  \centering
  \scriptsize
  \tblclean
  \renewcommand{\arraystretch}{1.14}
  \setlength{\tabcolsep}{4.5pt}
  \begin{tabularx}{\textwidth}{@{}L{0.92in}L{2.58in}L{1.42in}Y@{}}
    \toprule
    \tblhdr{Signal Family} & \tblhdr{Extractor Backend \& Units} & \tblhdr{Temporal Resolution} & \tblhdr{Missing-Data Handling} \\
    \midrule
    \texttt{audio.events} & PANNs Cnn14 \citep{kong2020panns} (16\,kHz), 527 AudioSet \citep{gemmeke2017audioset} $[0, 1]$ & 320\,ms / 10\,ms hop, frame pool & Dense scores (no row mask) \\
    \texttt{audio.prosody} & Praat\textsuperscript{\ref{fn:praat}} / Parselmouth \citep{jadoul2018parselmouth}, $F_0$ (Hz) \& dB & Acoustic windows on frame grid & \texttt{voiced} mask ($F_0 = 0$ unvoiced) \\
    \texttt{audio.vad} & Silero VAD\textsuperscript{\ref{fn:silero}} (16\,kHz), binary speech mask & 32\,ms steps, 0.1\,s edge snap & Supplied if both tracks exist \\
    \texttt{turns.talknce} & TalkNCE \citep{jung2024talknce} audiovisual speaking score $[0, 1]$ & Per-frame (30\,s win / 8\,s ctx) & Tracked crops bridge gaps \\
    \tmidpad
    \texttt{face.track} & SCRFD \citep{guo2022scrfd} / BlazeFace \citep{bazarevsky2019blazeface}, bounding-box coordinates (px) \& detection score & Smoothed box per video frame & Score $0$ flags fallback box \\
    \texttt{face.landmarks} & MediaPipe FaceLandmarker \citep{lugaresi2019mediapipe,kartynnik2019facemesh}\textsuperscript{\ref{fn:mediapipe_fl}}, 2D/3D landmarks, pose deg \& blendshapes & One landmark fit per frame & Explicit \texttt{valid} mask \\
    \texttt{face.au} & LibreFace \citep{chang2024libreface}, DISFA \citep{mavadati2013disfa} intensity (0 to 5) \& BP4D presence scores & Per-frame on valid landmarks & Zero-filled (\texttt{landmarks.valid}) \\
    \texttt{face.expression} & LibreFace RepVGG \citep{ding2021repvgg}, AffectNet-8 \citep{mollahosseini2019affectnet} normalized class probabilities & Per-frame on aligned face crop & \texttt{valid} mask (\texttt{label = -1}) \\
    \texttt{face.gaze} & L2CS-Net \citep{abdelrahman2022l2cs} on Gaze360 \citep{kellnhofer2019gaze360}, 3D pitch/yaw angles (deg) \& vector & Per-frame on usable face crop & Explicit \texttt{valid} gaze mask \\
    \tmidpad
    \texttt{face.flame} & EMICA\textsuperscript{\ref{fn:emica}} \citep{danecek2022emoca} + MICA \citep{zielonka2022mica}, dynamic FLAME \citep{li2017flame} expression \& pose coeffs & Dynamic fit + shared identity & Camera scale $0$ flags gap \\
    \texttt{body.smplx} & PEAR \citep{wu2026pear} (SMPL-X \citep{pavlakos2019expressive}), 145 3D EHM-v2 body, head \& hand joints & Per-frame fit (optional stride) & Explicit \texttt{valid} body mask \\
    \texttt{motion.flow} & NeuFlow v2 \citep{zhang2024neuflow} / OpenCV\textsuperscript{\ref{fn:opencv}} DIS \citep{kroeger2016dis}, 16-region magnitudes \& $32\times 32$ field (px/f) & Adjacent usable body crops & \texttt{valid} \& \texttt{coverage} $\ge 0.5$ \\
    \bottomrule
  \end{tabularx}
\end{table}

\paragraph{Blind Views, Sandboxing, Query Contract, and Lossless Elision.}
Before execution, \texttt{dyadkit tools blind} creates a zero-copy hard-linked blind view of session \texttt{pair}, mapping participants to anonymized aliases $A/B$ under a fixed seed while stripping all dataset IDs, split names, questionnaires, and human labels.
Agents and child shells run inside a rootless Linux \emph{Landlock} ABI-1 filesystem sandbox with a \texttt{libseccomp} filter, granting read-only access to the blind view, read-write access to the task workspace, and zero network access.
All 15 queries share one CLI grammar (\texttt{dyadkit query <cmd> -{}-session pair [-{}-person A|B|all] -{}-t0 <sec> -{}-t1 <sec> [flags] data}) and matching Python API (\texttt{dyadkit.query}).
Rather than dumping raw arrays into context, each query writes content-addressed \texttt{.npz}, \texttt{.json}, or JPEG contact-sheet artifacts under \texttt{data/\allowbreak evidence/\allowbreak artifacts/} and returns a compact JSON handle (\texttt{evidence\_id}, time bounds, sampling rate, \texttt{valid\_fraction}, workspace paths) registered in observation store $\mathcal{E}$.
Downstream Python scripts register derived outputs via \texttt{subtlelens-agent compute} (or \texttt{dyadkit evidence register}), allowing check script $\Phi$ to trace citations back to raw target observations.
To prevent context overflow across the 256\,k window (auto-compaction at 90\,k tokens), an OpenCode plugin elides registered responses above 8\,KiB into \texttt{evidence/responses/} and returns exact file pointers.
Representative CLI invocations appear below.

\begin{promptbox}[slBlueAcc]{\textsc{DyadKit} Query Interface: Blind View, Multimodal Streams, Frames, and Observation Store}
# 1. Construct zero-copy anonymized blind view (aliases A/B, leak-checked against metadata)
dyadkit tools blind runs/subtlelens --session test/V03_S0212_I00000482 \
  --output work/data --key keys/run.json --seed 0

# 2. Query word-timed transcript and 25 Hz turn-taking over session window [t0, t1)
dyadkit query transcript --session pair --t0 0 --t1 91.96 data > signals/transcript.json
dyadkit query turns      --session pair --t0 0 --t1 91.96 data > signals/turns.json

# 3. Query per-speaker 25 Hz facial AUs, vocal prosody, AudioSet events, and optical flow
dyadkit query au           --session pair --person B --t0 0 --t1 91.96 data > signals/B/au.json
dyadkit query prosody      --session pair --person B --t0 0 --t1 91.96 data > signals/B/prosody.json
dyadkit query audio-events --session pair --person B --t0 0 --t1 91.96 \
  --label Laughter --label Sigh --label Gasp data > signals/B/audio_events.json
dyadkit query flow         --session pair --person B --t0 0 --t1 91.96 data > signals/B/flow.json

# 4. Sample timestamped contact-sheet JPEG grids for bounded visual inspection (max 1568 px)
dyadkit query frames --session pair --person B --t0 23.0 --t1 35.0 \
  --fps 1 --grid 3x4 --out notes/frames data > notes/B_frames.json

# 5. Run and register derived Python computation into the observation store (verified by Phi)
subtlelens-agent compute detectors/span_departure.py \
  --input <au_handle> --input <prosody_handle> -- --t0 14 --t1 20 --target B signals/B/*.json
\end{promptbox}

\begin{figure}[t!]
  \centering
  \includegraphics[width=0.94\textwidth]{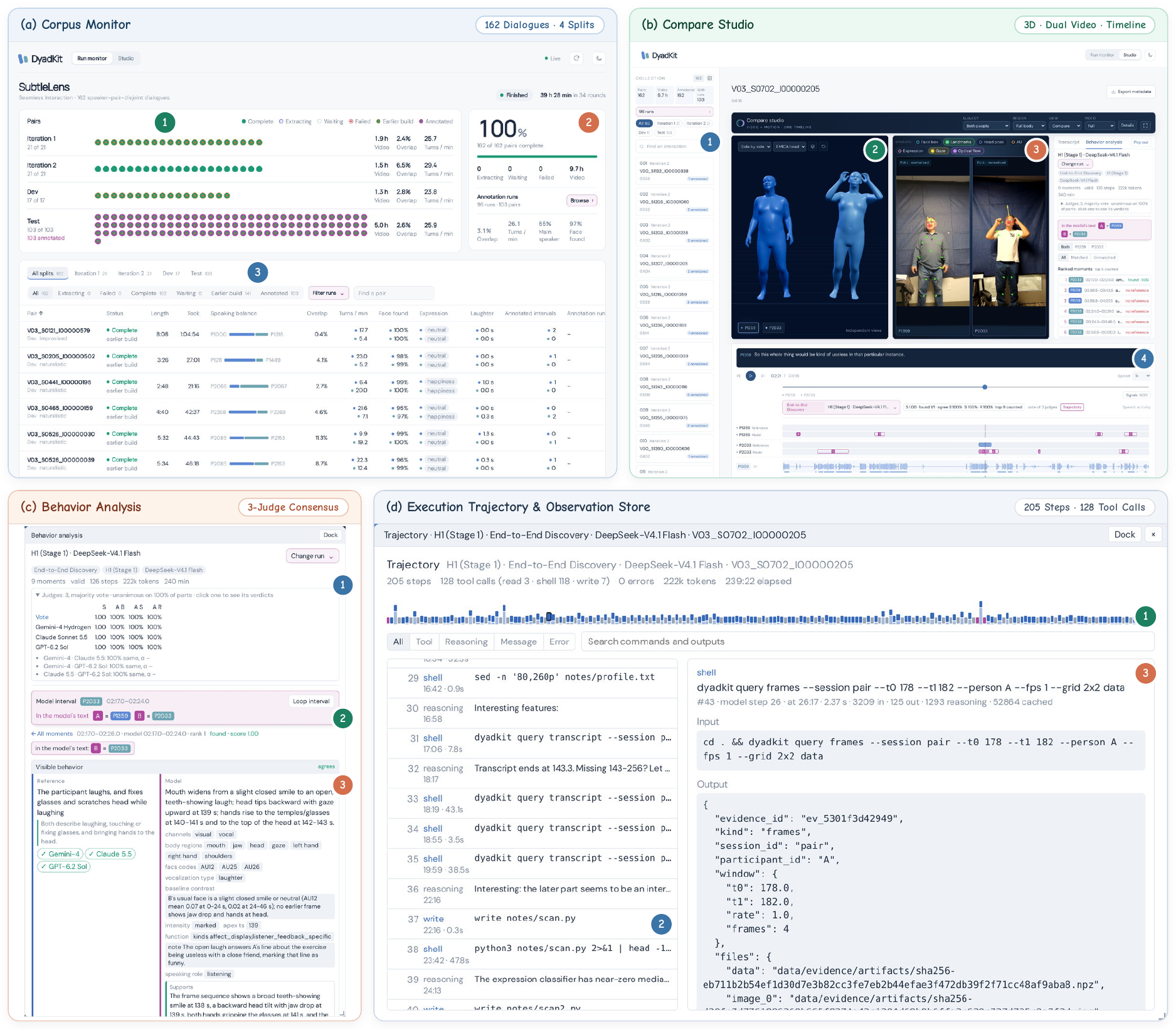}
  \caption{\textsc{DyadKit} workstation on test dialogue \texttt{V03\_S0702\_I00000205} ($H^{(1)}$, DeepSeek-V4.1 Flash). \textbf{(a)}~Corpus Monitor: split completion matrix, run summary, and dialogue statistics. \textbf{(b)}~Compare Studio: dialogue list, 3D kinematic viewport, dual synchronized feeds, and timeline. \textbf{(c)}~Behavior Analysis: three-judge table, interval loop bar, and reference-vs.-model verdicts. \textbf{(d)}~Execution Trajectory: step minimap, event stream, and CLI commands with observation handles.}
  \label{fig:app_dyadkit_ui}
\end{figure}

\begin{figure}[t!]
  \centering
  \includegraphics[width=0.76\textwidth]{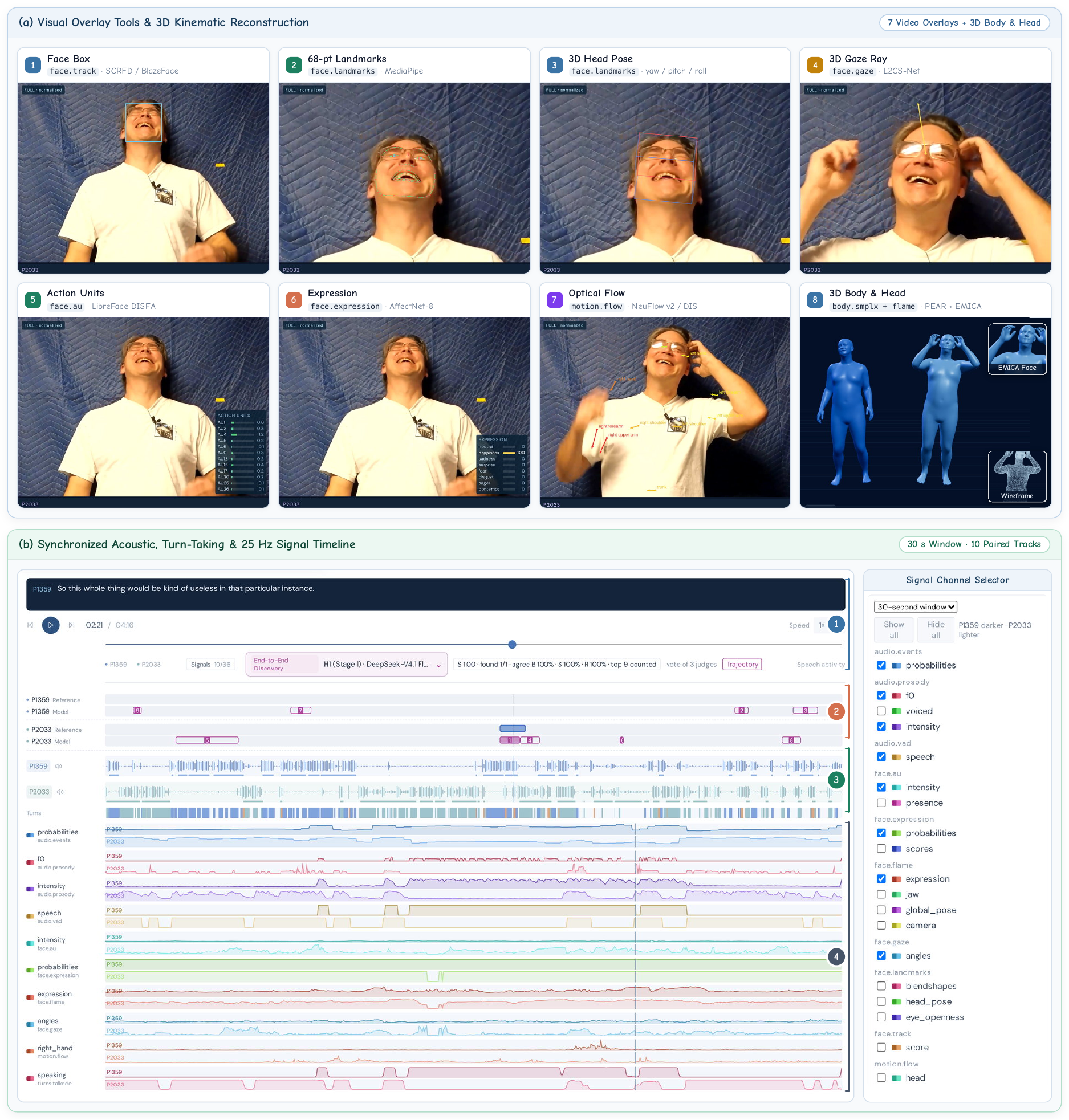}
  \caption{\textsc{DyadKit} overlays, 3D kinematics, and 25\,Hz timeline on \texttt{V03\_S0702\_I00000205}. \textbf{(a)}~Cached overlays: (1)~face box, (2)~68 landmarks, (3)~3D head pose, (4)~gaze ray, (5)~facial AUs, (6)~AffectNet-8, (7)~optical flow, and (8)~PEAR SMPL-X and EMICA meshes. \textbf{(b)}~30\,s timeline: transcript/score bar, reference/model spans, waveforms, turns, and ten 25\,Hz tracks.}
  \label{fig:app_dyadkit_tools}
\end{figure}

\paragraph{Interactive Workstation and Per-Tool Visualization.}
For corpus curation and error auditing, \textsc{DyadKit} includes a web workstation (\cref{fig:app_dyadkit_ui}) linking split-level extraction monitoring across all 162 dialogues (\cref{fig:app_dyadkit_ui}a), synchronized dual-video and 3D mesh playback (\cref{fig:app_dyadkit_ui}b), side-by-side human vs.\ three-judge verdict cards (\cref{fig:app_dyadkit_ui}c), and step-by-step trajectory replay (\cref{fig:app_dyadkit_ui}d).
\Cref{fig:app_dyadkit_tools} shows the seven toggleable video overlays, 3D kinematic reconstructions, and ten paired 25\,Hz signal tracks inspected during auditing.

\subsection{Bounded Visual Inspection Interface (\texttt{look})}
\label{app:look_interface}

To test text-only and multimodal models on identical visual inputs without confounding vision encoders with harness changes, visual inspection uses a two-step logged tool.
First, \texttt{dyadkit query frames} samples uncropped 25\,Hz frames for \texttt{A}, \texttt{B}, or \texttt{all}, tiles them row-wise with 4\,px dark seams, stamps exact session seconds (plus \texttt{A}/\texttt{B} tags for dual views), caps the long edge at 1568\,px (JPEG 90, no upscaling), and registers the sheet with exact \texttt{tile\_times} in $\mathcal{E}$.
Second, \texttt{subtlelens-agent look} sends up to four sheet handles and a query under the frozen prompt below to shared \mlogo{qwen}Qwen3.8-Flash (\texttt{low} effort), caching replies by content hash and logging each answer as a derived node verified by $\Phi$, confining vision to physical movements (Rule~V1) while leaving attribution to the reasoning model.

\begin{promptbox}[slCoralAcc]{Frozen Vision System Prompt for \texttt{subtlelens-agent look} (\texttt{PERCEPTION\_PROMPT})}
You describe video frames of a conversation between two people.
Each image is a grid of frames in time order (row by row). The top-left label of a tile
is its time in seconds; when both people are shown, each half is labelled A or B.

V1  Describe only observable movements and their timing: face, gaze, head, body,
    hands. Never describe or speculate about identity, demographic attributes,
    appearance, attractiveness, or emotions. If asked about any of these, reply
    "not observable" for that part.

Refer to tiles by their time labels. Say when something cannot be seen clearly.
\end{promptbox}

\begin{figure}[t!]
  \centering
  \includegraphics[width=0.88\textwidth]{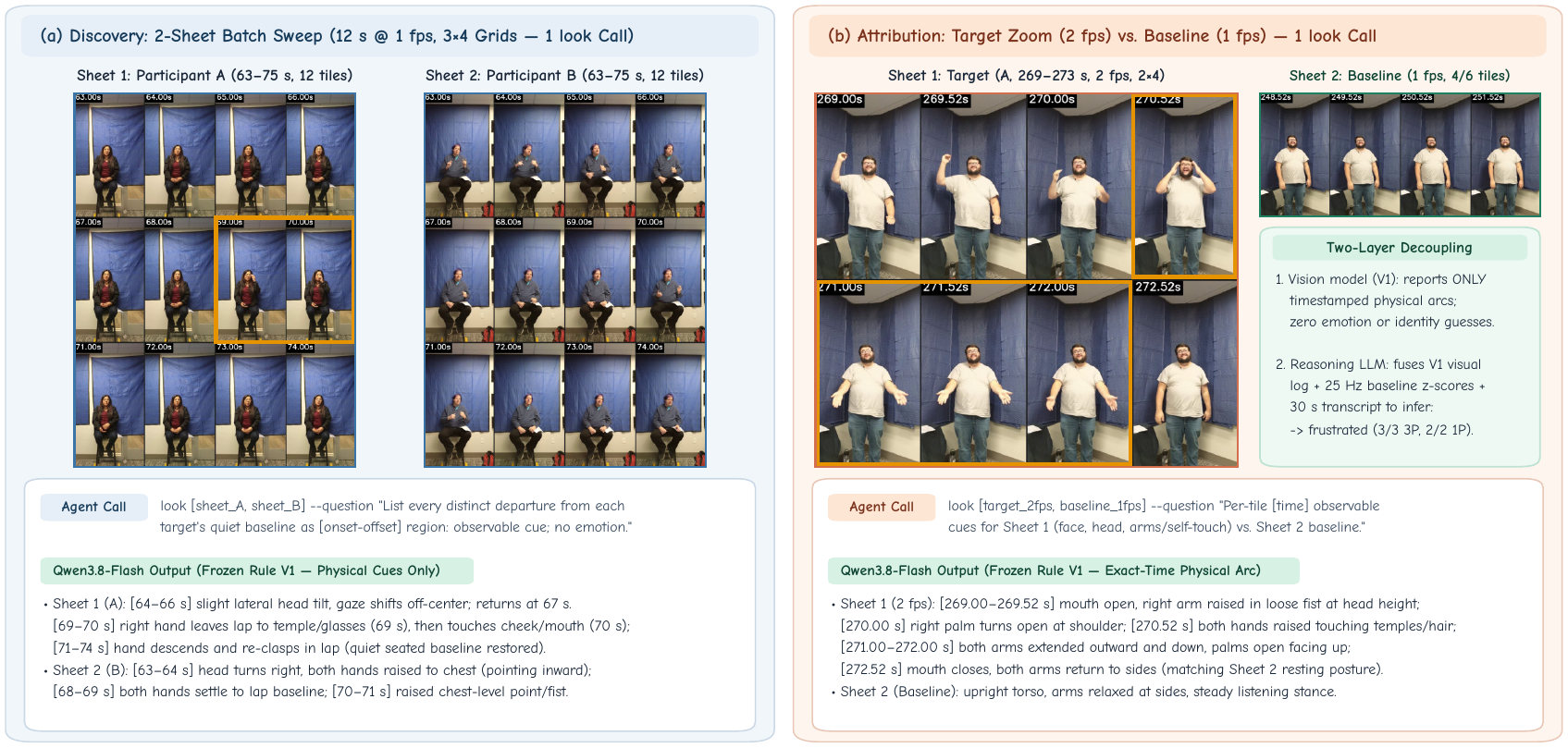}
  \caption{Bounded \texttt{subtlelens-agent look} examples from test $H^{(2)}$ runs. \textbf{(a)}~Discovery 2-sheet batching: one call inspects two 12\,s (1\,fps, $3\times 4$) sheets for A and B, capturing A's temple self-touch (69--70\,s) and B's gestures. \textbf{(b)}~Attribution zoom: a 2\,fps ($2\times 4$) target sheet (269--273\,s, temple touch at 270.52\,s and palms-up spread at 271--272\,s) paired against a 1\,fps quiet baseline under Rule~V1 before attributing frustration ($3/3$ 3P, $2/2$ hidden 1P).}
  \label{fig:app_look_examples}
\end{figure}

\Cref{fig:app_look_examples} shows both $H^{(2)}$ contact-sheet workflows: paired 1\,fps ($3\times 4$) dual-speaker sweeps during discovery (\cref{fig:app_look_examples}a) and 2\,fps ($2\times 4$) target-versus-baseline zoom during attribution (\cref{fig:app_look_examples}b).

\section{Dataset Splits, Output Checks, and Harness Evolution Architecture}
\label{app:verifier}

\paragraph{Dataset Splits and Automated Checks ($\Phi$).}
Dialogues come from the human-annotated subset of Seamless Interaction \citep{agrawal2025seamless}, partitioned into four speaker-pair-disjoint splits (\cref{tab:splits}).
Each human moment of interest maps to our record schema (\texttt{3P-V}$\to a_{\mathrm{beh}}$, \texttt{3P-IS}$\to a_{\mathrm{st}}$, \texttt{3P-R}$\to a_{\mathrm{rsn}}$), paired with participant self-reports (\texttt{1P-IS}, \texttt{1P-R}) held out exclusively for test $A_{\mathrm{self}}$ scoring.
Before semantic scoring, \texttt{subtlelens-agent check} runs automated check script $\Phi(\hat{\mathbf{Y}}, \mathcal{E})$ (\cref{tab:verifier_rules}) with up to six repair retries (two immediate plus four backed-off, halting after three identical errors), confirming schema, citations, baselines, and anonymity rules.

\begin{table}[ht]
  \caption{Speaker-pair-disjoint dialogue splits instantiated from Seamless Interaction \citep{agrawal2025seamless}. Across 162 conversations (583.9\,min of synchronized dyadic video and 1.75\,M frames), one full pass executes 451 multi-step trajectories (162 discovery plus 289 attribution), with all 192 held-out test shifts paired with hidden participant first-person self-reports for withheld alignment checks.}
  \label{tab:splits}
  \centering
  \scriptsize
  \tblclean
  \renewcommand{\arraystretch}{1.14}
  \setlength{\tabcolsep}{4.2pt}
  \begin{tabularx}{\textwidth}{@{}L{1.04in}rrrrr@{\hspace{8pt}}L{1.34in}Y@{}}
    \toprule
    \tblhdr{Split} & \tblhdr{Dial.} & \tblhdr{Dur.\,(min)} & \tblhdr{2-Cam Frames} & \tblhdr{Shifts} & \tblhdr{Traj.} & \tblhdr{Evolution Access} & \tblhdr{Role in Study} \\
    \midrule
    Iteration~1 ($\mathcal{D}_{\mathrm{iter}}^{(1)}$) & 21 & 114.4 & 343\,k & 31 & 52 & Full traces, verdicts, diffs & Stage~1 evolution ($H^{(0)}\!\to\!H^{(1)}$) \\
    Iteration~2 ($\mathcal{D}_{\mathrm{iter}}^{(2)}$) & 21 & 90.0 & 270\,k & 42 & 63 & Full traces, verdicts, diffs & Stage~2 evolution ($H^{(1)}\!\to\!H^{(2)}$) \\
    Dev ($\mathcal{D}_{\mathrm{dev}}$) & 17 & 79.2 & 238\,k & 24 & 41 & Aggregate deltas \& 95\% CI & Aggregate-only validation gate ($\Psi$) \\
    \textbf{Test ($\mathcal{D}_{\mathrm{test}}$)} & \textbf{103} & \textbf{300.3} & \textbf{901\,k} & \textbf{192} & \textbf{295} & Zero feedback (run once) & Held-out 3P, 1P \& transfer \\
    \midrule
    \textbf{Total (Disjoint)} & \textbf{162} & \textbf{583.9} & \textbf{1,752\,k} & \textbf{289} & \textbf{451} & Strict split isolation & Zero speaker-pair overlap \\
    \bottomrule
  \end{tabularx}
\end{table}

\begin{table}[ht]
  \caption{Complete output contract enforced by the automated check script $\Phi(\hat{\mathbf{Y}}, \mathcal{E})$ prior to multi-judge semantic agreement scoring. Any contract violation returns an actionable single-sentence error message that triggers automatic repair before final evaluation.}
  \label{tab:verifier_rules}
  \centering
  \scriptsize
  \tblclean
  \renewcommand{\arraystretch}{1.14}
  \setlength{\tabcolsep}{5pt}
  \begin{tabularx}{\textwidth}{@{}L{1.22in}L{0.56in}Y@{}}
    \toprule
    \tblhdr{Check Axis} & \tblhdr{Scope} & \tblhdr{Deterministic Check Enforced by \texttt{subtlelens-agent check}} \\
    \midrule
    \textbf{Schema \& Ranking} & \scopetag{slBlueInk}{Schema} & Enforces strict Pydantic JSON validation (forbidding extra keys) and contiguous salience ranks $1, \dots, K$. \\
    \addlinespace[2.5pt]
    \textbf{Task Bounds \& Cap} & \scopetag{slBlueInk}{Task} & Attribution (\texttt{describe}) matches exact $(p, t_s, t_e)$ or abstains, while discovery (\texttt{locate}) stays inside $[0, T]$, enforces $K_{\max} = \max(10, \lceil 6L \rceil)$, and requires \texttt{span\_note} above $10$\,s. \\
    \tmidpad
    \textbf{Conciseness \& Hygiene} & \scopetag{slJadeInk}{Format} & Enforces field word caps (40/30/30/30/35 words), single-state labels ($\le 3$ words, no conjunction lists), peak timing \texttt{apex\_ts} $\in [t_s, t_e]$, and forbids labeling an \texttt{adaptor} behavior as a \texttt{displayed} interpersonal state. \\
    \addlinespace[2.5pt]
    \textbf{Observation Lineage} & \scopetag{slJadeInk}{Store} & Verifies every cited \texttt{evidence\_id} exists in observation store $\mathcal{E}$ under the current blind-view fingerprint and recursively traces every derived Python handle via \texttt{derived\_from} back to raw visual or vocal target observations. \\
    \tmidpad
    \textbf{Baseline \& Modality} & \scopetag{slCoralInk}{R4 / R5} & Requires both \texttt{baseline} and \texttt{supports} target citations inside \texttt{visible\_behavior}, plus direct visual or vocal \texttt{supports} alongside conversational \texttt{context} inside \texttt{internal\_state}. \\
    \addlinespace[2.5pt]
    \textbf{Anonymity \& Separation} & \scopetag{slCoralInk}{R2 / R9} & Rejects gendered, demographic, personality, or identity lexemes across every text field (Rule~R2) and blocks all emotion or intent words inside objective physical cue descriptions \texttt{visible\_behavior.annotation} (Rule~R9). \\
    \bottomrule
  \end{tabularx}
\end{table}

\paragraph{Rank-Budgeted Matching, Multi-Judge Consensus, and Efficiency Accounting.}
Discovery sweeps an 18-cell grid over density budgets $\rho \in \{0.5, 1, 2, 3, 4, 6\}$ shifts/min and overlap thresholds $\gamma \in \{0.1, 0.3, 0.5\}$.
On an $L$-minute dialogue, only the top $n_D = \max(1, \lceil \rho L \rceil)$ predictions enter greedy one-to-one matching in rank order against same-speaker references with $\mathrm{tIoU} \ge \gamma$ (ties broken by reference index); attribution fixes each target window ($m(r)=1$ for verified non-abstentions).
Across 3P fields $\Omega = \{\mathrm{beh}, \mathrm{st}, \mathrm{rsn}\}$, credit is $s(r) = \frac{m(r)}{|\Omega|}\sum_{c \in \Omega} a(r, c)$, yielding $S = F \cdot \frac{1}{|\Omega|}\sum_{c \in \Omega} A_c$.
Three text-only judges (\texttt{gemini-4-hydrogen}, \texttt{claude-sonnet-5-5}, \texttt{gpt-6.2-sol}) vote independently per field at high reasoning effort under strict majority vote (tracked via nominal Krippendorff's $\alpha$, \citealp{hayes2007answering}; prompts in \cref{app:outer_prompts}).
Hidden 1P evaluation applies the same formula over $\Omega_{\mathrm{self}} = \{\mathrm{st}, \mathrm{rsn}\}$ via \texttt{SELF\_PROMPT}, assessing coarse valence and appraisal compatibility (e.g., \emph{frustrated} aligning with \emph{hurt} over shared unfairness) rather than lexical synonymy, audited directly on raw video in \cref{app:human_grounding}.
Because API pricing varies across relays, efficiency metrics use provider-independent OpenCode logs (turns, completion/total tokens, cache rates, tools, and \texttt{look} calls).
\Cref{tab:metric_guide} and the worked example below detail all metrics and the three-way miss decomposition.

\begin{table}[t!]
  \caption{Quick-reference summary of the evaluation metrics in \cref{eq:pooled_metrics,eq:cap_rank} and the three-way decomposition of missed reference shifts ($1 - F_{\rho,\gamma}$). Each symbol pairs its formal role with its operational meaning, illustrated in the walkthrough that follows.}
  \label{tab:metric_guide}
  \centering
  \scriptsize
  \tblflush
  \renewcommand{\arraystretch}{1.18}
  \setlength{\tabcolsep}{5pt}
  \begin{tabularx}{\textwidth}{@{}L{1.22in}L{1.34in}Y@{}}
    \toprule
    \tblhdr{Symbol} & \tblhdr{Quantity} & \tblhdr{Operational Interpretation} \\
    \midrule
    \rowcolor{slBlueBg}
    \multicolumn{3}{@{}l@{}}{\scopetag{slBlueInk}{Part 1: Matching Protocol and Core Evaluation Metrics (\cref{eq:pooled_metrics})}} \\
    \textcolor{slBlueInk}{$\rho,\; n_D$} & Density budget \& cutoff & Per-dialogue prediction cap $n_D = \max(1, \lceil \rho L \rceil)$ on an $L$-min conversation at density $\rho$ shifts/min; only the top $n_D$ ranked predictions enter scoring. \\
    \textcolor{slBlueInk}{$\mathrm{tIoU},\; \gamma$} & Temporal overlap \& threshold & Same-speaker interval overlap $|\tau \cap \tau'| / |\tau \cup \tau'|$; a prediction matches a reference only if $\mathrm{tIoU} \ge \gamma$ (canonical midpoint $\gamma = 0.3$). \\
    \textcolor{slBlueInk}{$m(r),\; a(r,c),\; s(r)$} & Reference hit \& credit & Defined per \emph{human reference} $r \in \mathcal{R}$: $m(r) \in \{0,1\}$ indicates a match within $n_D$; $a(r,c) \in \{0,1\}$ is 3-judge majority agreement on field $c$; $s(r) = \frac{m(r)}{3}\sum_c a(r,c)$. \\
    \textcolor{slBlueInk}{$F_{\rho,\gamma}$ ($F_2, F_6$)} & Discovery recall & Fraction of pooled human references matched within budget $n_D$ ($F_2, F_6$ denote $\rho \in \{2, 6\}$ at $\gamma = 0.3$). \\
    \textcolor{slBlueInk}{$A_c,\; A_{\mathrm{self}}$} & Attribution agreement & Conditional semantic agreement among matched (or given) shifts across 3P fields $c \in \{\mathrm{beh}, \mathrm{st}, \mathrm{rsn}\}$ ($A_c$) and hidden 1P self-reports ($A_{\mathrm{self}}$). \\
    \textcolor{slBlueInk}{$S_{\rho,\gamma}$ ($S_6$)} & Joint discovery credit & End-to-end discovery score factoring as $S = F \cdot \bar{A}$; localized shifts with incorrect attribution receive zero credit. \\
    \textcolor{slBlueInk}{$\overline{F}_{\mathrm{grid}},\; \overline{S}_{\mathrm{grid}}$} & 18-cell grid means & Macro averages of $F_{\rho,\gamma}$ and $S_{\rho,\gamma}$ across all $18$ $(\rho, \gamma)$ pairs ($\rho \in \{0.5, 1, 2, 3, 4, 6\}$, $\gamma \in \{0.1, 0.3, 0.5\}$), evaluating threshold robustness. \\
    \tmid
    \rowcolor{slJadeBg}
    \multicolumn{3}{@{}l@{}}{\scopetag{slJadeInk}{Part 2: Detection Capacity and Salience-Ranking Diagnostics (\cref{eq:cap_rank})}} \\
    \textcolor{slJadeInk}{$u_D$} & Unranked match count & Maximum number of references in dialogue $D$ matched via one-to-one bipartite matching over \emph{all} unranked predictions at threshold $\gamma$, ignoring cutoff $n_D$. \\
    \textcolor{slJadeInk}{$\mathrm{Cap}^{\mathrm{full}}_{\gamma}$} & Full detection capacity & Unbudgeted recall upper bound $\frac{1}{|\mathcal{R}|}\sum_D u_D$: fraction of references localized anywhere in the agent's full output set, independent of ranking or budget. \\
    \textcolor{slJadeInk}{$\mathrm{Cap}_{\rho,\gamma}$} & Budgeted capacity & Oracle-reranked recall upper bound $\frac{1}{|\mathcal{R}|}\sum_D \min(u_D, n_D)$ attainable from the same candidate set under the per-dialogue cap $n_D$. \\
    \textcolor{slJadeInk}{$\Delta^{\mathrm{rank}}_{\rho,\gamma}$ ($\Delta^{\mathrm{rank}}_2$)} & Ranking \& greedy gap & Recall deficit $\mathrm{Cap}_{\rho,\gamma} - F_{\rho,\gamma}$ attributable to ranking localized references below cutoff $n_D$ (plus any minor rank-order greedy mismatch). \\
    \tmid
    \rowcolor{slCoralBg}
    \multicolumn{3}{@{}l@{}}{\scopetag{slCoralInk}{Part 3: Three-Way Decomposition of Missed Shifts ($1 - F_{\rho,\gamma}$, via $F_{\rho,\gamma} \le \mathrm{Cap}_{\rho,\gamma} \le \mathrm{Cap}^{\mathrm{full}}_{\gamma} \le 1$)}} \\
    \rowcolor{tblNegLo}
    \textbf{\textcolor{slCoralInk}{$1 - \mathrm{Cap}^{\mathrm{full}}_{\gamma}$}} & \textbf{Detection miss} & References absent from the agent's full output set; unrecoverable by reranking or relaxing $\rho$, requiring stronger shift detection. \\
    \rowcolor{slSlateBg}
    \textbf{\textcolor{slBlueInk}{$\mathrm{Cap}^{\mathrm{full}}_{\gamma} - \mathrm{Cap}_{\rho,\gamma}$}} & \textbf{Budget truncation} & Localized references exceeding the per-dialogue cap ($u_D > n_D$); reflects the hard slot budget rather than a prioritization error. \\
    \rowcolor{tblPosLo}
    \textbf{\textcolor{slJadeInk}{$\Delta^{\mathrm{rank}}_{\rho,\gamma} = \mathrm{Cap}_{\rho,\gamma} - F_{\rho,\gamma}$}} & \textbf{Ranking loss} & Localized references within budget capacity that fall below cutoff $n_D$; directly recoverable via improved salience ranking without new detections. \\
    \addlinespace[2pt]
    \bottomrule
  \end{tabularx}
\end{table}

\begin{table}[t!]
\begin{walkthroughbox}[slCoralAcc]{Worked Numerical Walkthrough of \cref{eq:pooled_metrics,eq:cap_rank} (Recall, Credit, Capacity, and Ranking Loss)}
\trmeta{Illustrative $2.0$-min dialogue ($L=2.0$) with $|\mathcal{R}| = 3$ human reference shifts ($r_1, r_2, r_3$, all 3 fields labeled) and 6 ranked model predictions (Ranks~1--6) at $\gamma = 0.3$.}
\begin{tracelist}
  \item[\trtag{slBlueInk}{Setup}] The agent outputs 6 ranked predictions: Rank~2 overlaps reference $r_1$ ($\mathrm{tIoU}=0.55$), Rank~5 overlaps $r_2$ ($0.48$), Rank~6 overlaps $r_3$ ($0.40$), and Ranks~1, 3, and 4 mark unannotated overt cues. On $r_1$, judges agree on behavior (\cmark) and state (\cmark) but not reason (\xmark), giving $a(r_1,\mathrm{beh})=1$, $a(r_1,\mathrm{st})=1$, $a(r_1,\mathrm{rsn})=0$, and credit $s(r_1) = 2/3$.
  \item[\trtag{slCoralInk}{Mid $\rho=2$}] Cutoff $n_D = \max(1, \lceil 2 \times 2.0 \rceil) = 4$ admits only predictions at Ranks~1 to 4, so reference $r_1$ is matched via Rank~2 ($m(r_1)=1$) while $r_2$ and $r_3$ (at Ranks~5--6) are cut off ($m(r_2)=m(r_3)=0$). By \cref{eq:pooled_metrics}, recall $F_{2,0.3} = 1/3 = 33.3\%$, matched field accuracies are $A_{\mathrm{beh}} = 100\%$, $A_{\mathrm{st}} = 100\%$, $A_{\mathrm{rsn}} = 0\%$ (mean $66.7\%$), and joint credit is $S_{2,0.3} = (2/3 + 0 + 0)/3 = F_{2,0.3} \cdot 66.7\% = 22.2\%$.
  \item[\trtag{slJadeInk}{Capacity}] Ignoring cutoff $n_D$, all 6 unranked predictions localize all 3 references ($u_D = 3$), so $\mathrm{Cap}^{\mathrm{full}}_{0.3} = 3/3 = 100\%$ ($0\%$ undetected). At $\rho=2$ ($n_D=4$), an oracle reranker keeps $\min(u_D, n_D) = \min(3, 4) = 3$ hits, giving $\mathrm{Cap}_{2,0.3} = 100\%$, $0$\,pp budget truncation, and ranking loss $\Delta^{\mathrm{rank}}_{2,0.3} = 100\% - 33.3\% = 66.7$\,pp.
  \item[\trtag{slCoralInk}{Tight $\rho=1$}] Tightening to $\rho=1$ ($n_D = 2$) still matches only $r_1$ via Rank~2 ($F_{1,0.3} = 33.3\%$), yet even an oracle reranker retains at most $\min(3, 2) = 2$ hits within 2 slots ($\mathrm{Cap}_{1,0.3} = 66.7\%$). Total misses ($66.7$\,pp) thus decompose into $0$\,pp detection miss, $33.3$\,pp budget truncation ($\mathrm{Cap}^{\mathrm{full}} - \mathrm{Cap}_1$), and $33.3$\,pp ranking loss ($\Delta^{\mathrm{rank}}_{1,0.3} = 66.7\% - 33.3\%$).
  \item[\trtag{slBlueInk}{Wide $\rho=3$}] Raising budget to $\rho=3$ ($n_D=6$) admits Ranks~5 and 6, lifting recall $F_{3,0.3}$ to $100\%$ and collapsing $\Delta^{\mathrm{rank}}_{3,0.3}$ to $0$\,pp. Across all 103 test dialogues, \cref{eq:pooled_metrics,eq:cap_rank} pool numerators and denominators identically.
\end{tracelist}
\end{walkthroughbox}
\end{table}

\paragraph{Evolution Architecture, Admission Gates, and Runtime.}
\Cref{alg:evolve} runs across two five-round studies on GPT-6 Luna: Stage~1 evolves $H^{(0)}\!\to\!H^{(1)}$ (Round~1) on $\mathcal{D}_{\mathrm{iter}}^{(1)}$ (21 dialogues, 31 shifts), and Stage~2 evolves $H^{(1)}\!\to\!H^{(2)}$ (Round~3) on speaker-pair-disjoint $\mathcal{D}_{\mathrm{iter}}^{(2)}$ (21 dialogues, 42 shifts).
Both stages share aggregate-only $\mathcal{D}_{\mathrm{dev}}$ (17 dialogues, 24 shifts; zero dev traces) and test one-way on $\mathcal{D}_{\mathrm{test}}$ (103 dialogues, 192 shifts), with 1P labels stripped from all non-test splits.
Each round spawns three parallel branches ($k \in \{\mathrm{locate}, \mathrm{describe}, \mathrm{joint}\}$) inside isolated \textbf{AGY} (\texttt{v1.5.18}, \mlogo{gemini}Gemini-4 Neon, high effort) Landlock/seccomp sandboxes blocking network and package commands.
Editors read only \texttt{parent/} and branch-scoped \texttt{feedback/} (opaque \texttt{case-<16hex>} IDs, iteration traces without human reference text or 1P labels, prior same-branch diffs) with zero validation data, writing only to \texttt{candidate/} and \texttt{output/proposal.json}.
Before scoring, \texttt{evolve\_patches.py} (via \texttt{evolve-checkpoint}, up to two revision turns) enforces four admission gates: editable allowlist (\texttt{tool\_guidance.md}, \texttt{checks.md}, \texttt{CODEBOOK.md}, flat \texttt{detectors/*.py}; rejecting frozen files), UTF-8 regular files within size caps (128\,KiB/file, 1\,MiB total), Python \texttt{compile()} checks, and strict Pydantic \texttt{proposal.json} schema ($\le 2{,}000$-char rationale, $\le 12$ case IDs, $\le 6$ forecasts); all 30 proposals passed on first exit.
Admitted patches are scored on $\mathcal{D}_{\mathrm{iter}}$ and $\mathcal{D}_{\mathrm{dev}}$ with 95\% conversation-clustered bootstrap CIs and overhead $\kappa_k^{(t)}$.
Read-only analyst $\Psi$ (\mlogo{gemini}Gemini-4 Neon, high effort) reviews diffs, forecasts, $\mathcal{D}_{\mathrm{iter}}$ traces, and aggregate-only $\mathcal{D}_{\mathrm{dev}}$ paired deltas, promoting a patch only when gains transfer without cross-task drops, stricter-$\mathrm{tIoU}$ regressions, or excess cost (\cref{app:outer_prompts}).
Runtime settings across OpenCode (\texttt{v2.3.0}: 256\,k context, 64\,k output, $>8$\,KiB elision, \texttt{seed=0}, caps of 2,000 steps / 240\,min / 15\,min stall), the four reasoning models (\texttt{high} effort, \texttt{look}-only via \mlogo{qwen}Qwen3.8-Flash at \texttt{low} effort), editors, and judges appear in \cref{tab:impl_details}.

\begin{table}[b!]
  \caption{Complete runtime, model, and reasoning-effort settings across task execution, harness evolution, visual inspection, and multi-judge scoring. All evaluated models share identical OpenCode sandboxing, token budgets, and fixed perceptual rules.}
  \label{tab:impl_details}
  \centering
  \scriptsize
  \tblclean
  \renewcommand{\arraystretch}{1.04}
  \setlength{\tabcolsep}{4.8pt}
  \begin{tabularx}{\textwidth}{@{}L{1.22in}L{1.16in}L{0.58in}Y@{}}
    \toprule
    \tblhdr{System Component} & \tblhdr{Runtime} & \tblhdr{Effort} & \tblhdr{Models and Fixed Hyperparameters} \\
    \midrule
    \textbf{Evaluated Agent LLMs} & OpenCode (\texttt{v2.3.0}) & High & \mlogo{openai}GPT-6 Luna (evolved backbone), \mlogo{claude}Claude Haiku 5.5, \mlogo{zai}GLM-5.3 Flash, and \mlogo{deepseek}DeepSeek-V4.1 Flash (\texttt{1017} snapshot) at the cost-efficient frontier reasoning tier in \texttt{look}-only mode. \\
    \addlinespace[1.5pt]
    \textbf{Execution Sandbox} & Landlock + seccomp & Fixed & 256\,k context window, 64\,k max output, lossless $>8$\,KiB response elision, up to 6 verifier repair rounds (2 immediate plus 4 backed-off, halting after 3 identical failures), fixed anonymization seed~0, and safety caps (2,000 steps, 240\,min, 15\,min stall). \\
    \addlinespace[1.5pt]
    \textbf{Visual \texttt{look} Tool} & Shared vision API & Low & \mlogo{qwen}Qwen3.8-Flash (\texttt{qwen3.8-flash}), capped at 4 contact-sheet images per call with isolated per-attempt look caching across all models and harnesses. \\
    \tmidpad
    \textbf{Editors \& Analyst ($\Psi$)} & AGY (CLI) & High & \mlogo{gemini}Gemini-4 Neon (\texttt{gemini-4-neon}) via AGY (\texttt{v1.5.18}), running two 5-round stages with 3 parallel editing branches (30 candidates total) and aggregate-only validation selection (2,000-step, 240\,min cap). \\
    \addlinespace[1.5pt]
    \textbf{LLM Judge Ensemble} & Text majority vote & High & \mlogo{gemini}Gemini-4 Hydrogen (\texttt{gemini-4-hydrogen}), \mlogo{claude}Claude Sonnet 5.5 (\texttt{claude-sonnet-5-5}), and \mlogo{openai}GPT-6.2 Sol (\texttt{gpt-6.2-sol}) voting independently per 3P and hidden 1P component under strict majority aggregation. \\
    \bottomrule
  \end{tabularx}
\end{table}

\section{Base Alignment and Multimodal Signal Ablation (Findings~1 and 2)}
\label{app:base_ablation}

\subsection{Base-Harness Human vs.\ Peer Alignment (Finding~1)}
\label{app:base_peer}

\begin{figure}[b!]
  \centering
  \includegraphics[width=0.96\textwidth]{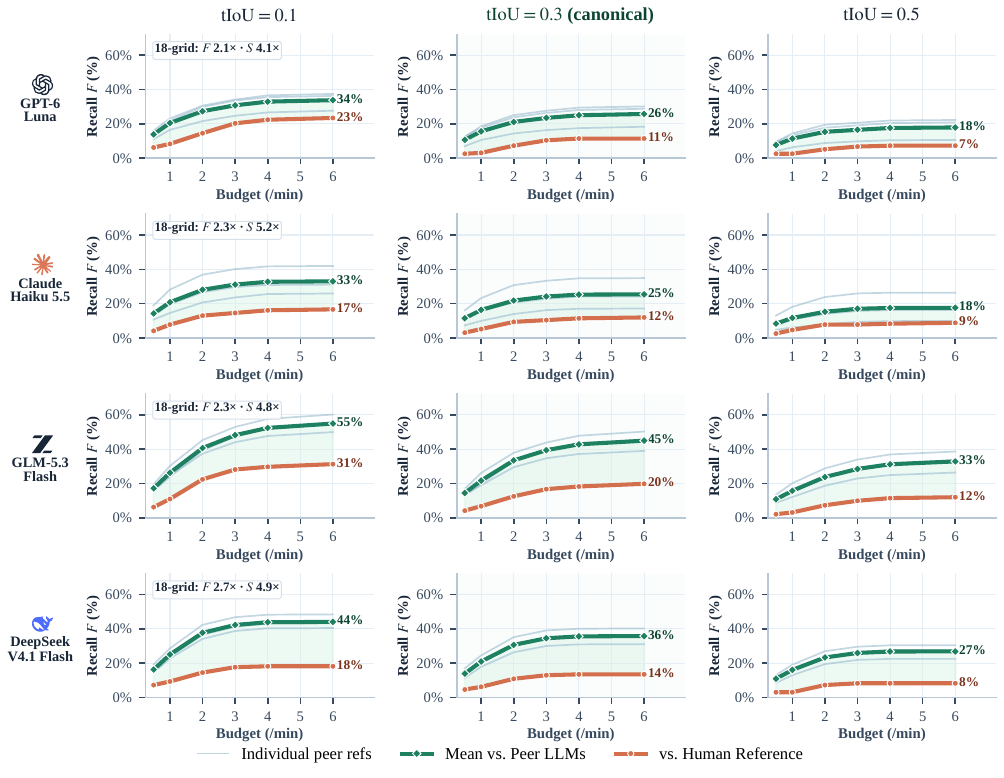}
  \caption{Full 18-grid discovery recall $F$ under $H^{(0)}$ comparing human alignment vs.\ peer consensus across four models (103 test dialogues, 192 shifts). Peer recall exceeds human alignment in every $(\rho, \mathrm{tIoU})$ cell ($2.1\times$--$2.7\times$ on $\overline{F}_{\mathrm{grid}}$, $4.1\times$--$5.2\times$ on $\overline{S}_{\mathrm{grid}}$).}
  \label{fig:app_cross_grid}
\end{figure}

Main-body discovery pairs threshold-averaged 18-grid means ($\overline{F}_{\mathrm{grid}}, \overline{S}_{\mathrm{grid}}$) with canonical midpoint $\mathrm{tIoU}=0.3$ (accommodating $\approx 2$\,s boundary jitter on median 4\,s shifts) at $\rho \in \{2, 6\}$.
\Cref{tab:h0_human} adds split hidden 1P state/reason scores and three-judge Krippendorff's $\alpha$, while \cref{fig:app_cross_grid} sweeps all 18 cells: peer recall exceeds human alignment everywhere across all four models ($2.1\times$--$2.7\times$ on $\overline{F}_{\mathrm{grid}}$, $4.1\times$--$5.2\times$ on $\overline{S}_{\mathrm{grid}}$).

\begin{table}[ht!]
  \caption{Base-harness ($H^{(0)}$) performance against human labels on the held-out test set (103 dialogues, 192 shifts). Discovery gives 18-grid ($\overline{F}_{\mathrm{grid}}, \overline{S}_{\mathrm{grid}}$) and $\mathrm{tIoU}=0.3$ ($F_{2}, F_{6}, S_{6}$, \cref{fig:app_cross_grid}), while attribution lists $F$, $S$, components ($A_{\mathrm{beh}}, A_{\mathrm{st}}, A_{\mathrm{rsn}}$), hidden 1P ($A_{\mathrm{self}}^{\mathrm{st}}, A_{\mathrm{self}}^{\mathrm{rsn}}$), and Krippendorff's $\alpha$. Per column, deep mint \textbf{bold} (\sw{tblPosHi}) marks best, light mint (\sw{tblPosLo}) runner-up, and white lower ranks.}
  \label{tab:h0_human}
  \centering
  \scriptsize
  \tblflush
  \renewcommand{\arraystretch}{1.15}
  \setlength{\tabcolsep}{3.4pt}
  \begin{tabularx}{\textwidth}{@{}Y*{5}{w{r}{3.25em}}@{\hspace{8pt}}*{8}{w{r}{2.65em}}}
    \toprule
    & \multicolumn{5}{c}{\tblhdr{End-to-End Discovery (18-Grid \& $\mathrm{tIoU}=0.3$)}} & \multicolumn{8}{c}{\tblhdr{Directed Attribution (Given Window, $N=192$)}} \\
    \cmidrule(lr){2-6} \cmidrule(l){7-14}
    \tblhdr{Model} & \tblsub{$\overline{F}_{\mathrm{grid}}$} & \tblsub{$\overline{S}_{\mathrm{grid}}$} & \tblsub{$F_{2}$} & \tblsub{$F_{6}$} & \tblsub{$S_{6}$} & \tblsub{$F$} & \tblsub{$S$} & \tblsub{$A_{\mathrm{beh}}$} & \tblsub{$A_{\mathrm{st}}$} & \tblsub{$A_{\mathrm{rsn}}$} & \tblsub{$A_{\mathrm{self}}^{\mathrm{st}}$} & \tblsub{$A_{\mathrm{self}}^{\mathrm{rsn}}$} & \tblsub{$\alpha$} \\
    \midrule
    \mlogo{openai}GPT-6 Luna & 9.6 & 2.3 & 7.3 & 11.5 & 2.6 & 89.1 & 14.6 & 24.6 & 9.9 & 14.6 & 8.2 & 8.8 & \cposAr 0.69 \\
    \mlogo{claude}Claude Haiku 5.5 & 9.1 & 2.1 & 9.4 & 12.0 & 2.3 & 81.8 & 10.4 & 8.3 & 16.6 & 13.4 & 9.6 & 7.0 & 0.67 \\
    \mlogo{zai}GLM-5.3 Flash & \cposC\textbf{14.0} & \cposC\textbf{4.0} & \cposC\textbf{12.5} & \cposC\textbf{19.8} & \cposC\textbf{5.4} & \cposA 97.9 & \cposC\textbf{28.8} & \cposC\textbf{30.9} & \cposC\textbf{27.7} & \cposC\textbf{29.8} & \cposA 17.6 & \cposC\textbf{20.2} & \cposCr\textbf{0.73} \\
    \mlogo{deepseek}DeepSeek-V4.1 Flash & \cposA 10.3 & \cposA 3.6 & \cposA 10.9 & \cposA 13.5 & \cposA 4.7 & \cposC\textbf{100.0} & \cposA 26.4 & \cposA 29.7 & \cposA 24.0 & \cposA 25.5 & \cposC\textbf{17.7} & \cposA 15.6 & \cposAr 0.69 \\
    \bottomrule
  \end{tabularx}
\end{table}

\paragraph{Density and Same-Window Controls.}
\Cref{tab:cross_controls} tests whether reference-count imbalance or window difficulty explains peer consensus.
Truncating peer discovery outputs to the exact human count per dialogue ($k_D = |\mathcal{R}^{\mathrm{hum}}_D|$, $\sim 188$ vs.\ $192$ spans) widens 18-grid recall asymmetry from $2.1\times$--$2.7\times$ to $2.9\times$--$4.2\times$ ($27.7\%$--$44.6\%$ vs.\ $9.1\%$--$14.0\%$; $3.3\times$--$4.8\times$ on rank-1 spans).
Scoring all 12 ordered peer pairs on the \emph{same 192 human shift windows} from $H^{(0)}$ attribution outputs (same judges; model-mean $\alpha=0.75$--$0.77$, pairs $0.72$--$0.82$) removes selection bias: cross-family attribution still runs $1.7\times$--$2.7\times$ above human scores ($28.2\%$--$52.0\%$ vs.\ $10.4\%$--$28.8\%$, matching $1.7\times$--$2.7\times$ on abstention-free accuracy $A$, peaking at $62.1\%$--$64.8\%$ between GLM-5.3 Flash and DeepSeek-V4.1 Flash), rising to $2.2\times$--$6.0\times$ on peers' rank-1 spans (\cref{fig:h0_cross_eval}b,c).
This separates a shared cross-family semantic prior on identical subtle windows from selection overlap.

\begin{table}[t!]
  \caption{Cross-family consensus controls under $H^{(0)}$ (103 dialogues, 192 shifts). \textbf{Left (Density):} $\overline{F}_{\mathrm{grid}}$ (\%) vs.\ humans (192), full peers ($\sim 738$), count-matched ($k_D=|\mathcal{R}^{\mathrm{hum}}_D|$, $\sim 188$), and rank-1 ($\sim 103$), lifting $2.1\times$--$2.7\times$ to $2.9\times$--$4.2\times$. \textbf{Right (Same-Window):} On the \emph{192 human windows} (mean $\alpha=0.75$--$0.77$, pairs $0.72$--$0.82$), peers exceed humans $1.7\times$--$2.7\times$ on $S, A$ ($2.2\times$--$6.0\times$ rank-1).}
  \label{tab:cross_controls}
  \centering
  \scriptsize
  \tblflush
  \renewcommand{\arraystretch}{1.14}
  \setlength{\tabcolsep}{3.8pt}
  \begin{tabularx}{\textwidth}{@{}Yrrrrr@{\hspace{10pt}}rrrrrr@{}}
    \toprule
    & \multicolumn{5}{c}{\tblhdr{Discovery Density Control ($\overline{F}_{\mathrm{grid}}$, \%)}} & \multicolumn{6}{c}{\tblhdr{Attribution Window Control ($N=192$ Human Spans, \%)}} \\
    \cmidrule(lr){2-6} \cmidrule(l){7-12}
    \tblhdr{Model} & \tblsub{Hum.} & \tblsub{Full} & \tblsub{Match $k_D$} & \tblsub{Ratio} & \tblsub{Top-1} & \tblsub{Hum.\ $S$} & \tblsub{Same $S$} & \tblsub{Ratio} & \tblsub{Hum.\ $A$} & \tblsub{Same $A$} & \tblsub{Rank-1 $S$} \\
    \midrule
    \mlogo{openai}GPT-6 Luna & 9.6 & 20.4 & \textbf{27.7} & \textbf{2.9$\times$} & 31.7 & 14.6 & \textbf{31.6} & \textbf{2.2$\times$} & 16.4 & \textbf{35.4} & 44.4 \\
    \mlogo{claude}Claude Haiku 5.5 & 9.1 & 20.7 & \textbf{31.1} & \textbf{3.4$\times$} & 36.6 & 10.4 & \textbf{28.2} & \textbf{2.7$\times$} & 12.7 & \textbf{34.4} & 63.0 \\
    \mlogo{zai}GLM-5.3 Flash & 14.0 & 32.1 & \textbf{44.6} & \textbf{3.2$\times$} & 51.5 & 28.8 & \textbf{49.9} & \textbf{1.7$\times$} & 29.4 & \textbf{50.6} & 63.8 \\
    \mlogo{deepseek}DeepSeek-V4.1 Flash & 10.3 & 28.4 & \textbf{43.2} & \textbf{4.2$\times$} & 50.0 & 26.4 & \textbf{52.0} & \textbf{2.0$\times$} & 26.4 & \textbf{52.0} & 67.2 \\
    \bottomrule
  \end{tabularx}
\end{table}

\subsection{Full 18-Grid Signal Ablation and Visual Signal Evidence (Finding~2)}
\label{app:signal_ablation_full}

\begin{figure}[t!]
  \centering
  \includegraphics[width=0.92\textwidth]{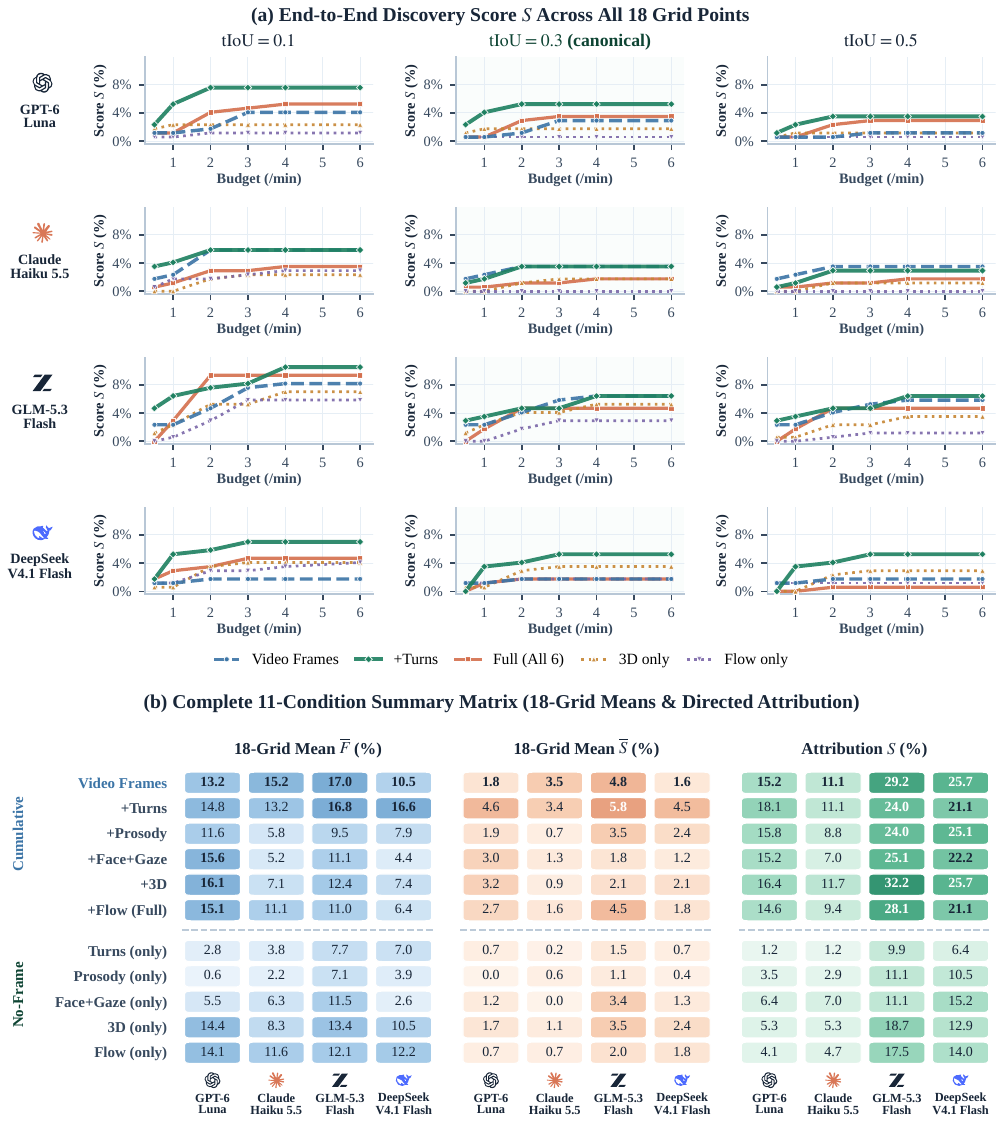}
  \caption{Full 18-grid signal ablation across 11 conditions under $H^{(0)}$ (27 test dialogues, 57 shifts). \textbf{(a)}~Discovery $S$ curves: \textsc{+Turns} leads across thresholds while unguided \textsc{Full} regresses. \textbf{(b)}~11-condition by 4-model matrix of $\overline{F}_{\mathrm{grid}}, \overline{S}_{\mathrm{grid}}$, and attribution $S$.}
  \label{fig:app_ablation_grid}
\end{figure}

\Cref{fig:app_ablation_grid} expands the 27-dialogue ablation (\cref{fig:signal_ablation,tab:signal_ablation}) across all 18 discovery cells and 11 conditions.
Adding turn-taking (\textsc{+Turns}) yields the highest $\overline{S}_{\mathrm{grid}}$ across models (DeepSeek \textsc{+Turns} $S_6$ CI excludes zero), whereas exposing all six signal groups (\textsc{Full}) without screening yields no attribution gain ($-0.6$ to $-4.7$\,pp; per-model 95\% CIs cross zero, though \textsc{Full} raises attribution coverage on Luna and Haiku).
Without frames, standalone \textsc{3D} and \textsc{Flow} retain $84\%$--$90\%$ of \textsc{Video Frames} $\overline{F}_{\mathrm{grid}}$ ($91\%$--$95\%$ at $F_6$) at roughly half the attribution score $S$.

\begin{figure}[t!]
  \centering
  \includegraphics[width=0.80\textwidth]{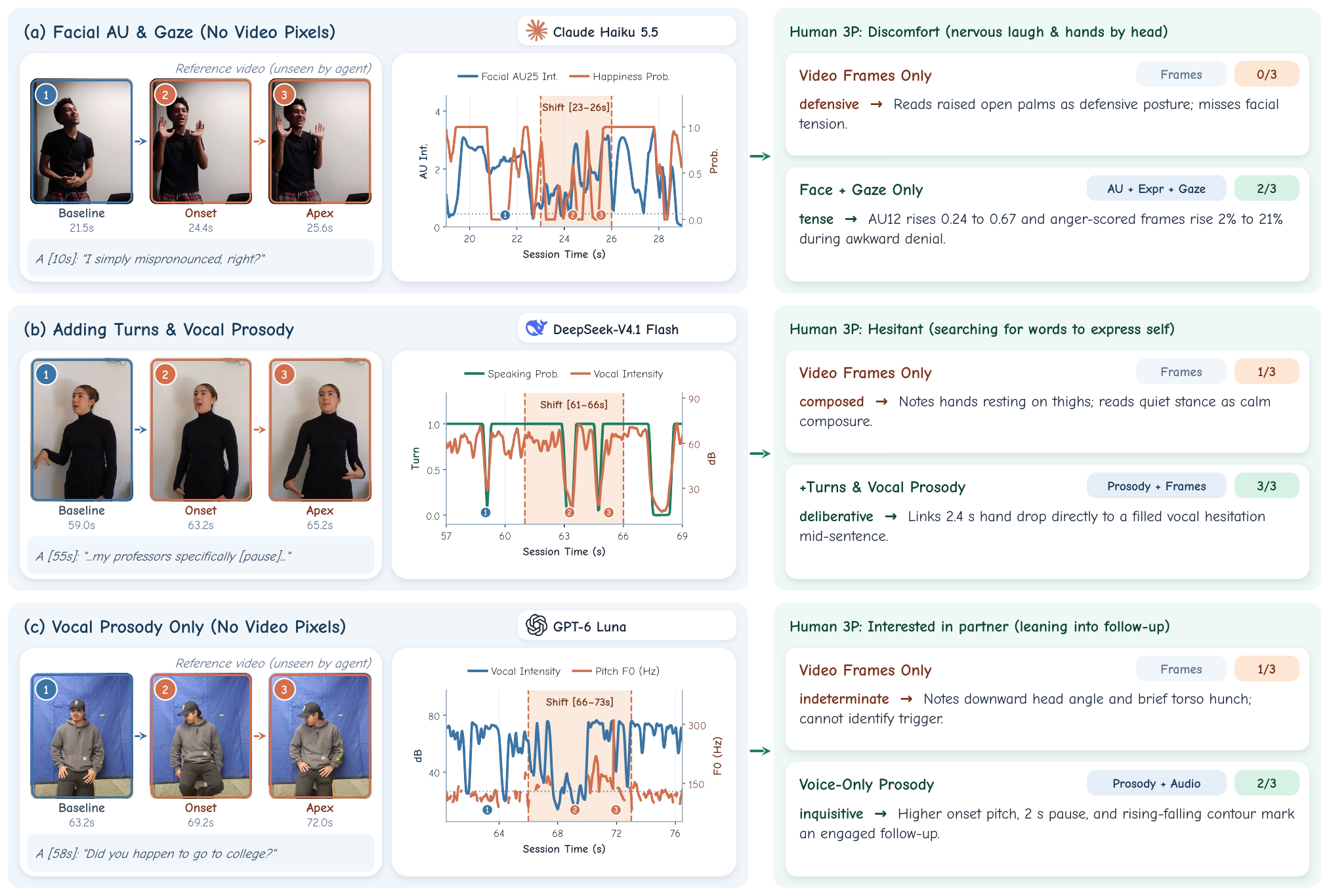}
  \caption{Signal cases under $H^{(0)}$ on three test dialogues. \textbf{(a)}~Claude Haiku 5.5 (\texttt{V03\_S0712\_I00000418}, 23--26\,s): frames ($S=0.00$) vs.\ face/gaze ($S=0.67$). \textbf{(b)}~DeepSeek-V4.1 Flash (\texttt{V03\_S0217\_I00000486}, 61--66\,s): frames ($S=0.33$) vs.\ turns/prosody ($S=1.00$). \textbf{(c)}~GPT-6 Luna (\texttt{V03\_S0446\_I00000025}, 66--73\,s): frames ($S=0.33$) vs.\ prosody ($S=0.67$).}
  \label{fig:app_cases_signals1}
\end{figure}

\begin{figure}[b!]
  \centering
  \includegraphics[width=0.80\textwidth]{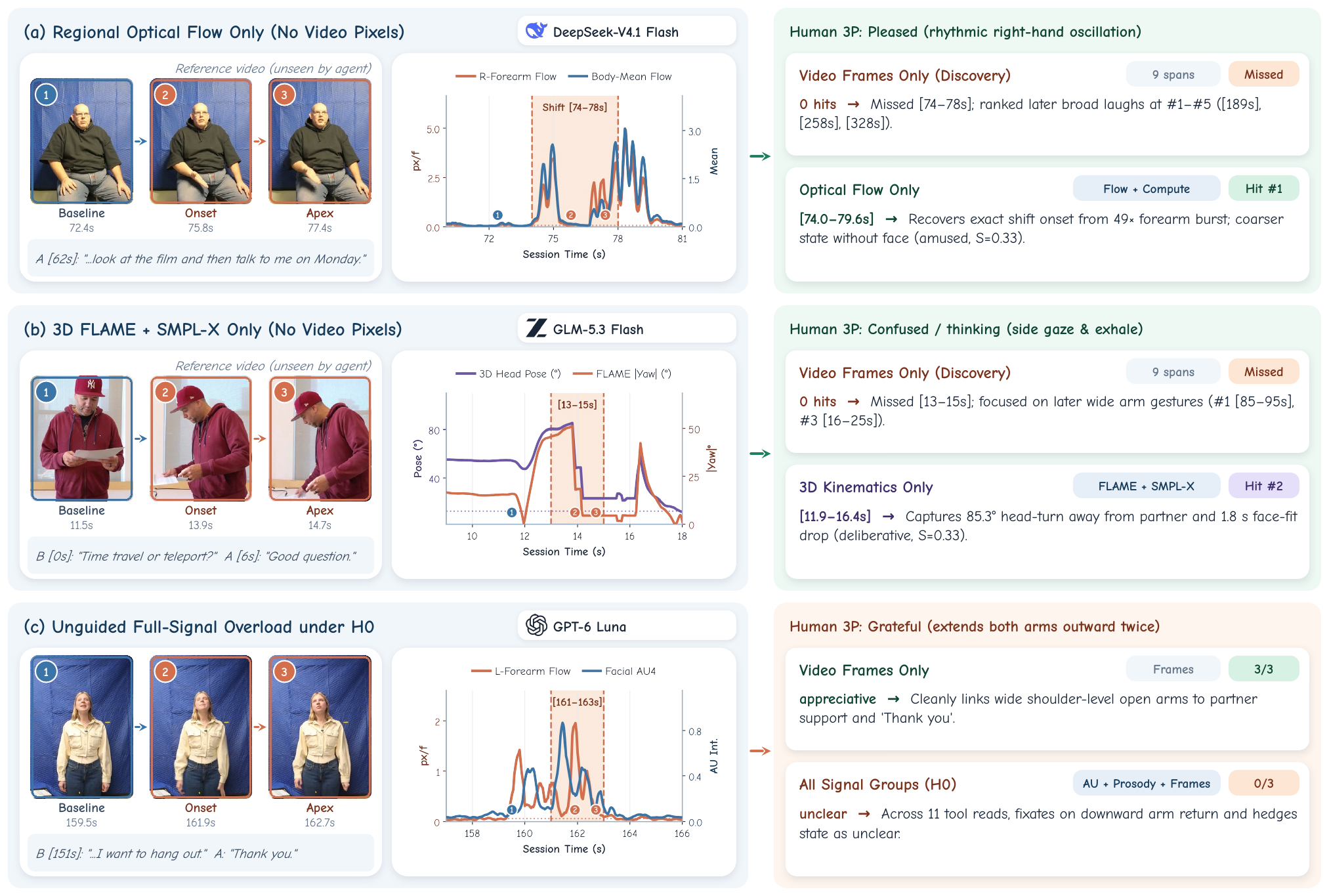}
  \caption{Pixel-free kinematic localization vs.\ unguided full-signal distraction under $H^{(0)}$ on three held-out dialogues. \textbf{(a)}~DeepSeek-V4.1 Flash (\texttt{V03\_S1132\_I00000105}, 74--78\,s): flow hits rank~1 ($49\times$ forearm burst, $S=0.33$) where frames miss. \textbf{(b)}~GLM-5.3 Flash (\texttt{V03\_S0201\_I00000371}, 13--15\,s): 3D head pose hits rank~2 ($85.3^{\circ}$ turn, $S=0.33$) where frames miss. \textbf{(c)}~GPT-6 Luna (\texttt{V03\_S0213\_I00000130}, 161--163\,s): frames score $S=1.00$, whereas unguided \textsc{Full} spends 11 reads and drops to $S=0.00$.}
  \label{fig:app_cases_signals2}
\end{figure}

\paragraph{Qualitative Signal Contrast and Unguided Full-Signal Distraction.}
\Cref{fig:app_cases_signals1,fig:app_cases_signals2} show six held-out dialogues pairing video frames, 25\,Hz tracks, outputs, and verdicts.
In \cref{fig:app_cases_signals1}, numerical streams resolve visual ambiguities: AUs and gaze catch rising AU12 ($0.24\!\to\!0.67$) and an $11\times$ jump in anger-scored frames ($2\%\!\to\!21\%$) during an awkward denial where frames misread raised palms as defensive (\cref{fig:app_cases_signals1}a); turns and vocal intensity link a 2.4\,s hand arrest to mid-sentence hesitation where frames read composure (\cref{fig:app_cases_signals1}b); onset pitch, a 2\,s pause, and a rising-falling contour resolve an inquisitive follow-up where frames hedge (\cref{fig:app_cases_signals1}c).
In \cref{fig:app_cases_signals2}, pixel-free motion streams index timing frames miss: a $49\times$ right-forearm burst hits rank~1 (\cref{fig:app_cases_signals2}a) and an $85.3^{\circ}$ 3D head turn hits rank~2 (\cref{fig:app_cases_signals2}b), though both score $S=0.33$ without facial nuance; in \cref{fig:app_cases_signals2}c, exposing all groups under $H^{(0)}$ distracts GPT-6 Luna across 11 reads, dropping gratitude from $S=1.00$ to $S=0.00$ (\emph{unclear}).

\clearpage
\section{Harness Evolution Breakdown and Zero-Shot Transfer (Findings~3 and 4)}
\label{app:evo_transfer}

\subsection{What Changed Across \texorpdfstring{$H^{(0)} \to H^{(1)} \to H^{(2)}$}{H(0) -> H(1) -> H(2)} and Why It Worked (Finding~3)}
\label{app:evolution_anatomy}

\begin{figure}[t!]
  \centering
  \includegraphics[width=\textwidth]{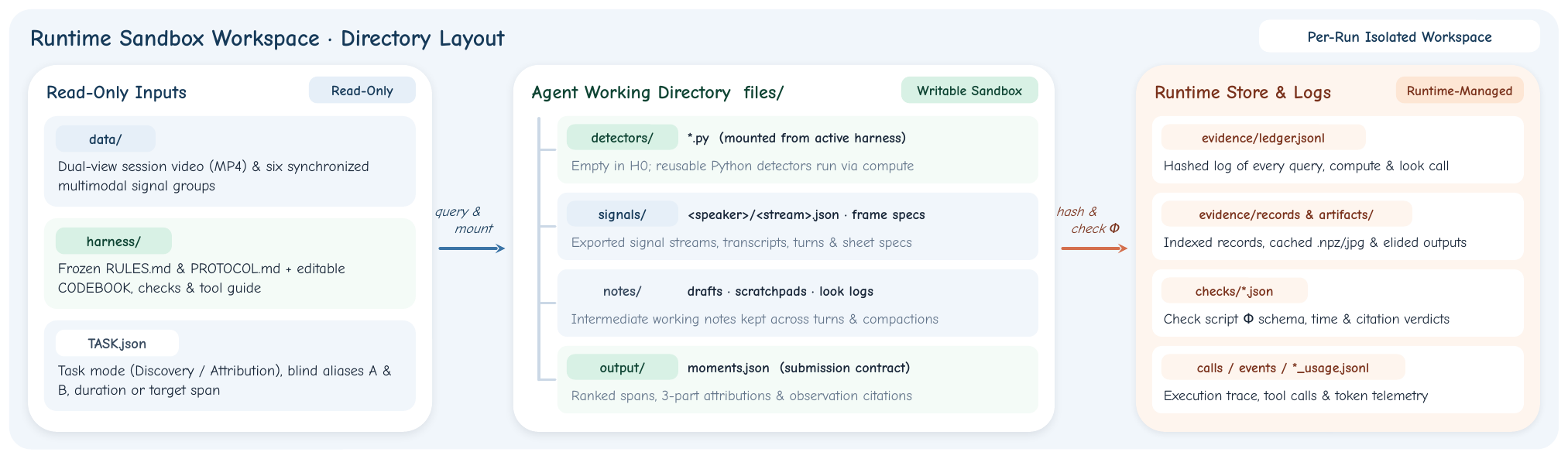}
  \caption{General runtime sandbox directory layout for a \textsc{SubtleLens} run (discovery or attribution), separating read-only inputs and harness files from writable \texttt{files/} and the runtime observation store, check-script $\Phi$ verdicts, and logs.}
  \label{fig:app_harness_workspace}
\end{figure}

Starting from minimal $H^{(0)}$ (immutable \texttt{RULES.md}, \texttt{PROTOCOL.md}, \texttt{dependencies.toml}, and READMEs; empty \texttt{CODEBOOK.md} and \texttt{detectors/}), two evolution stages expand the harness into concise Markdown guidelines and three Python cue detectors inside the isolated runtime sandbox workspace of \cref{fig:app_harness_workspace} (\cref{tab:harness_evolution}, \cref{app:h0_prompt}).

\paragraph{Stage~1 ($H^{(0)}\!\to\!H^{(1)}$) and Stage~2 ($H^{(1)}\!\to\!H^{(2)}$) Mechanisms.}
Under $H^{(0)}$, four failures dominate: abstention on calm thumbnails (attribution coverage $81.8\%$ on Haiku, $89.1\%$ on Luna), fixation on arm gestures over facial AUs, gaze, and vocal breaks, \emph{neutral delivery-label collapse} (\texttt{unclear}, \texttt{emphatic}, \texttt{engaged}), and contrasting target windows against only 1--2\,s neighbors instead of session baselines.
Stage~1 ($H^{(1)}$) adds a five-channel cue inventory, plain phrasing aligned with Rule~R9, anti-collapse rules, and 20--30\,s antecedent grounding in \texttt{CODEBOOK.md}, non-empty submission checks in \texttt{checks.md}, a five-step full-session export workflow in \texttt{tool\_guidance.md}, and \texttt{detectors/span\_departure.py}.
This lifts attribution coverage to $100.0\%$ everywhere, boosts attribution $S$ $+18.8$\,pp on Luna ($14.6\%\!\to\!33.3\%$) and $+15.6$\,pp on held-out Haiku ($10.4\%\!\to\!26.0\%$), and lifts Luna 1P $A_{\mathrm{self}}$ ($8.5\%\!\to\!24.2\%$), while discovery stays limited by \texttt{span\_departure.py} loops ($6.2$--$13.2$ calls; $F_6 = 13.0\%$--$25.0\%$).

Stage~2 ($H^{(2)}$) keeps \texttt{span\_departure.py} unchanged for attribution and adds \texttt{dyadic\_scanner.py} and \texttt{moment\_profiler.py} alongside three guideline updates: tighter anti-collapse calibration and 2--5\,s full-arc discovery rules (\texttt{CODEBOOK.md}), wrap-up removal and Top-6 speaker/timeline diversity checks (\texttt{checks.md}), and a $\le 16$-call visual sweep packing two 12\,s sheets per \texttt{look} call (\texttt{tool\_guidance.md}; lifting batching $1.07$--$1.55\!\to\!1.93$--$1.98$ clips/call).
On test dialogues, $H^{(2)}$ raises discovery $F_6$ ($17.2\%\!\to\!38.0\%$ Luna, $13.0\%\!\to\!26.6\%$ Haiku, $25.0\%\!\to\!38.0\%$ GLM, $21.4\%\!\to\!24.5\%$ DeepSeek), cuts compute calls $37\%$--$73\%$ ($67\%$--$73\%$ on transferred models, down to $3.2$--$3.9$/episode), lowers \texttt{look} calls everywhere, and lifts attribution $+1.6$--$+7.8$\,pp ($41.3\%$ on GLM).

\begin{table}[t!]
  \caption{File-by-file architectural comparison of frozen $H^{(0)}$ against promoted $H^{(1)}$ and $H^{(2)}$ harnesses evolved solely on GPT-6 Luna, reporting exact line counts and mechanisms. \emph{Colors:} mint cells (\swramp{tblPosLo}{tblPosMid}{tblPosHi}) encode Markdown expansion ($10\times$--$20\times$) and Python detectors ($91.5\%$ of $H^{(2)}$). Frozen rules and prompts appear in \cref{app:h0_prompt}; full evolved files are released with the codebase.}
  \label{tab:harness_evolution}
  \centering
  \scriptsize
  \tblclean
  \renewcommand{\arraystretch}{1.14}
  \setlength{\tabcolsep}{3.8pt}
  \begin{tabularx}{\textwidth}{@{}L{1.68in}L{0.52in}w{r}{0.34in}w{r}{0.38in}w{r}{0.42in}Y}
    \toprule
    \tblhdr{Harness File} & \tblhdr{Layer} & \tblhdr{$H^{(0)}$} & \tblhdr{$H^{(1)}$} & \tblhdr{$H^{(2)}$} & \tblhdr{Primary Role \& Evolved Mechanism (\cref{app:h0_prompt})} \\
    \midrule
    \texttt{RULES.md} & Frozen & 21 & 21 & 21 & Immutable R1 to R9 evidence, anonymity, and observer-attribution rules \\
    \texttt{PROTOCOL.md} & Frozen & 40 & 40 & 40 & Immutable task specification, \texttt{locate} and \texttt{describe} schema contract \\
    \texttt{dependencies.toml} & Config & 15 & 15 & 15 & Authorized scientific Python libraries for sandboxed \texttt{compute} calls \\
    \texttt{detectors/README.md} & Docs & 6 & 6 & 6 & Detector contract note (JSON stdout for observation store) \\
    \texttt{sub\_agents/README.md} & Docs & 5 & 5 & 5 & Workspace directory documentation (unchanged across stages) \\
    \tmidpad
    \texttt{CODEBOOK.md} & $H_{\mathrm{cb}}$ & 4 & \cposA 54 & \cposB 73 & Five-channel cue inventory, anti-collapse rules, and baseline contrast \\
    \texttt{checks.md} & $H_{\mathrm{guard}}$ & 3 & \cposA 21 & \cposB 27 & Pre-submission wrap-up drop and anti-bias top-6 salience checklist \\
    \texttt{tool\_guidance.md} & $H_{\mathrm{tool}}$ & 5 & \cposA 55 & \cposB 102 & One-shot signal export, detector CLI pipelines, and 2-sheet batching \\
    \tmidpad
    \texttt{detectors/span\_departure.py} & $H_{\mathrm{det}}$ & 0 & \cposB 441 & \cposB 441 & Schema-adaptive target-span versus session-baseline $z$-score profiler \\
    \texttt{detectors/dyadic\_scanner.py} & $H_{\mathrm{det}}$ & 0 & 0 & \cposC 1,653 & Joint A and B change-point scan, wrap-up filter, and visual plan \\
    \texttt{detectors/moment\_profiler.py} & $H_{\mathrm{det}}$ & 0 & 0 & \cposC 1,028 & Single-call batch FACS AU, prosody, transcript, and salience reranker \\
    \midrule
    \textbf{Total Harness Lines} & \textbf{All (11)} & \textbf{99} & \cposA \textbf{658} & \cposC \textbf{3,411} & \textbf{$34.5\times$ total expansion ($91.5\%$ synthesized Python detector code)} \\
    \bottomrule
  \end{tabularx}
\end{table}

\paragraph{Pruning Deceptively High Dev Candidates (Stage~1 Round~3).}
In \cref{fig:evolution_trajectory}, Stage~1 Round~3 shows unpromoted \texttt{locate} and \texttt{joint} candidates with higher dev $F_6$ and $S$ than $H^{(1)}$.
Analyst $\Psi$'s audit rejected both: the \texttt{joint} edit was dev-only, collapsing $\mathcal{D}_{\mathrm{iter}}^{(1)}$ discovery ($\mathrm{tIoU}=0.3$ $S = 0.0\%$, $-9.7$\,pp, 95\% CI $[-21.4, -1.1]$) with 187 \texttt{frames} errors and 26 compute errors, while \texttt{locate} inflated candidate density $3.3\times$--$5.6\times$ ($4.9$--$5.4$/min vs.\ $1.0$--$1.5$/min) with flat/negative iteration $S$ ($0.0\%$ to $-2.2$\,pp), attribution abstentions ($100.0\%\!\to\!96.8\%$), 107 compute errors, and $2.7\times$ more \texttt{look} calls.
Joint trace and aggregate-dev review caught density inflation and tool instability missed by scalar dev scores.

\begin{table}[t!]
  \caption{Mechanism-level summary of the three evolved Python detectors across $H^{(1)}$ and $H^{(2)}$, mapping algorithmic cores to resolved $H^{(0)}$ failure modes, zero-shot adoption across four model families, and held-out test gains.}
  \label{tab:detector_roles}
  \centering
  \scriptsize
  \tblclean
  \renewcommand{\arraystretch}{1.16}
  \setlength{\tabcolsep}{4.2pt}
  \begin{tabularx}{\textwidth}{@{}L{1.15in}L{0.58in}Y L{1.48in}L{1.42in}@{}}
    \toprule
    \tblhdr{Detector} & \tblhdr{Stage} & \tblhdr{Statistical and Algorithmic Core} & \tblhdr{Failure Mode Resolved} & \tblhdr{Adoption \& Held-Out Lift} \\
    \midrule
    \texttt{span\_departure.py} & $H^{(1)}, H^{(2)}$ (Attr.) & Schema-adaptive parser contrasting $[t_0, t_1]$ against padded out-of-span session baseline via classical $z_{\mathrm{peak}}, z_{\mathrm{mean}}$, MAD-scaled robust $z$, extremity percentiles, constant-baseline guards, and discrete audio-event enrichment. & Eliminates local 1\,s baseline distortion, hand-gesture tunnel vision, missed vocal breaks, and attribution abstention. & Adopted in $78.6\%$ to $98.4\%$ of $H^{(2)}$ attribution runs (any detector $79.7\%$ to $98.4\%$), lifting $S$ $1.2\times$ to $3.3\times$ at $100\%$ coverage. \\
    \tmidpad
    \texttt{dyadic\_scanner.py} & $H^{(2)}$ (Disc.) & Joint dual-speaker 0.25\,s scanner fusing full-session MAD level contrast ($|z_{\mathrm{level}}|$) with sliding local step change-points ($|z_{\mathrm{step}}|$, 0.5\,s gap) across five cue families plus transcript beats, filtering final 8\,s wrap-ups, stratifying across thirds and roles, and emitting a 2-sheet \texttt{inspection\_plan}. & Eliminates single-speaker fixation, slow-drift blindness, blind frame scanning, end-of-session walk-offs, and single-sheet visual queries. & Adopted in $82.5\%$ to $100.0\%$ of $H^{(2)}$ discovery runs, lifting $F_6$ up to $38.0\%$ alongside guideline-driven batching ($1.93$ to $1.98$ clips/call). \\
    \tmidpad
    \texttt{moment\_profiler.py} & $H^{(2)}$ (Disc.) & Single-call batch profiler extracting FACS AU glosses, vocal departure flags, partner and target transcript windows, speaker roles, and structural audit flags, followed by greedy MMR-diversified salience scoring (listener boost, wrap-up penalty, and 20\,s cluster damping). & Eliminates $O(N)$ per-moment compute loops, context bloat, missing vocal or FACS fields, and same-speaker cluster flooding. & Adopted in $98.1\%$ to $100.0\%$ of $H^{(2)}$ discovery runs, cutting compute calls $37\%$ to $73\%$ ($67\%$--$73\%$ on held-out models) while exposing the open $\Delta^{\mathrm{rank}}_2$ gap. \\
    \bottomrule
  \end{tabularx}
\end{table}

\paragraph{Detector Roles and Cross-Family Transfer Mechanisms.}
\Cref{tab:detector_roles} summarizes the three detectors' division of labor.
For attribution, \texttt{span\_departure.py} parses exported JSON/JSONL/CSV streams, excludes a buffer around $[t_0, t_1]$ to form a speaker-specific baseline, ranks departures by $\max(|z_{\mathrm{peak}}|, |z_{\mathrm{mean}}|)$, MAD-robust $z$, and extremity percentiles, and guards zero-variance channels (rare audio events or quiet brows) against division by zero.
For discovery, \texttt{dyadic\_scanner.py} pairs session-wide MAD contrast with 0.25\,s sliding step contrast (0.5\,s gap) to catch sudden shifts masked by slow drift, masks unvoiced $F_0$, suppresses final 8\,s wrap-ups, locates quiet baselines, and compiles paired 12\,s two-sheet \texttt{look} batches.
\texttt{moment\_profiler.py} then enriches all draft moments in one call (FACS codes, vocal flags, partner text, role tags) and ranks them via Maximal Marginal Relevance (listener boost $\times 1.18$, wrap-up penalty $\times 0.25$, 10--20\,s same-speaker damping $\times 0.50$--$0.65$).
Weighting raw physical $z$-amplitudes and audio events heavily in this ranker is consistent with overt cues outranking subtle social shifts, matching the 11--19\,pp ranking loss $\Delta^{\mathrm{rank}}_2$ (\cref{tab:evolution_main}, \cref{fig:app_cases_frontiers}a, Trace~2).
Zero-shot transfer across other model families appears to stem from offloading baseline math and schema formatting into deterministic Python ($79.7\%$--$100.0\%$ adoption across transferred models), enforcing a fixed scan--batch--profile loop (cutting Stage~2 compute calls $67\%$--$73\%$ on other families), and applying explicit anti-collapse rules that lift hidden 1P self-reports $1.4\times$--$2.6\times$ ($1.4\times$--$2.3\times$ on other families).

\begin{figure}[t!]
  \centering
  \includegraphics[width=\textwidth]{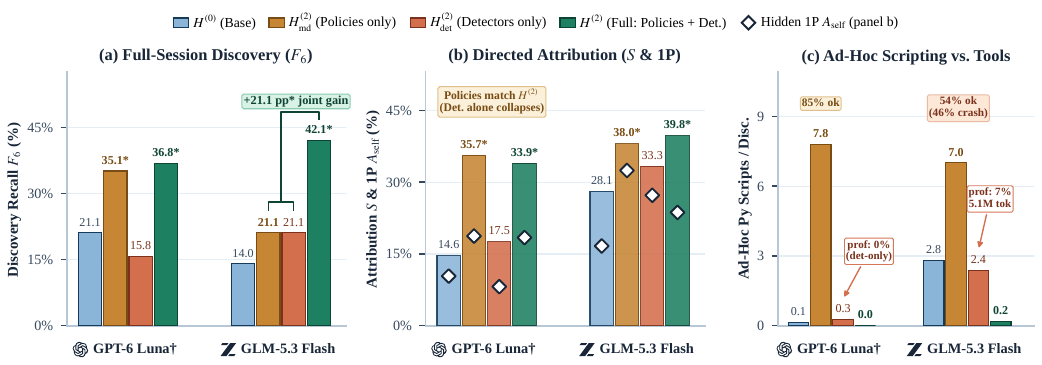}
  \caption{Symmetric $2\times 2$ ablation separating guidelines ($H^{(2)}_{\mathrm{md}}$) from detectors ($H^{(2)}_{\mathrm{det}}$) on 27 test dialogues (57 shifts; Luna$^{\dagger}$, GLM). \textbf{(a)}~On discovery ($F_6$), pairing both layers doubles held-out GLM recall to $42.1\%$ ($+21.1$\,pp$^*$ over each). \textbf{(b)}~On attribution ($S, A_{\mathrm{self}}$), guidelines carry most lift while bare detectors fail on Luna. \textbf{(c)}~Without detectors, models write $7.0$--$7.8$ ad-hoc scripts ($85\%$ ok on Luna vs.\ $54\%$ on GLM); without guidelines, \texttt{moment\_profiler.py} drops to $0\%$--$7\%$ and GLM hits $5.06$\,M tokens ($+58\%$ vs.\ $H^{(2)}$).}
  \label{fig:app_harness_ablation}
\end{figure}

\begin{table}[t!]
  \caption{Symmetric $2\times 2$ ablation of guidelines vs.\ Python detectors on 27 test dialogues (57 shifts; Luna$^{\dagger}$, GLM). Editable MD/Py lines: $H^{(2)}_{\mathrm{md}}$ ($190/0$, ad-hoc \texttt{compute} allowed), $H^{(2)}_{\mathrm{det}}$ ($17/3{,}122$, minimal Markdown + paths). \textbf{Top:} Scores/telemetry ($^*$ = 95\% CI vs.\ $H^{(0)}$ excluding zero, $B=10{,}000$). \textbf{Bottom:} Contrasts (\textbf{bold} $p<0.05$; \texttt{AdhPy} = ad-hoc scripts). \texttt{Mtok} includes auto-compaction tokens and \texttt{Det} counts populated (non-\texttt{no\_data}) runs, matching \cref{tab:behavioral_efficiency}; \texttt{Clp/Lk} = clips/\texttt{look}; unrounded deltas ($\pm 0.1$ rounding).}
  \label{tab:harness_ablation}
  \centering
  \scriptsize
  \tblflush
  \renewcommand{\arraystretch}{1.08}
  \setlength{\tabcolsep}{3.0pt}
  \newcommand{\cib}[2]{\makecell[r]{\textbf{#1}\\[-1.2pt]{\fontsize{5.4pt}{6.2pt}\selectfont\textbf{#2}}}}
  \newcommand{\cin}[2]{\makecell[r]{#1\\[-1.2pt]{\fontsize{5.4pt}{6.2pt}\selectfont\textcolor{black!68}{#2}}}}
  \begin{tabularx}{\textwidth}{@{}Y l c *{5}{r} | *{5}{r}@{}}
    \toprule
    \tblhdr{Model} & \tblhdr{Harness} & \tblsub{MD/Py} & \tblsub{$\overline{F}_{\mathrm{grid}}$} & \tblsub{$F_6$} & \tblsub{$S_6$} & \tblsub{Attr\,$S$} & \tblsub{1P} & \tblsub{Mtok} & \tblsub{Clp/Lk} & \tblsub{AdhPy} & \tblsub{Det\,D\%} & \tblsub{Det\,A\%} \\
    \midrule
    \cellcolor{white} & $H^{(0)}$ & 12/0 & 15.1 & 21.1 & 3.5 & 14.6 & 10.4 & 1.36 & 1.10 & 0.1 & 0.0 & 0.0 \\
    \cellcolor{white} & $H^{(1)}$ & 130/441 & 15.5 & 17.5 & 7.0$^*$ & 33.3$^*$ & \textbf{22.8}$^*$ & 3.78 & 1.48 & 0.3 & 66.7 & \textbf{98.2} \\
    \hlstageone
    \cellcolor{white}\mlogo{openai}GPT-6 Luna$^{\dagger}$ & $H^{(2)}_{\mathrm{md}}$ & 190/0 & \textbf{23.7}$^*$ & 35.1$^*$ & \textbf{13.4}$^*$ & \textbf{35.7}$^*$ & 18.8$^*$ & 3.22 & \textbf{1.99} & \textcolor{slCoralInk}{\textbf{7.8}} & 0.0 & 0.0 \\
    \cellcolor{white} & $H^{(2)}_{\mathrm{det}}$ & 17/3,122 & 12.4 & 15.8 & 3.5 & 17.5 & 8.2 & 2.01 & 1.21 & 0.3 & 44.4 & 0.0 \\
    \hlstagetwo
    \cellcolor{white} & $H^{(2)}$ & 202/3,122 & 21.6 & \textbf{36.8}$^*$ & 9.9 & 33.9$^*$ & 18.4$^*$ & 3.50 & 1.94 & \textbf{0.0} & \textbf{100.0} & 93.0 \\
    \tmid
    \cellcolor{white} & $H^{(0)}$ & 12/0 & 11.0 & 14.0 & 4.7 & 28.1 & 16.7 & 3.37 & 1.04 & 2.8 & 0.0 & 0.0 \\
    \cellcolor{white} & $H^{(1)}$ & 130/441 & 13.4 & 24.6 & 5.3 & 33.3 & 22.8$^*$ & 4.03 & 1.06 & 0.6 & 96.3 & 89.5 \\
    \hlstageone
    \cellcolor{white}\mlogo{zai}GLM-5.3 Flash & $H^{(2)}_{\mathrm{md}}$ & 190/0 & 13.9 & 21.1 & 9.4 & 38.0$^*$ & \textbf{32.5}$^*$ & 3.30 & 1.96 & \textcolor{slCoralInk}{\textbf{7.0}} & 0.0 & 0.0 \\
    \cellcolor{white} & $H^{(2)}_{\mathrm{det}}$ & 17/3,122 & 14.4 & 21.1 & 5.8 & 33.3 & 27.3$^*$ & \textcolor{slCoralInk}{\textbf{5.06}} & 1.05 & 2.4 & 77.8 & 33.3 \\
    \hlstagetwo
    \cellcolor{white} & $H^{(2)}$ & 202/3,122 & \textbf{23.6}$^*$ & \textbf{42.1}$^*$ & \textbf{18.1}$^*$ & \textbf{39.8}$^*$ & 23.7$^*$ & \textbf{3.20} & \textbf{1.99} & \textbf{0.2} & \textbf{100.0} & \textbf{98.2} \\
    \midrule
    \multicolumn{13}{@{}l}{\textbf{Paired Bootstrap 95\% CIs ($B=10{,}000$, 27 dialogues): Added Value of Python Detectors vs.\ Markdown Policies}} \\
    \midrule
    \tblhdr{Model} & \multicolumn{2}{l}{\tblhdr{Added-Value Contrast}} & \tblsub{$\Delta\overline{F}_{\mathrm{grid}}$} & \tblsub{$\Delta F_6$} & \tblsub{$\Delta S_6$} & \tblsub{$\Delta\text{Attr}\,S$} & \tblsub{$\Delta\text{1P}$} & \multicolumn{5}{l}{\tblhdr{Key Observation (Discovery / Attribution)}} \\
    \midrule
    \cellcolor{white} & \multicolumn{2}{l}{$H^{(2)} - H^{(2)}_{\mathrm{md}}$ (Det.)} & \cin{-2.0}{[-8.9,+5.2]} & \cin{+1.8}{[-6.7,+11.3]} & \cin{-3.5}{[-8.5,+1.3]} & \cin{-1.8}{[-9.3,+5.8]} & \cin{-0.3}{[-5.8,+5.6]} & \multicolumn{5}{l}{Host compensates via 7.8 ad-hoc scripts (85\% ok)} \\
    \cellcolor{white}\mlogo{openai}GPT-6 Luna$^{\dagger}$ & \multicolumn{2}{l}{$H^{(2)} - H^{(2)}_{\mathrm{det}}$ (Pol.)} & \cib{+9.3}{[+0.4,+17.9]} & \cib{+21.1}{[+7.7,+33.9]} & \cin{+6.4}{[+0.0,+12.5]} & \cib{+16.4}{[+8.6,+24.2]} & \cib{+10.3}{[+5.3,+15.7]} & \multicolumn{5}{l}{Bare detectors fail (\texttt{prof}\,0\%, \texttt{span}\,0\%)} \\
    \tmid
    \cellcolor{white} & \multicolumn{2}{l}{$H^{(2)} - H^{(2)}_{\mathrm{md}}$ (Det.)} & \cib{+9.6}{[+3.8,+16.1]} & \cib{+21.1}{[+9.3,+32.6]} & \cib{+8.8}{[+1.2,+17.0]} & \cin{+1.8}{[-5.7,+10.1]} & \cin{-8.8}{[-18.1,+0.9]} & \multicolumn{5}{l}{\textbf{Joint gain:} 46\% ad-hoc crash $\to$ 100\% det., $+21.1^*$ $F_6$} \\
    \cellcolor{white}\mlogo{zai}GLM-5.3 Flash & \multicolumn{2}{l}{$H^{(2)} - H^{(2)}_{\mathrm{det}}$ (Pol.)} & \cib{+9.2}{[+0.4,+17.4]} & \cib{+21.1}{[+9.4,+31.9]} & \cib{+12.3}{[+5.7,+20.0]} & \cin{+6.4}{[-1.6,+15.6]} & \cin{-3.6}{[-13.0,+6.4]} & \multicolumn{5}{l}{\textbf{Joint gain:} \texttt{prof}\,7\% \& 5.06M tok $\to$ 100\% \& 3.20M} \\
    \bottomrule
  \end{tabularx}
\end{table}

\paragraph{Symmetric $2\times 2$ Ablation of Guidelines vs.\ Detectors.}
On the 27-dialogue subset (57 shifts; \cref{fig:app_harness_ablation,tab:harness_ablation}), we contrast $H^{(2)}_{\mathrm{md}}$ (190 Markdown lines, 0 detector lines; ad-hoc Python permitted) against $H^{(2)}_{\mathrm{det}}$ (17 minimal Markdown lines, 3,122 detector lines).
On held-out GLM-5.3 Flash discovery, neither guidelines alone ($F_6=21.1\%$, $S_6=9.4\%$) nor bare detectors alone ($F_6=21.1\%$, $S_6=5.8\%$) beat $H^{(0)}$ ($14.0\%$) reliably; combining both in $H^{(2)}$ reaches $F_6=42.1\%$ and $S_6=18.1\%$ ($\Delta F_6=+21.1$\,pp$^*$ over each, $\Delta \overline{F}_{\mathrm{grid}}=+9.6^*/+9.2^*$\,pp, $\Delta S_6=+8.8^*/+12.3^*$\,pp) at lower tokens ($3.20$\,M vs.\ $3.30$\,M / $5.06$\,M).
Under $H^{(2)}_{\mathrm{md}}$, both models write ad-hoc Python ($7.8$ scripts/dialogue on Luna, $7.0$ on GLM): Luna succeeds on $85\%$ and matches $H^{(2)}$ accuracy (at $1.5\times$ compute calls), whereas $46\%$ of GLM's ad-hoc scripts fail ($3.8/7.0$ ok) until packaged into prebuilt detectors ($100\%$ adoption, $0.2$ ad-hoc scripts).
On pre-localized attribution windows, $H^{(2)}_{\mathrm{md}}$ retains nearly the full gain ($35.7\%$ vs.\ $33.9\%$ Luna; $38.0\%$ vs.\ $39.8\%$ and $32.5\%$ 1P on GLM) and drives two-clip batching ($1.96$--$1.99$ clips/call), whereas bare detectors ($H^{(2)}_{\mathrm{det}}$) collapse \texttt{moment\_profiler.py} usage to $0\%$ (Luna) and $7.4\%$ (GLM), drop \texttt{span\_departure.py} attribution usage to $0.0\%$ and $33.3\%$, revert batching to $1.05$--$1.21$, and raise GLM discovery compute $+58\%$ ($5.06$\,M tokens, $113.0$ turns) at flat recall.

\subsection{Full 18-Grid Zero-Shot Transfer Sweeps and Controls (Finding~4)}
\label{app:transfer_full}

\paragraph{Judge Neutrality, Clustered CIs, Length, and Interactional Roles.}
\Cref{tab:judge_audit,tab:evolution_ci,tab:duration_strat} audit statistical reliability across all 103 test dialogues (192 shifts).
In \cref{tab:judge_audit}, every judge scores $H^{(2)} > H^{(0)}$ across all four models on both 3P and hidden 1P ($24/24$ pairs), with GPT-6.2 Sol grading GPT-6 Luna strictest and steady inter-judge agreement ($H^{(2)}$ $\alpha_{\mathrm{3P}}=0.66$--$0.73$, $77.1\%$--$81.8\%$ unanimous; $\alpha_{\mathrm{1P}}=0.61$--$0.73$; $\alpha_{\mathrm{disc}}=0.65$--$0.71$).
In \cref{tab:evolution_ci}, $B=10{,}000$ conversation-clustered paired bootstrap 95\% CIs exclude zero on $26/28$ overall $H^{(0)}\!\to\!H^{(2)}$ cells (all four models on $\overline{F}_{\mathrm{grid}}$, $F_6$, $S_6$, attribution $S$, and 1P $A_{\mathrm{self}}$), while incremental Stage~2 ($H^{(1)}\!\to\!H^{(2)}$) effects vary by family (all four 1P CIs and DeepSeek's Stage~2 CIs cross zero).
Because evolution/dev dialogues average $4.3$--$5.4$\,min vs.\ $2.9$\,min on test (\cref{tab:splits}), \cref{tab:duration_strat} (Panel~A) splits test dialogues at $3$\,min (62 shorter vs.\ 41 longer), showing positive $H^{(0)}\!\to\!H^{(2)}$ lifts in both subsets across all families.
Across interactional regimes, the 192 test shifts are brief (median $4.0$\,s, IQR $3.0$--$6.0$\,s, $69.8\% \le 5$\,s, $95.8\% \le 10$\,s; $8/192 = 4.2\%$ exceed $10$\,s) and comprise 49 \emph{Listener/Silent} ($25.5\%$: 43 partner-speaking, 6 pauses; $40/192 = 20.8\%$ strictly silent), 44 \emph{Turn Handoff} ($22.9\%$), and 99 \emph{Speaker Solo} ($51.6\%$; partner speaks within 20\,s prior in $84.9\%$ of shifts).
In \cref{tab:duration_strat} (Panel~B), $H^{(2)}$ raises $S$ and $A_{\mathrm{rsn}}$ in every role across all four models, including $+12.3$ to $+31.1$\,pp $A_{\mathrm{rsn}}$ on silent listeners (Luna $5.0\times$, $7.7\%\!\to\!38.8\%$), with peak attribution $S$ during turn handoffs ($37.1\%$--$45.5\%$).

\paragraph{Observer--Participant Perspective Divergence (3P vs.\ Hidden 1P).}
To test whether hidden 1P lifts merely reflect correlation with 3P labels optimized during evolution, we score all 192 human 3P annotations against their paired 1P self-reports under the same judges and \texttt{SELF\_PROMPT} (\cref{app:outer_prompts}).
Human 3P and 1P annotations overlap on only $15.1\%$ of state--reason units ($18.2\%$ state [$35/192$], $12.0\%$ reason [$23/192$]; $\alpha=0.633$, $84.6\%$ unanimous; per-judge $13.8\%$--$22.4\%$), agreeing on both fields in $9/192$ shifts ($4.7\%$), at least one in $49/192$ ($25.5\%$), and diverging completely ($0/2$) on $143/192$ ($74.5\%$).
Treating this split strictly as a perspective-divergence stratification rather than a baseline against longer agent outputs, \cref{tab:duration_strat} (Panel~C) shows $H^{(0)}\!\to\!H^{(2)}$ lifts 1P alignment across all four models even on the 143 complete-disagreement shifts ($+5.6$ to $+12.0$\,pp conditional; $+5.6$ to $+12.6$\,pp unconditional controlling $H^{(0)}$ abstentions; all 4 clustered 95\% CIs exclude zero).
Unit-level analysis over all 326 disagreement units yields the same 4/4 significance (Luna $+11.6$\,pp $[+6.9, +17.0]$, Haiku $+8.3$\,pp $[+3.3, +13.5]$, GLM $+9.3$\,pp $[+5.3, +13.5]$, DeepSeek $+6.4$\,pp $[+2.3, +10.9]$), ruling out 3P--1P overlap as the sole mechanism behind hidden self-report transfer.

\begin{table}[t!]
  \caption{Per-judge audit and inter-judge reliability across $H^{(0)}, H^{(1)}, H^{(2)}$ (103 test dialogues, 192 shifts). Left: 3P attribution $S$ (\%) under majority vote (Maj.) and each judge (\mlogo{gemini}Gemini-4 Hydrogen, \mlogo{claude}Claude Sonnet 5.5, \mlogo{openai}GPT-6.2 Sol). Middle: hidden 1P $A_{\mathrm{self}}$ (\%) per judge. Right: Krippendorff's $\alpha$ and unanimous 3/3 rate (Unan., \%) on 3P, 1P ($\alpha_{\mathrm{1P}}$), and discovery ($\alpha_{\mathrm{disc}}$, $\rho=6, \mathrm{tIoU}=0.3$). All judges score $H^{(2)} > H^{(0)}$ across $24/24$ judge--model pairs ($H^{(2)}$ $\alpha_{\mathrm{3P}}=0.66$--$0.73$).}
  \label{tab:judge_audit}
  \centering
  \scriptsize
  \tblflush
  \renewcommand{\arraystretch}{1.12}
  \setlength{\tabcolsep}{2.4pt}
  \begin{tabularx}{\textwidth}{@{}Yw{c}{2.1em}*{4}{w{r}{2.45em}}@{\hspace{6pt}}*{3}{w{r}{2.45em}}@{\hspace{6pt}}*{4}{w{r}{2.55em}}}
    \toprule
    & & \multicolumn{4}{c}{\tblhdr{3P Attribution $S$ (\%)}} & \multicolumn{3}{c}{\tblhdr{Hidden 1P $A_{\mathrm{self}}$ (\%)}} & \multicolumn{4}{c}{\tblhdr{Inter-Judge Reliability}} \\
    \cmidrule(lr){3-6} \cmidrule(lr){7-9} \cmidrule(l){10-13}
    \tblhdr{Model} & \tblhdr{Harn.} & \tblsub{Maj.} & \tblsub{Gem.} & \tblsub{Cld.} & \tblsub{GPT} & \tblsub{Gem.} & \tblsub{Cld.} & \tblsub{GPT} & \tblsub{$\alpha_{\mathrm{3P}}$} & \tblsub{Unan.} & \tblsub{$\alpha_{\mathrm{1P}}$} & \tblsub{$\alpha_{\mathrm{disc}}$} \\
    \midrule
    & $H^{(0)}$ & 14.6 & 18.2 & 13.0 & 14.2 & 9.9 & 7.9 & 7.9 & 0.69 & 86.7 & 0.76 & 0.66 \\
    \hlstageone
    \cellcolor{white} & $H^{(1)}$ & 33.3 & 33.5 & 42.7 & 28.8 & 22.7 & 28.1 & 22.9 & 0.69 & 79.0 & 0.78 & 0.70 \\
    \hlstagetwo
    \cellcolor{white}\multirow{-3}{*}{\mlogo{openai}GPT-6 Luna$^{\dagger}$} & $H^{(2)}$ & \textbf{34.9} & \textbf{35.2} & \textbf{39.1} & \textbf{27.8} & \textbf{28.1} & \textbf{22.7} & \textbf{19.3} & 0.73 & 81.8 & 0.73 & 0.68 \\
    \tmid
    & $H^{(0)}$ & 10.4 & 12.3 & 9.4 & 10.6 & 10.8 & 8.0 & 7.6 & 0.67 & 88.5 & 0.64 & 0.71 \\
    \hlstageone
    \cellcolor{white} & $H^{(1)}$ & 26.0 & 32.8 & 20.7 & 28.0 & 23.7 & 14.3 & 16.7 & 0.65 & 79.3 & 0.65 & 0.86 \\
    \hlstagetwo
    \cellcolor{white}\multirow{-3}{*}{\mlogo{claude}Claude Haiku 5.5} & $H^{(2)}$ & \textbf{33.9} & \textbf{35.9} & \textbf{38.0} & \textbf{26.2} & \textbf{25.3} & \textbf{19.8} & \textbf{16.9} & 0.66 & 77.1 & 0.61 & 0.71 \\
    \tmid
    & $H^{(0)}$ & 28.8 & 33.3 & 26.0 & 28.3 & 20.7 & 17.8 & 20.7 & 0.73 & 82.8 & 0.73 & 0.59 \\
    \hlstageone
    \cellcolor{white} & $H^{(1)}$ & 34.4 & 43.2 & 29.0 & 34.4 & 33.6 & 22.7 & 25.5 & 0.68 & 78.1 & 0.64 & 0.69 \\
    \hlstagetwo
    \cellcolor{white}\multirow{-3}{*}{\mlogo{zai}GLM-5.3 Flash} & $H^{(2)}$ & \textbf{41.3} & \textbf{41.7} & \textbf{44.8} & \textbf{35.8} & \textbf{32.3} & \textbf{29.2} & \textbf{24.5} & 0.73 & 80.2 & 0.71 & 0.70 \\
    \tmid
    & $H^{(0)}$ & 26.4 & 29.5 & 31.1 & 24.5 & 16.7 & 18.2 & 14.8 & 0.69 & 81.2 & 0.73 & 0.73 \\
    \hlstageone
    \cellcolor{white} & $H^{(1)}$ & 29.3 & 40.1 & 25.5 & 27.6 & 30.7 & 16.1 & 20.6 & 0.62 & 75.3 & 0.57 & 0.72 \\
    \hlstagetwo
    \cellcolor{white}\multirow{-3}{*}{\mlogo{deepseek}DeepSeek-V4.1 Flash} & $H^{(2)}$ & \textbf{32.1} & \textbf{32.6} & \textbf{38.0} & \textbf{26.6} & \textbf{26.3} & \textbf{24.5} & \textbf{18.2} & 0.67 & 78.3 & 0.69 & 0.65 \\
    \bottomrule
  \end{tabularx}
\end{table}

\begin{figure}[t!]
  \centering
  \includegraphics[width=0.88\textwidth]{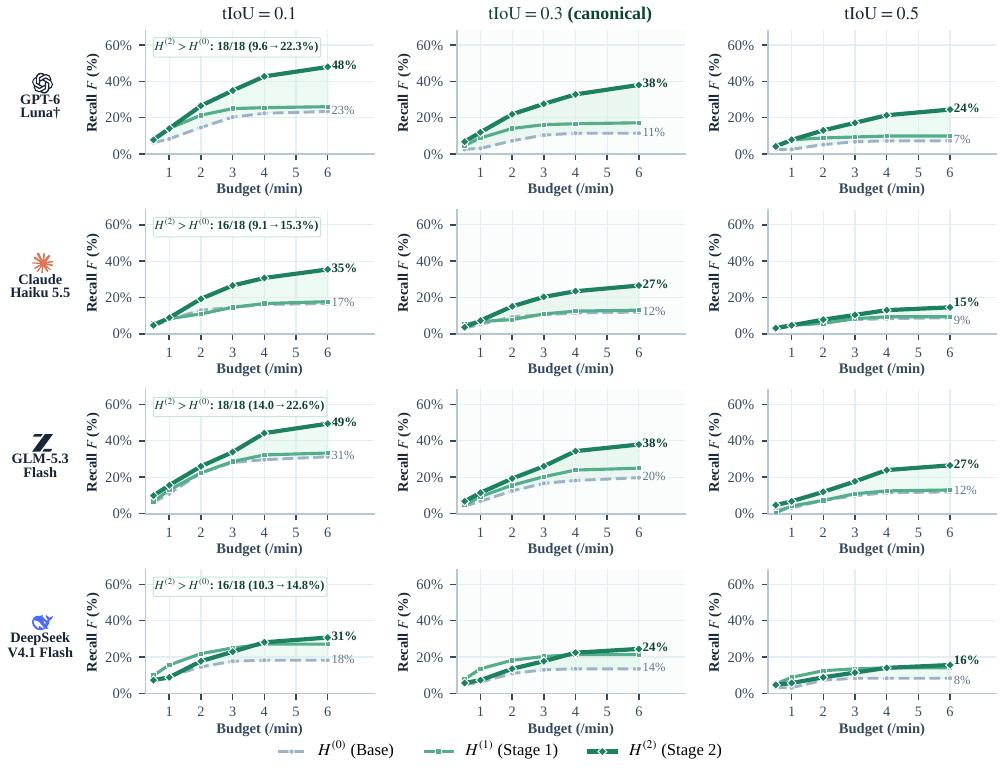}
  \caption{Full 18-grid discovery recall $F$ across $H^{(0)}, H^{(1)}, H^{(2)}$ on 103 test dialogues (192 shifts). Harnesses evolved on GPT-6 Luna$^{\dagger}$ outperform $H^{(0)}$ on 68/72 cells ($94.4\%$) across thresholds, while widening the gap between tight ($\rho\le 2$) and relaxed budgets.}
  \label{fig:app_evolve_F}
\end{figure}

\begin{figure}[t!]
  \centering
  \includegraphics[width=0.82\textwidth]{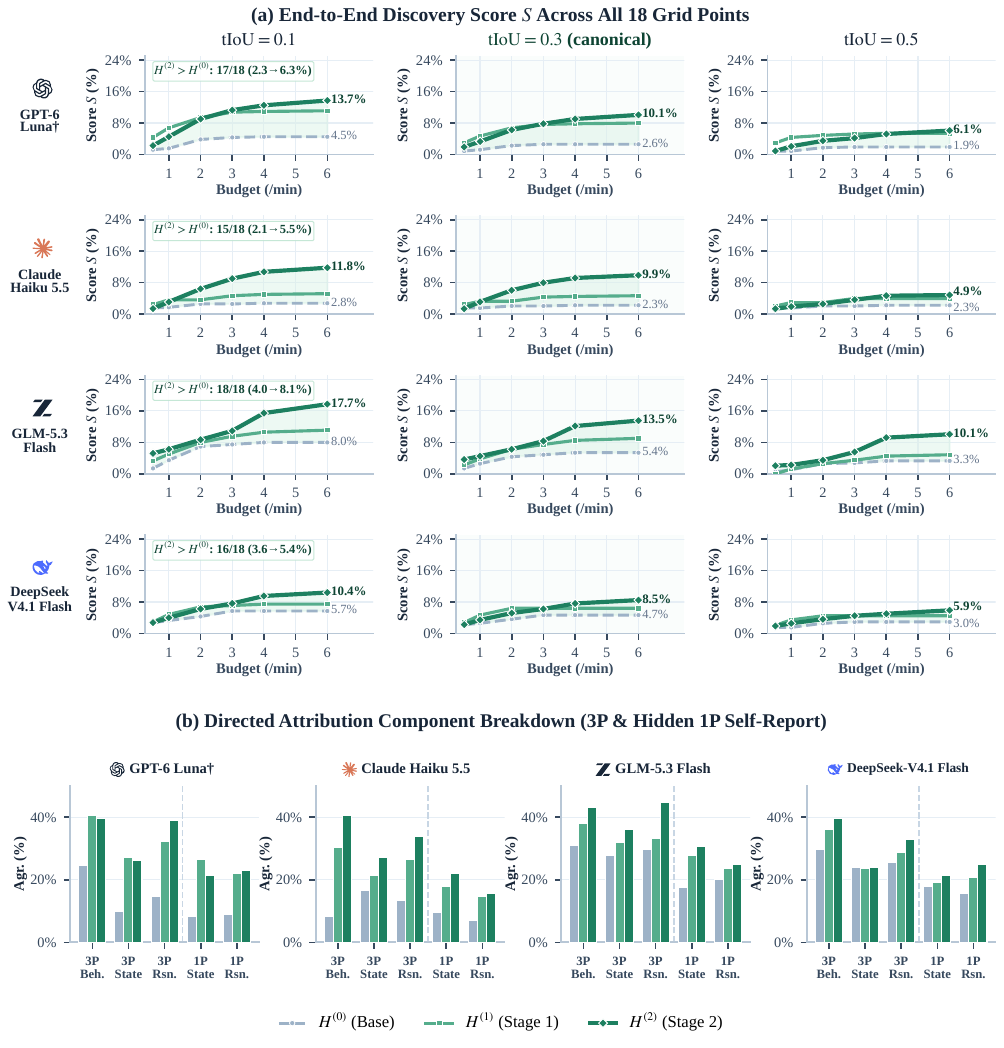}
  \caption{Full 18-grid discovery score $S$ and attribution breakdown across $H^{(0)}, H^{(1)}, H^{(2)}$ (103 test dialogues, 192 shifts). \textbf{(a)}~Discovery $S$ beats $H^{(0)}$ on 66/72 cells ($H^{(2)}$) and 70/72 ($H^{(1)}$). \textbf{(b)}~Component 3P ($A_{\mathrm{beh}}, A_{\mathrm{st}}, A_{\mathrm{rsn}}$) and hidden 1P ($A_{\mathrm{self}}$) scores.}
  \label{fig:app_evolve_S}
\end{figure}

\paragraph{Threshold Invariance, Density/Edge Controls, and Stage~2 Trade-Offs.}
Across $\mathrm{tIoU}=0.1$ to $0.5$ (\cref{fig:app_evolve_F,fig:app_evolve_S}), $H^{(2)}$ beats $H^{(0)}$ on 68/72 recall cells and 66/72 score cells; at strict $\mathrm{tIoU}=0.5$, $F_6$ rises $1.6\times$--$3.4\times$ ($24\%$ Luna, $15\%$ Haiku, $27\%$ GLM, $16\%$ DeepSeek), while $H^{(1)}$ lifts $S$ on 70/72 cells including tight $\rho \le 2$ densities.
Directed attribution rises on behavior, reason, and hidden 1P across all four models, and on internal state in three of four (flat at $24.0\%$ on DeepSeek).
Because $H^{(2)}$ increases output density from $2.03$--$3.28$ ($H^{(0)}$) to $3.97$--$5.45$ shifts/min and drops end-of-clip walk-offs, \cref{tab:controls_4_3} tests both confounds.
Against $1{,}000$ Monte Carlo equal-density random trials matching per-dialogue span counts and lengths (Panel~A), $H^{(2)}$ exceeds chance by $1.9\times$--$2.3\times$ on $F_6$ ($+11.4$ to $+21.4$\,pp above random vs.\ $+3.6$ to $+8.5$\,pp under $H^{(0)}$), exceeds non-overlapping equal-density random ($13.9\%$--$20.1\%$) and the full-quota $\rho=6$ random ceiling ($22.8\% \pm 2.9\%$) on all four families, and raises $\mathrm{Prec}@2$ and $\mathrm{Prec}@6$ everywhere.
In the final 8\,s edge zone (Panel~B), human shifts occur near uniform density ($8/192 = 4.2\%$ vs.\ $5.1\%$ over mean $175.0$\,s), whereas $H^{(0)}$ places $11.8\%$--$18.2\%$ of predictions there at a $0.7\%$ hit rate ($3/446$); restricting to the 184 interior shifts preserves the full $1.8\times$--$3.4\times$ lift.
Panel~B also exposes Stage~2's Pareto profile: Haiku improves across recall, matched accuracy, $\overline{S}_{\mathrm{grid}}$, and $A_{\mathrm{self}}$, and GLM rises on recall, $\overline{S}_{\mathrm{grid}}$, and $A_{\mathrm{self}}$ at flat matched accuracy ($36.1\%\!\to\!35.6\%$), whereas host Luna trades matched accuracy ($S_6/F_6$: $46.5\%\!\to\!26.5\%$) for $+20.8$\,pp higher $F_6$ ($\overline{S}_{\mathrm{grid}}$ $-0.3$\,pp, $A_{\mathrm{self}}$ $-2.1$\,pp) and DeepSeek trades $F_2$ ($18.2\%\!\to\!13.5\%$) for higher $F_6, S_6$, and attribution accuracy.

\begin{table}[t!]
  \caption{Clustered paired bootstrap 95\% CIs ($B=10{,}000$, $N=103$ dialogues, 192 shifts) across Stage~1, Stage~2, and overall evolution ($H^{(0)}\!\to\!H^{(2)}$). \textbf{Bold} marks intervals excluding zero ($p<0.05$). Overall ($H^{(0)}\!\to\!H^{(2)}$), $26/28$ cells exclude zero (all four models on $\overline{F}_{\mathrm{grid}}, F_6, S_6$, attribution $S$, and 1P $A_{\mathrm{self}}$); only DeepSeek's $F_2$ and $\overline{S}_{\mathrm{grid}}$ cross zero; unrounded deltas ($\pm 0.1$ rounding).}
  \label{tab:evolution_ci}
  \centering
  \scriptsize
  \tblflush
  \renewcommand{\arraystretch}{1.08}
  \setlength{\tabcolsep}{3.6pt}
  \newcommand{\cib}[2]{\makecell[r]{\textbf{#1}\\[-1.2pt]{\fontsize{5.6pt}{6.4pt}\selectfont\textbf{#2}}}}
  \newcommand{\cin}[2]{\makecell[r]{#1\\[-1.2pt]{\fontsize{5.6pt}{6.4pt}\selectfont\textcolor{black!68}{#2}}}}
  \begin{tabularx}{\textwidth}{@{}Yc*{7}{r}@{}}
    \toprule
    \tblhdr{Model} & \tblhdr{Contrast} & \tblsub{$\Delta\overline{F}_{\mathrm{grid}}$} & \tblsub{$\Delta\overline{S}_{\mathrm{grid}}$} & \tblsub{$\Delta F_{2}$} & \tblsub{$\Delta F_{6}$} & \tblsub{$\Delta S_{6}$} & \tblsub{$\Delta S$ (Attr.)} & \tblsub{$\Delta A_{\mathrm{self}}$ (1P)} \\
    \midrule
    \cellcolor{white} & $H^{(0)}\!\to\!H^{(1)}$ & \cib{+4.2}{[+0.3,+8.0]} & \cib{+4.3}{[+2.6,+6.2]} & \cib{+6.8}{[+1.1,+12.7]} & \cin{+5.7}{[+0.0,+11.5]} & \cib{+5.4}{[+3.0,+8.0]} & \cib{+18.8}{[+14.4,+23.2]} & \cib{+15.7}{[+10.3,+21.6]} \\
    \hlstageone
    \cellcolor{white}\mlogo{openai}GPT-6 Luna$^{\dagger}$ & $H^{(1)}\!\to\!H^{(2)}$ & \cib{+8.5}{[+3.4,+13.6]} & \cin{-0.3}{[-3.0,+2.1]} & \cib{+7.8}{[+0.5,+14.8]} & \cib{+20.8}{[+12.9,+28.9]} & \cin{+2.1}{[-1.6,+5.7]} & \cin{+1.6}{[-2.3,+5.5]} & \cin{-2.1}{[-6.5,+2.1]} \\
    \hlstagetwo
    \cellcolor{white} & $H^{(0)}\!\to\!H^{(2)}$ & \cib{+12.6}{[+7.2,+18.2]} & \cib{+4.0}{[+1.9,+6.1]} & \cib{+14.6}{[+7.6,+21.4]} & \cib{+26.6}{[+18.2,+35.3]} & \cib{+7.5}{[+4.1,+11.0]} & \cib{+20.3}{[+15.3,+25.5]} & \cib{+13.7}{[+8.9,+18.7]} \\
    \tmid
    \cellcolor{white} & $H^{(0)}\!\to\!H^{(1)}$ & \cin{+0.4}{[-3.3,+4.4]} & \cin{+1.6}{[-0.2,+3.9]} & \cin{-1.6}{[-5.7,+3.0]} & \cin{+1.0}{[-4.2,+6.7]} & \cib{+2.4}{[+0.2,+5.2]} & \cib{+15.6}{[+11.9,+19.5]} & \cib{+7.9}{[+3.3,+12.3]} \\
    \hlstageone
    \cellcolor{white}\mlogo{claude}Claude Haiku 5.5 & $H^{(1)}\!\to\!H^{(2)}$ & \cib{+5.8}{[+2.5,+8.9]} & \cin{+1.8}{[-0.6,+3.8]} & \cib{+7.3}{[+2.6,+11.9]} & \cib{+13.5}{[+8.0,+19.2]} & \cib{+5.2}{[+1.7,+8.6]} & \cib{+7.8}{[+3.6,+12.1]} & \cin{+2.6}{[-1.3,+6.9]} \\
    \hlstagetwo
    \cellcolor{white} & $H^{(0)}\!\to\!H^{(2)}$ & \cib{+6.2}{[+2.9,+9.6]} & \cib{+3.4}{[+1.8,+5.2]} & \cib{+5.7}{[+1.0,+10.6]} & \cib{+14.6}{[+8.5,+21.0]} & \cib{+7.6}{[+4.7,+10.8]} & \cib{+23.4}{[+18.9,+28.2]} & \cib{+10.5}{[+5.7,+15.4]} \\
    \tmid
    \cellcolor{white} & $H^{(0)}\!\to\!H^{(1)}$ & \cin{+1.7}{[-2.1,+5.5]} & \cin{+1.6}{[-0.5,+3.6]} & \cin{+3.1}{[-2.5,+8.7]} & \cin{+5.2}{[-1.5,+12.0]} & \cib{+3.6}{[+0.4,+7.0]} & \cib{+5.6}{[+1.3,+9.9]} & \cib{+6.6}{[+3.1,+10.1]} \\
    \hlstageone
    \cellcolor{white}\mlogo{zai}GLM-5.3 Flash & $H^{(1)}\!\to\!H^{(2)}$ & \cib{+6.8}{[+2.0,+11.7]} & \cib{+2.4}{[+0.2,+4.7]} & \cin{+3.6}{[-2.8,+10.1]} & \cib{+13.0}{[+5.0,+21.0]} & \cib{+4.5}{[+0.4,+8.8]} & \cib{+6.9}{[+3.4,+10.6]} & \cin{+2.3}{[-2.1,+7.0]} \\
    \hlstagetwo
    \cellcolor{white} & $H^{(0)}\!\to\!H^{(2)}$ & \cib{+8.6}{[+4.7,+12.2]} & \cib{+4.0}{[+1.4,+6.7]} & \cib{+6.8}{[+1.1,+12.1]} & \cib{+18.2}{[+11.3,+25.0]} & \cib{+8.2}{[+3.9,+12.6]} & \cib{+12.5}{[+8.0,+17.2]} & \cib{+9.0}{[+4.9,+13.3]} \\
    \tmid
    \cellcolor{white} & $H^{(0)}\!\to\!H^{(1)}$ & \cib{+6.2}{[+2.5,+10.1]} & \cin{+1.6}{[-0.5,+3.9]} & \cib{+7.3}{[+2.2,+12.7]} & \cib{+7.8}{[+2.1,+13.9]} & \cin{+1.7}{[-0.9,+4.6]} & \cin{+3.0}{[-0.9,+6.8]} & \cin{+3.4}{[-0.5,+7.5]} \\
    \hlstageone
    \cellcolor{white}\mlogo{deepseek}DeepSeek-V4.1 Flash & $H^{(1)}\!\to\!H^{(2)}$ & \cin{-1.7}{[-6.1,+2.4]} & \cin{+0.2}{[-2.0,+2.4]} & \cin{-4.7}{[-10.6,+1.0]} & \cin{+3.1}{[-3.7,+9.7]} & \cin{+2.1}{[-1.0,+5.3]} & \cin{+2.8}{[-1.3,+6.9]} & \cin{+3.1}{[-1.9,+8.5]} \\
    \hlstagetwo
    \cellcolor{white} & $H^{(0)}\!\to\!H^{(2)}$ & \cib{+4.5}{[+0.3,+8.8]} & \cin{+1.8}{[-0.7,+4.5]} & \cin{+2.6}{[-3.4,+8.6]} & \cib{+10.9}{[+4.0,+17.9]} & \cib{+3.8}{[+0.3,+7.5]} & \cib{+5.7}{[+2.0,+9.4]} & \cib{+6.5}{[+2.5,+10.7]} \\
    \bottomrule
  \end{tabularx}
\end{table}

\begin{table}[t!]
  \caption{Stratified test stability ($H^{(0)}\!\to\!H^{(2)}$; 103 dialogues, 192 shifts). \textbf{Panel~A:} Dialogue duration ($<3$\,min: 62 dialogues, 92 shifts; $\ge 3$\,min: 41 dialogues, 100 shifts). \textbf{Panel~B:} Speaker role on attribution by window speech overlap: \emph{Listener/Silent} ($n=49$, $25.5\%$: 43 partner-speaking, 6 pauses), \emph{Turn Handoff} ($n=44$, $22.9\%$), and \emph{Speaker Solo} ($n=99$, $51.6\%$). \textbf{Panel~C:} Hidden 1P $A_{\mathrm{self}}$ split by human 3P--1P agreement ($\ge 1/2$, $n=49$) vs.\ complete disagreement ($0/2$, $n=143$; $\alpha=0.633$, $15.1\%$ overlap), with conditional and unconditional $\Delta$ [95\% clustered CIs, $B=10{,}000$; \textbf{bold} excludes zero].}
  \label{tab:duration_strat}
  \centering
  \scriptsize
  \tblflush
  \renewcommand{\arraystretch}{1.04}
  \setlength{\tabcolsep}{3.0pt}
  \begin{tabularx}{\textwidth}{@{}Y*{4}{w{r}{5.0em}}@{\hspace{8pt}}*{4}{w{r}{5.0em}}}
    \toprule
    \multicolumn{9}{@{}l@{}}{\scopetag{slBlueInk}{Panel A: Dialogue-Length Stratification ($<3$\,min vs.\ $\ge 3$\,min)}} \\
    \midrule
    & \multicolumn{4}{c}{\tblhdr{Short Test Dialogues ($<3$\,min; 62 dial., 92 shifts)}} & \multicolumn{4}{c}{\tblhdr{Long Test Dialogues ($\ge 3$\,min; 41 dial., 100 shifts)}} \\
    \cmidrule(lr){2-5} \cmidrule(l){6-9}
    \tblhdr{Model} & \tblsub{Attr.\ $S$} & \tblsub{1P $A_{\mathrm{self}}$} & \tblsub{Disc.\ $F_6$} & \tblsub{Disc.\ $S_6$} & \tblsub{Attr.\ $S$} & \tblsub{1P $A_{\mathrm{self}}$} & \tblsub{Disc.\ $F_6$} & \tblsub{Disc.\ $S_6$} \\
    \midrule
    \mlogo{openai}GPT-6 Luna$^{\dagger}$ & 15.9$\to$\textbf{32.6} & 8.8$\to$\textbf{19.6} & 17.4$\to$\textbf{40.2} & 4.3$\to$\textbf{10.1} & 13.3$\to$\textbf{37.0} & 8.2$\to$\textbf{24.5} & 6.0$\to$\textbf{36.0} & 1.0$\to$\textbf{10.0} \\
    \mlogo{claude}Claude Haiku 5.5 & 10.9$\to$\textbf{30.8} & 6.6$\to$\textbf{14.7} & 15.2$\to$\textbf{34.8} & 3.6$\to$\textbf{13.0} & 10.0$\to$\textbf{36.7} & 9.9$\to$\textbf{22.5} & 9.0$\to$\textbf{19.0} & 1.0$\to$\textbf{7.0} \\
    \mlogo{zai}GLM-5.3 Flash & 29.0$\to$\textbf{42.4} & 16.1$\to$\textbf{27.2} & 27.2$\to$\textbf{41.3} & 6.9$\to$\textbf{15.9} & 28.7$\to$\textbf{40.3} & 21.4$\to$\textbf{28.5} & 13.0$\to$\textbf{35.0} & 4.0$\to$\textbf{11.3} \\
    \mlogo{deepseek}DeepSeek-V4.1 Flash & 29.0$\to$\textbf{31.9} & 10.9$\to$\textbf{19.6} & 18.5$\to$\textbf{32.6} & 6.5$\to$\textbf{9.8} & 24.0$\to$\textbf{32.3} & 22.0$\to$\textbf{26.5} & 9.0$\to$\textbf{17.0} & 3.0$\to$\textbf{7.3} \\
    \bottomrule
  \end{tabularx}

  \vspace{2pt}
  \setlength{\tabcolsep}{4.5pt}
  \begin{tabularx}{\textwidth}{@{}Yrrrrrr@{}}
    \toprule
    \multicolumn{7}{@{}l@{}}{\scopetag{slJadeInk}{Panel B: Interactional-Role Stratification on Task~2 Attribution (192 Test Shifts)}} \\
    \midrule
    & \multicolumn{2}{c}{\tblhdr{Listener / Silent ($n=49$)}} & \multicolumn{2}{c}{\tblhdr{Turn Handoff ($n=44$)}} & \multicolumn{2}{c}{\tblhdr{Speaker Solo ($n=99$)}} \\
    \cmidrule(lr){2-3} \cmidrule(lr){4-5} \cmidrule(l){6-7}
    \tblhdr{Model} & \tblsub{Attr.\ $S$} & \tblsub{$A_{\mathrm{rsn}}$} & \tblsub{Attr.\ $S$} & \tblsub{$A_{\mathrm{rsn}}$} & \tblsub{Attr.\ $S$} & \tblsub{$A_{\mathrm{rsn}}$} \\
    \midrule
    \mlogo{openai}GPT-6 Luna$^{\dagger}$ & 10.2$\to$\textbf{31.3} & 7.7$\to$\textbf{38.8} & 13.6$\to$\textbf{41.7} & 12.5$\to$\textbf{36.4} & 17.2$\to$\textbf{33.7} & 18.5$\to$\textbf{40.4} \\
    \mlogo{claude}Claude Haiku 5.5 & 10.9$\to$\textbf{32.0} & 15.0$\to$\textbf{34.7} & 15.9$\to$\textbf{37.1} & 12.2$\to$\textbf{36.4} & 7.7$\to$\textbf{33.3} & 13.2$\to$\textbf{32.3} \\
    \mlogo{zai}GLM-5.3 Flash & 21.8$\to$\textbf{36.7} & 23.9$\to$\textbf{42.9} & 35.6$\to$\textbf{45.5} & 29.5$\to$\textbf{47.7} & 29.3$\to$\textbf{41.8} & 32.7$\to$\textbf{44.4} \\
    \mlogo{deepseek}DeepSeek-V4.1 Flash & 23.1$\to$\textbf{27.9} & 20.4$\to$\textbf{32.7} & 32.6$\to$\textbf{37.9} & 27.3$\to$\textbf{34.1} & 25.3$\to$\textbf{31.6} & 27.3$\to$\textbf{32.3} \\
    \bottomrule
  \end{tabularx}

  \vspace{2pt}
  \setlength{\tabcolsep}{3.0pt}
  \begin{tabularx}{\textwidth}{@{}Yrr@{\hspace{8pt}}rr@{\hspace{8pt}}r@{}}
    \toprule
    \multicolumn{6}{@{}l@{}}{\scopetag{slCoralInk}{Panel C: Observer-Participant Perspective Stratification on Hidden 1P $A_{\mathrm{self}}$ (192 Test Shifts)}} \\
    \midrule
    & \multicolumn{2}{c}{\tblhdr{3P--1P Agree ($\ge 1/2$; $n=49$)}} & \multicolumn{2}{c}{\tblhdr{3P--1P Complete Disagree ($0/2$; $n=143$)}} & \tblhdr{Uncond.\ Disagree} \\
    \cmidrule(lr){2-3} \cmidrule(lr){4-5} \cmidrule(l){6-6}
    \tblhdr{Model} & \tblsub{$H^{(0)}\!\to\!H^{(1)}\!\to\!H^{(2)}$} & \tblsub{$\Delta$ [95\% CI]} & \tblsub{$H^{(0)}\!\to\!H^{(1)}\!\to\!H^{(2)}$} & \tblsub{$\Delta$ [95\% CI]} & \tblsub{$\Delta$ [95\% CI]} \\
    \midrule
    \mlogo{openai}GPT-6 Luna$^{\dagger}$ & 13.8$\to$30.6$\to$\textbf{31.6} & \textbf{+17.9}\,[+6.0,\,+29.7] & 6.9$\to$\textbf{22.0}$\to$18.9 & \textbf{+12.0}\,[+6.8,\,+17.8] & \textbf{+12.6}\,[+7.2,\,+18.5] \\
    \mlogo{claude}Claude Haiku 5.5 & 12.2$\to$23.5$\to$\textbf{28.6} & \textbf{+16.4}\,[+8.5,\,+24.0] & 6.9$\to$13.6$\to$\textbf{15.4} & \textbf{+8.5}\,[+3.1,\,+14.3] & \textbf{+9.8}\,[+4.7,\,+15.2] \\
    \mlogo{zai}GLM-5.3 Flash & 31.5$\to$\textbf{40.8}$\to$37.8 & +6.2\,[-4.7,\,+16.3] & 14.8$\to$20.3$\to$\textbf{24.5} & \textbf{+9.7}\,[+5.5,\,+14.1] & \textbf{+9.8}\,[+5.7,\,+14.1] \\
    \mlogo{deepseek}DeepSeek-V4.1 Flash & 26.5$\to$32.7$\to$\textbf{35.7} & +9.2\,[+0.0,\,+18.3] & 13.3$\to$15.7$\to$\textbf{18.9} & \textbf{+5.6}\,[+1.1,\,+10.3] & \textbf{+5.6}\,[+1.1,\,+10.3] \\
    \bottomrule
  \end{tabularx}
\end{table}

\begin{table}[t!]
  \caption{Discovery density controls, interior-only recall, and Stage~2 trade-offs on 103 test dialogues (192 shifts). \textbf{Top:} Recall ($F_6, \overline{F}_{\mathrm{grid}}$) vs.\ $1{,}000$ equal-density Monte Carlo random trials ($F_6^{\mathrm{no\text{-}ov}}$ non-overlapping), lift over chance ($\Delta F_6$, ratio), and precision ($\mathrm{Prec}@2, \mathrm{Prec}@6$ at $\mathrm{tIoU}=0.3$); full-quota $\rho=6$ random ceiling (4.0\,s spans) reaches $F_6=22.8\%\pm 2.9\%$ ($\overline{F}_{\mathrm{grid}}=11.3\%$). \textbf{Bottom:} Final-8\,s edge predictions ($8/192=4.2\%$ references vs.\ $5.1\%$ uniform), interior $F_6$ (184 shifts), and Stage~2 ($H^{(1)}\!\to\!H^{(2)}$) matched accuracy ($S_6/F_6$) and score shifts.}
  \label{tab:controls_4_3}
  \centering
  \scriptsize
  \tblflush
  \renewcommand{\arraystretch}{1.12}
  \setlength{\tabcolsep}{4.2pt}
  \begin{tabularx}{\textwidth}{@{}Ycrrrrrrrr@{}}
    \toprule
    \multicolumn{10}{@{}l@{}}{\scopetag{slBlueInk}{Panel A: Equal-Density Random-Span Baseline ($1{,}000$ Monte Carlo Trials) and Per-Prediction Hit Precision}} \\
    \midrule
    \tblhdr{Model} & \tblhdr{Harn.} & \tblsub{Cand/m} & \tblsub{$F_6$} & \tblsub{$F_6^{\mathrm{rand}}$} & \tblsub{$F_6^{\mathrm{no\text{-}ov}}$} & \tblsub{Excess $F_6$} & \tblsub{$\overline{F}_{\mathrm{grid}}$ / Rand} & \tblsub{Prec@2} & \tblsub{Prec@6} \\
    \midrule
    & $H^{(0)}$ & 2.17 & 11.5 & 7.8 & 8.2 & $+3.6$ ($1.5\times$) & 9.6 / 6.5 & 2.9 & 3.4 \\
    \hlstageone
    \cellcolor{white} & $H^{(1)}$ & 2.31 & 17.2 & 8.2 & 8.7 & $+9.0$ ($2.1\times$) & 13.8 / 6.7 & 5.1 & 4.8 \\
    \hlstagetwo
    \cellcolor{white}\multirow{-3}{*}{\mlogo{openai}GPT-6 Luna$^{\dagger}$} & $H^{(2)}$ & 4.84 & \textbf{38.0} & 16.7 & 18.1 & \textbf{+21.4} ($2.3\times$) & \textbf{22.3} / 9.7 & \textbf{6.5} & \textbf{5.0} \\
    \tmid
    & $H^{(0)}$ & 2.03 & 12.0 & 6.2 & 6.4 & $+5.8$ ($1.9\times$) & 9.1 / 5.2 & 3.6 & 3.8 \\
    \hlstageone
    \cellcolor{white} & $H^{(1)}$ & 2.83 & 13.0 & 9.3 & 9.8 & $+3.7$ ($1.4\times$) & 9.5 / 7.1 & 2.5 & 3.0 \\
    \hlstagetwo
    \cellcolor{white}\multirow{-3}{*}{\mlogo{claude}Claude Haiku 5.5} & $H^{(2)}$ & 4.40 & \textbf{26.6} & 14.0 & 14.9 & \textbf{+12.6} ($1.9\times$) & \textbf{15.3} / 8.7 & \textbf{4.5} & \textbf{3.9} \\
    \tmid
    & $H^{(0)}$ & 3.28 & 19.8 & 11.3 & 11.9 & $+8.5$ ($1.8\times$) & 14.0 / 8.4 & 3.8 & 3.9 \\
    \hlstageone
    \cellcolor{white} & $H^{(1)}$ & 3.70 & 25.0 & 13.9 & 15.0 & $+11.1$ ($1.8\times$) & 15.8 / 9.5 & 4.7 & 4.3 \\
    \hlstagetwo
    \cellcolor{white}\multirow{-3}{*}{\mlogo{zai}GLM-5.3 Flash} & $H^{(2)}$ & 5.45 & \textbf{38.0} & 18.2 & 20.1 & \textbf{+19.8} ($2.1\times$) & \textbf{22.6} / 9.9 & \textbf{5.7} & \textbf{4.5} \\
    \tmid
    & $H^{(0)}$ & 2.35 & 13.5 & 7.7 & 7.9 & $+5.8$ ($1.8\times$) & 10.3 / 6.4 & 3.7 & 3.7 \\
    \hlstageone
    \cellcolor{white} & $H^{(1)}$ & 2.79 & 21.4 & 9.2 & 9.7 & \textbf{+12.1} ($2.3\times$) & \textbf{16.5} / 7.1 & \textbf{5.7} & \textbf{4.9} \\
    \hlstagetwo
    \cellcolor{white}\multirow{-3}{*}{\mlogo{deepseek}DeepSeek-V4.1 Flash} & $H^{(2)}$ & 3.97 & \textbf{24.5} & 13.1 & 13.9 & $+11.4$ ($1.9\times$) & 14.8 / 8.5 & 4.0 & 4.0 \\
    \bottomrule
  \end{tabularx}

  \vspace{5pt}
  \setlength{\tabcolsep}{4.8pt}
  \begin{tabularx}{\textwidth}{@{}Yrrrrrr@{}}
    \toprule
    \multicolumn{7}{@{}l@{}}{\scopetag{slCoralInk}{Panel B: Session-Interior Localization (184 Non-Edge Shifts) and Stage~2 Pareto ($H^{(1)} \to H^{(2)}$)}} \\
    \midrule
    \tblhdr{Model} & \tblsub{$H^{(0)}$ Edge (Hit)} & \tblsub{$H^{(2)}$ Edge (Hit)} & \tblsub{Int.\ $F_6$ (184)} & \tblsub{$S_6/F_6$ ($H^1\!\to\!H^2$)} & \tblsub{$\Delta\overline{S}_{\mathrm{grid}}$} & \tblsub{$\Delta A_{\mathrm{self}}$} \\
    \midrule
    \mlogo{openai}GPT-6 Luna$^{\dagger}$ & 18.2\% (1/119) & 0.9\% (1/13) & 11.4 $\to$ \textbf{39.1} & 46.5 $\to$ 26.5 & $-0.3$ & $-2.1$ \\
    \mlogo{claude}Claude Haiku 5.5 & 11.8\% (0/72) & 1.4\% (0/18) & 12.5 $\to$ \textbf{27.2} & 36.0 $\to$ 37.3 & $+1.8$ & $+2.6$ \\
    \mlogo{zai}GLM-5.3 Flash & 15.8\% (1/156) & 1.9\% (0/32) & 20.1 $\to$ \textbf{39.7} & 36.1 $\to$ 35.6 & $+2.4$ & $+2.3$ \\
    \mlogo{deepseek}DeepSeek-V4.1 Flash & 14.0\% (1/99) & 1.9\% (1/22) & 13.6 $\to$ \textbf{23.9} & 30.1 $\to$ 34.8 & $+0.2$ & $+3.1$ \\
    \bottomrule
  \end{tabularx}
\end{table}

\begin{figure}[t!]
  \centering
  \includegraphics[width=0.86\textwidth]{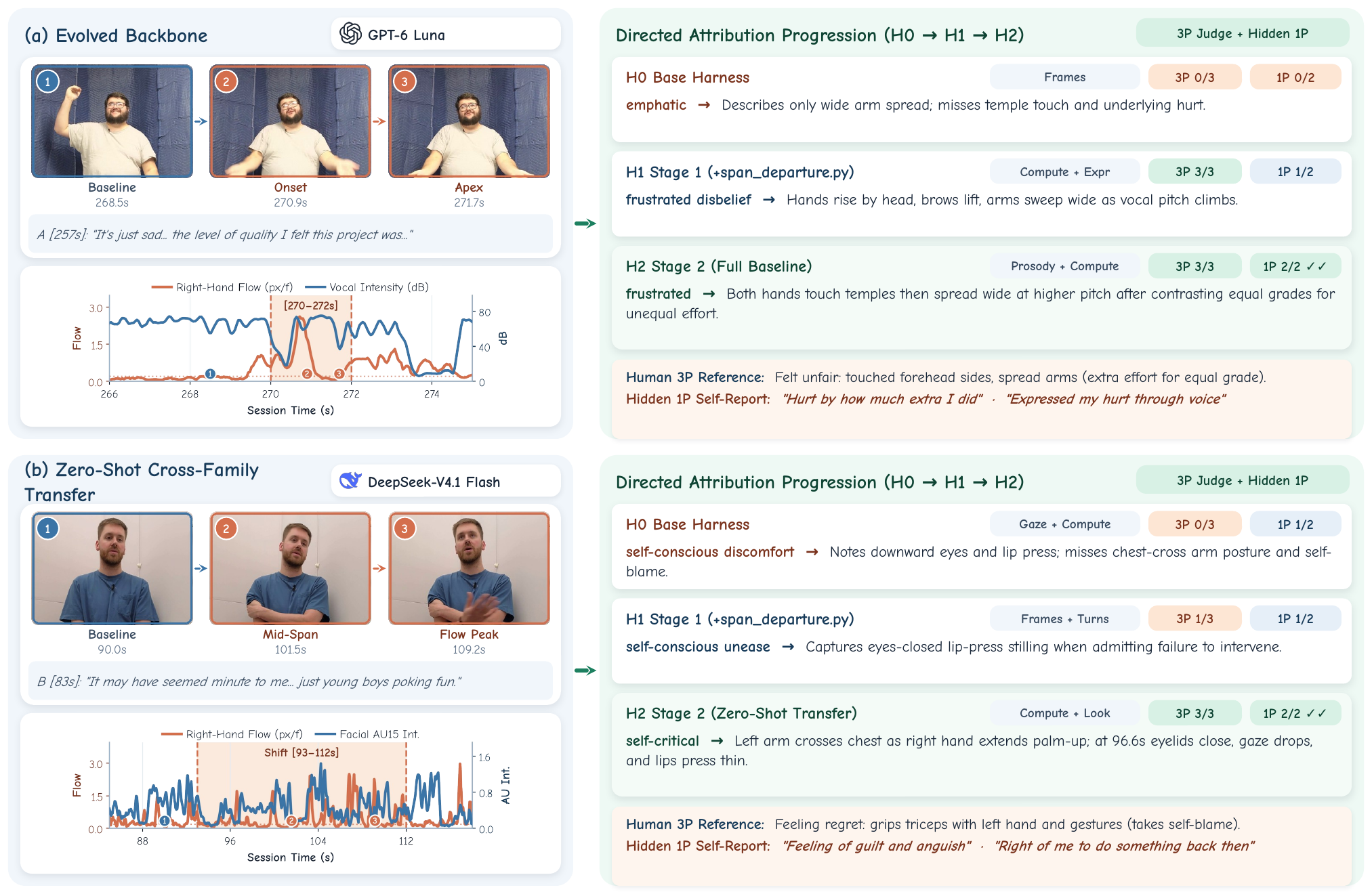}
  \caption{Directed attribution evolution ($H^{(0)}\!\to\!H^{(1)}\!\to\!H^{(2)}$) on two held-out dialogues. \textbf{(a)}~Host GPT-6 Luna (\texttt{V03\_S0941\_I00000180}, 270--272\,s): $H^{(0)}$ (\emph{emphatic}, $0/3$ 3P, $0/2$ 1P) improves through $H^{(1)}$ ($3/3$ 3P, $1/2$ 1P) to $H^{(2)}$ (\emph{frustrated}, $3/3$ 3P, $2/2$ 1P). \textbf{(b)}~Held-out DeepSeek-V4.1 Flash (\texttt{V03\_S1253\_I00000314}, 93--112\,s): zero-shot transfer progresses $0/3 \to 1/3 \to 3/3$ 3P and $2/2$ hidden 1P.}
  \label{fig:app_cases_attr_evo}
\end{figure}

\begin{figure}[ht!]
  \centering
  \includegraphics[width=0.96\textwidth]{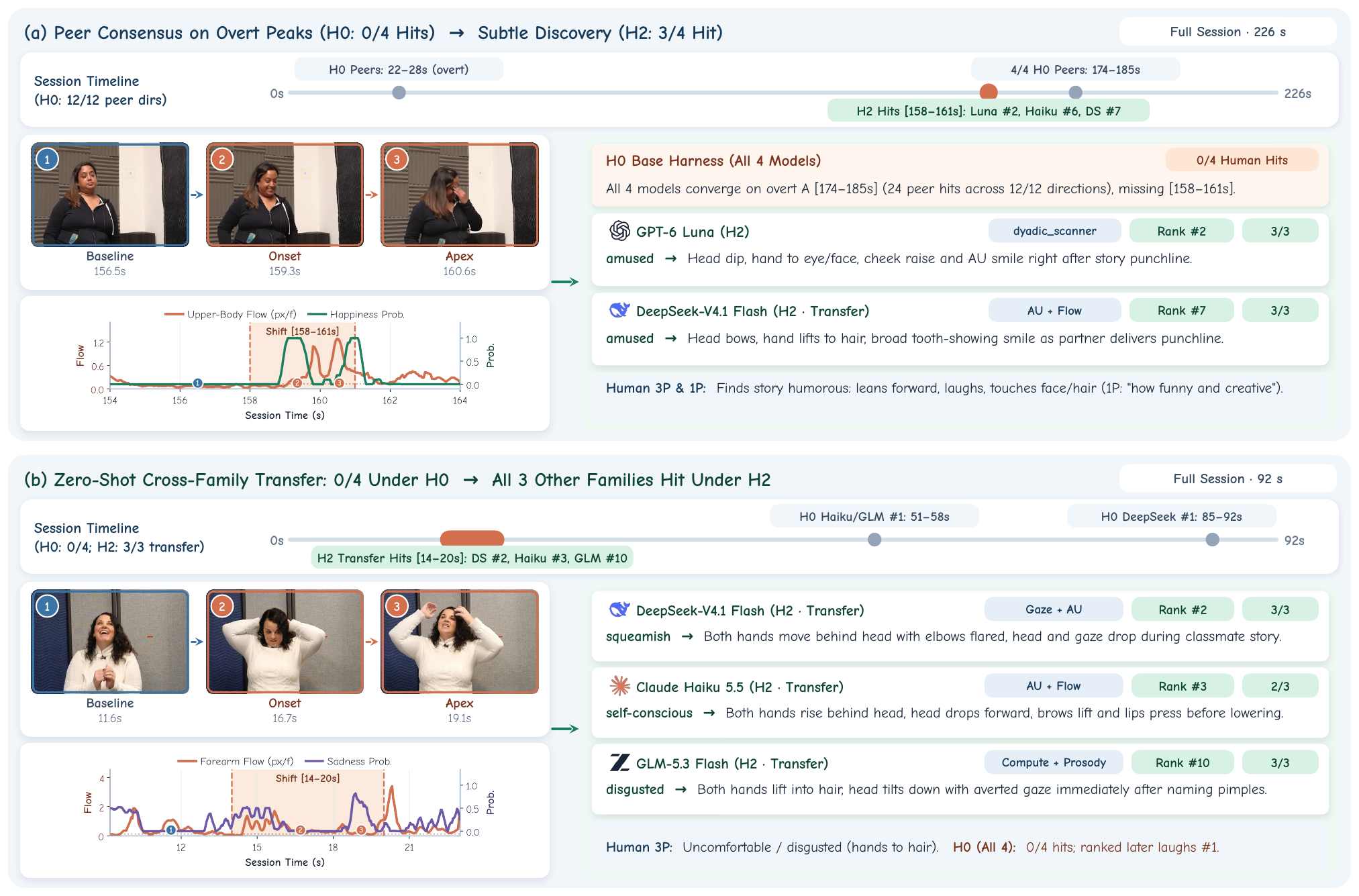}
  \caption{Full-session discovery timelines comparing $H^{(0)}$ peer consensus vs.\ $H^{(2)}$ transfer on two test dialogues. \textbf{(a)}~\texttt{V03\_S1209\_I00000070} (158--161\,s of 226\,s): all four $H^{(0)}$ models cluster on unannotated spans (174--185\,s, zero human hits), while $H^{(2)}$ hits via Luna (rank~2, $S=1.00$), Haiku (rank~6), and DeepSeek (rank~7, $S=1.00$). \textbf{(b)}~\texttt{V03\_S0212\_I00000482} (14--20\,s of 92\,s): $0/4$ hit under $H^{(0)}$, whereas all three other families hit under $H^{(2)}$ (DeepSeek~2, Haiku~3, GLM~10).}
  \label{fig:app_cases_disc_transfer}
\end{figure}

\paragraph{Qualitative Transfer Episodes.}
\Cref{fig:app_cases_attr_evo,fig:app_cases_disc_transfer} illustrate these dynamics on four held-out dialogues.
In \cref{fig:app_cases_attr_evo}a, \texttt{span\_departure.py} and anti-collapse rules replace Luna's generic $H^{(0)}$ label (\emph{emphatic}) with \emph{frustrated} from temple contact, bilateral spread, and rising vocal intensity, aligning with the participant's \emph{hurt} self-report under \texttt{SELF\_PROMPT}'s valence/unfairness criterion.
In \cref{fig:app_cases_attr_evo}b, the same frozen harnesses transfer zero-shot to DeepSeek on the longest tail episode in the test set (19\,s; test median $4.0$\,s, $95.8\% \le 10$\,s), grounding self-critical regret in chest-cross posture, gaze drop, eye closure, and pressed lips.
In \cref{fig:app_cases_disc_transfer}a, all four $H^{(0)}$ agents generate 24 peer hits around unannotated stretches (22--28\,s, 174--185\,s) with zero human hits before $H^{(2)}$ localizes the listener shift at 158--161\,s; in \cref{fig:app_cases_disc_transfer}b, $H^{(2)}$ catches an early hands-to-hair discomfort arc (14--20\,s) across all three other families simultaneously.

\subsection{Native Multimodal and One-Shot Harness Synthesis Controls}
\label{app:native_multimodal}

To test whether gains reflect \texttt{look}-only decoupling or could be matched without iterative trace feedback, we run three full 103-dialogue (192-shift) held-out controls under the same judges (\cref{tab:native_multimodal_controls,tab:oneshot_control}).

\paragraph{Single-Pass High-Resolution Native Audio-Video Reference.}
We run \mlogo{gemini}Gemini-3.6 Flash directly on uncropped dual-view MP4 video (720$\times$640 side-by-side panels with burned-in clock and mixed audio) plus word-timed transcripts at high effort (\texttt{thinkingLevel=high}) and high visual resolution (\texttt{MEDIA\_RESOLUTION\_HIGH}, $293.8$/$293.3$\,tok/s across 103 discovery and 192 attribution calls; 3P $\alpha=0.803$, 1P $\alpha=0.783$).
In \cref{tab:native_multimodal_controls} (Panels~A--B), native A/V outperforms all four unguided $H^{(0)}$ agents on $\overline{S}_{\mathrm{grid}}$, $S_6$, $\mathrm{Attr.}\,S$, and 1P $A_{\mathrm{self}}$ (clustered CIs exclude zero against Luna and Haiku everywhere, and DeepSeek on $S_6$ and $A_{\mathrm{self}}$), showing unguided tool agents do not beat end-to-end video models by default.
After evolution, frozen $H^{(2)}$ exceeds native A/V in point estimates on $F_6$, $S_6$, and $\mathrm{Attr.}\,S$ across all four models, with CIs excluding zero on GLM-5.3 Flash ($\overline{F}_{\mathrm{grid}}+7.8$\,pp$^*$, $F_6+18.2$\,pp$^*$, $S_6+5.4$\,pp$^*$, $\mathrm{Attr.}\,S+10.6$\,pp$^*$, $A_{\mathrm{beh}}+8.7$\,pp$^*$, $A_{\mathrm{st}}+6.7$\,pp$^*$, $A_{\mathrm{rsn}}+14.5$\,pp$^*$, 1P $+5.8$\,pp$^*$), GPT-6 Luna ($\overline{F}_{\mathrm{grid}}+7.5$\,pp$^*$, $F_6+18.2$\,pp$^*$, $A_{\mathrm{rsn}}+8.7$\,pp$^*$), and Claude Haiku 5.5 ($F_6+6.8$\,pp$^*$).
Boundary conditions remain: at tight density ($S_2$), native A/V ($7.1\%$) matches or edges $H^{(2)}$ ($5.2\%$--$6.2\%$) with lower latency and tokens, and non-GLM/Luna CIs outside $F_6$ mostly cross zero.

\begin{table}[ht!]
  \caption{Full 103-dialogue (192-shift) native multimodal controls under the same three-judge panel. \textbf{Panel~A:} Single-pass native audio-video reference (\mlogo{gemini}Gemini-3.6 Flash, \texttt{MEDIA\_RESOLUTION\_HIGH}, high effort, $\approx 293$\,tok/s; 3P $\alpha=0.803$, 1P $\alpha=0.783$) and within-model native-vision \mlogo{zai}GLM-5.3 Flash (direct image sheets; 0 \texttt{look} calls on $H^{(2)}$, 0 compactions; 3P $\alpha=0.721$/$0.737$, 1P $\alpha=0.789$/$0.738$) vs.\ \texttt{look}-only $H^{(0)}/H^{(2)}$. \textbf{Panel~B:} Clustered bootstrap 95\% CIs ($B=10{,}000$; \textbf{bold} excludes zero). \textbf{Panel~C:} Per-judge replication of GLM $H^{(2)}$ \texttt{look}-only $\to$ Native Vision declines. Attribution coverage $F$ is $100.0\%$ on all $H^{(2)}$ rows, $97.9\%$ on Native A/V and GLM $H^{(0)}$ \texttt{look}-only, and $99.5\%$ on GLM $H^{(0)}$ Native Vision; deltas use unrounded values.}
  \label{tab:native_multimodal_controls}
  \centering
  \scriptsize
  \tblflush
  \renewcommand{\arraystretch}{1.04}
  \setlength{\tabcolsep}{2.3pt}
  \begin{tabularx}{\textwidth}{@{}Y*{12}{r}@{}}
    \toprule
    \multicolumn{13}{@{}l@{}}{\scopetag{slBlueInk}{Panel A: Full Held-Out Test Comparison (103 Dialogues, 192 Shifts; Three-Judge Majority)}} \\
    \midrule
    \tblhdr{System} & \tblsub{$\overline{F}_{\mathrm{grid}}$} & \tblsub{$\overline{S}_{\mathrm{grid}}$} & \tblsub{$F_2$} & \tblsub{$S_2$} & \tblsub{$F_6$} & \tblsub{$S_6$} & \tblsub{Cand/m} & \tblsub{Attr.\ $S$} & \tblsub{$A_{\mathrm{beh}}$} & \tblsub{$A_{\mathrm{st}}$} & \tblsub{$A_{\mathrm{rsn}}$} & \tblsub{1P $A_{\mathrm{self}}$} \\
    \midrule
    \mlogo{gemini}Gemini-3.6 Flash (Native A/V, 1-Pass) & 14.8 & 5.9 & 16.1 & \textbf{7.1} & 19.8 & 8.2 & 3.08 & 30.7 & 34.6 & 29.3 & 30.3 & 22.1 \\
    \midrule
    \mlogo{zai}GLM-5.3 Flash $H^{(0)}$ (\texttt{look}-only) & 14.0 & 4.0 & 12.5 & 4.3 & 19.8 & 5.4 & 3.28 & 28.8 & 30.9 & 27.7 & 29.8 & 18.9 \\
    \mlogo{zai}GLM-5.3 Flash $H^{(0)}$ (Native Vision) & 14.2 & 4.5 & 14.6 & 5.0 & 20.8 & 6.4 & 3.19 & 33.0 & 40.8 & 26.7 & 31.9 & 18.3 \\
    \mlogo{zai}GLM-5.3 Flash $H^{(2)}$ (Native Vision) & 16.4 & 5.7 & 15.1 & 5.9 & 27.6 & 8.7 & 5.15 & 35.8 & \textbf{46.9} & 28.6 & 31.8 & 21.6 \\
    \mlogo{zai}GLM-5.3 Flash $H^{(2)}$ (\texttt{look}-only) & \textbf{22.6} & \textbf{8.1} & 19.3 & 6.2 & \textbf{38.0} & \textbf{13.5} & 5.45 & \textbf{41.3} & 43.2 & \textbf{35.9} & \textbf{44.8} & \textbf{27.9} \\
    \midrule
    \mlogo{openai}GPT-6 Luna$^{\dagger}$ $H^{(2)}$ (\texttt{look}-only) & 22.3 & 6.3 & \textbf{21.9} & 6.2 & \textbf{38.0} & 10.1 & 4.84 & 34.9 & 39.6 & 26.0 & 39.1 & 22.1 \\
    \mlogo{claude}Claude Haiku 5.5 $H^{(2)}$ (\texttt{look}-only) & 15.3 & 5.5 & 15.1 & 6.1 & 26.6 & 9.9 & 4.40 & 33.9 & 40.6 & 27.1 & 33.9 & 18.8 \\
    \mlogo{deepseek}DeepSeek-V4.1 Flash $H^{(2)}$ (\texttt{look}-only) & 14.8 & 5.4 & 13.5 & 5.2 & 24.5 & 8.5 & 3.97 & 32.1 & 39.6 & 24.0 & 32.8 & 23.2 \\
    \bottomrule
  \end{tabularx}

  \vspace{2pt}
  \setlength{\tabcolsep}{2.4pt}
  \begin{tabularx}{\textwidth}{@{}Y*{8}{r}@{}}
    \toprule
    \multicolumn{9}{@{}l@{}}{\scopetag{slJadeInk}{Panel B: Paired Dialogue-Clustered Bootstrap Contrasts ($\Delta$\,pp; \textbf{bold} = 95\% CI excludes 0, $B=10{,}000$)}} \\
    \midrule
    \tblhdr{Contrast} & \tblsub{$\Delta\overline{F}_{\mathrm{grid}}$} & \tblsub{$\Delta F_6$} & \tblsub{$\Delta S_6$} & \tblsub{$\Delta\mathrm{Attr.}\,S$} & \tblsub{$\Delta A_{\mathrm{beh}}$} & \tblsub{$\Delta A_{\mathrm{st}}$} & \tblsub{$\Delta A_{\mathrm{rsn}}$} & \tblsub{$\Delta A_{\mathrm{self}}$} \\
    \midrule
    \mlogo{zai}GLM-5.3 Flash $H^{(2)}$ (\texttt{look}-only) $-$ \mlogo{gemini}Gemini-3.6 Flash (Native A/V) & \textbf{+7.8} & \textbf{+18.2} & \textbf{+5.4} & \textbf{+10.6} & \textbf{+8.7} & \textbf{+6.7} & \textbf{+14.5} & \textbf{+5.8} \\
    \mlogo{openai}GPT-6 Luna$^{\dagger}$ $H^{(2)}$ (\texttt{look}-only) $-$ \mlogo{gemini}Gemini-3.6 Flash (Native A/V) & \textbf{+7.5} & \textbf{+18.2} & +1.9 & +4.2 & +5.0 & $-$3.2 & \textbf{+8.7} & +0.1 \\
    \mlogo{claude}Claude Haiku 5.5 $H^{(2)}$ (\texttt{look}-only) $-$ \mlogo{gemini}Gemini-3.6 Flash (Native A/V) & +0.6 & \textbf{+6.8} & +1.7 & +3.1 & +6.0 & $-$2.2 & +3.5 & $-$3.3 \\
    \mlogo{deepseek}DeepSeek-V4.1 Flash $H^{(2)}$ (\texttt{look}-only) $-$ \mlogo{gemini}Gemini-3.6 Flash (Native A/V) & +0.1 & +4.7 & +0.3 & +1.4 & +5.0 & $-$5.3 & +2.5 & +1.1 \\
    \midrule
    \mlogo{zai}GLM-5.3 Flash $H^{(0)}$ (Native Vision $-$ \texttt{look}-only) & +0.1 & +1.0 & +1.0 & \textbf{+4.2} & \textbf{+10.0} & $-$1.0 & +2.1 & $-$0.6 \\
    \mlogo{zai}GLM-5.3 Flash $H^{(2)}$ (Native Vision $-$ \texttt{look}-only) & \textbf{$-$6.2} & \textbf{$-$10.4} & \textbf{$-$4.9} & \textbf{$-$5.6} & +3.6 & \textbf{$-$7.3} & \textbf{$-$13.0} & \textbf{$-$6.2} \\
    \mlogo{zai}GLM-5.3 Flash Native Vision ($H^{(2)} - H^{(0)}$) & +2.2 & +6.8 & +2.3 & +2.8 & +6.0 & +1.9 & $-$0.2 & +3.3 \\
    \bottomrule
  \end{tabularx}

  \vspace{2pt}
  \setlength{\tabcolsep}{3.0pt}
  \begin{tabularx}{\textwidth}{@{}Y*{8}{r}@{}}
    \toprule
    \multicolumn{9}{@{}l@{}}{\scopetag{slCoralInk}{Panel C: Per-Judge Replication of the $H^{(2)}$ \texttt{look}-Only $\to$ Native-Vision Trade-Off on \mlogo{zai}GLM-5.3 Flash}} \\
    \midrule
    \tblhdr{Individual Judge} & \tblsub{$\overline{F}_{\mathrm{grid}}$} & \tblsub{$F_6$} & \tblsub{$S_6$} & \tblsub{Attr.\ $S$} & \tblsub{$A_{\mathrm{beh}}$} & \tblsub{$A_{\mathrm{st}}$} & \tblsub{$A_{\mathrm{rsn}}$} & \tblsub{1P $A_{\mathrm{self}}$} \\
    \midrule
    \mlogo{gemini}Gemini-4 Hydrogen & 22.6$\to$16.4 & 38.0$\to$27.6 & 14.2$\to$9.0 & 41.7$\to$36.5 & 41.1$\to$47.9 & 37.5$\to$29.7 & 46.4$\to$31.8 & 32.3$\to$19.0 \\
    \mlogo{claude}Claude Sonnet 5.5 & 22.6$\to$16.4 & 38.0$\to$27.6 & 15.6$\to$9.0 & 44.8$\to$37.3 & 52.6$\to$50.0 & 34.9$\to$30.2 & 46.9$\to$31.8 & 29.2$\to$23.4 \\
    \mlogo{openai}GPT-6.2 Sol & 22.6$\to$16.4 & 38.0$\to$27.6 & 11.3$\to$6.8 & 35.8$\to$32.1 & 34.4$\to$37.0 & 34.4$\to$27.6 & 38.5$\to$31.8 & 24.5$\to$24.0 \\
    \bottomrule
  \end{tabularx}
\end{table}

\paragraph{Within-Model Native-Vision Decoupling Ablation (\mlogo{zai}GLM-5.3 Flash).}
Lifting \texttt{look\_only} on vision-capable \mlogo{zai}GLM-5.3 Flash (no raw audio) across $H^{(0)}$ and frozen $H^{(2)}$ feeds extracted contact sheets directly into the reasoning context ($4.9$--$5.1$ sheets/attribution, $21.7$--$24.5$/discovery; 0 external \texttt{look} calls on $H^{(2)}$ and $H^{(0)}$ discovery, 4 on $H^{(0)}$ attribution; 0 compactions; 3P $\alpha=0.721$/$0.737$, 1P $\alpha=0.789$/$0.738$).
\Cref{tab:native_multimodal_controls} shows a consistent perception--reasoning trade-off.
Under $H^{(0)}$, direct images raise surface behavior phrasing ($A_{\mathrm{beh}}+10.0$\,pp$^*$, $30.9\%\!\to\!40.8\%$) and $\mathrm{Attr.}\,S$ ($+4.2$\,pp$^*$), leaving state, reason, 1P alignment, and discovery flat.
Under $H^{(2)}$, native vision lifts $A_{\mathrm{beh}}$ to $46.9\%$ ($+3.6$\,pp), yet lowers nearly every deeper metric ($A_{\mathrm{st}}-7.3$\,pp$^*$, $A_{\mathrm{rsn}}-13.0$\,pp$^*$, 1P $A_{\mathrm{self}}-6.2$\,pp$^*$, $\mathrm{Attr.}\,S-5.6$\,pp$^*$, $\overline{F}_{\mathrm{grid}}-6.2$\,pp$^*$, $F_6-10.4$\,pp$^*$, $S_6-4.9$\,pp$^*$), replicating across all three judges (Panel~C).
Evolution still trends upward under native vision ($F_6+6.8$\,pp, $A_{\mathrm{beh}}+6.0$\,pp, 1P $+3.3$\,pp), but gains shrink relative to decoupled \texttt{look}-only runs.
Within this vision-only GLM ablation, excluding raw image tokens from multi-turn reasoning aligns with stronger state/reason inference and long-horizon discovery, though future long-context multimodal models may narrow this gap.

\begin{table}[t!]
  \caption{One-shot synthesis ($H_{\mathrm{one}}$) vs.\ $H^{(0)}$ and $H^{(2)}$ on 103 test dialogues (192 shifts; 3P $\alpha=0.754$/$0.756$, 1P $\alpha=0.755$/$0.748$). $H_{\mathrm{one}}$ uses one offline \mlogo{gemini}Gemini-4 Neon pass over 42 iter dialogues with zero traces ($100\%$ adoption, 0 compactions across 590 runs). \textbf{Panel~A:} Scores on host \mlogo{openai}GPT-6 Luna$^{\dagger}$ and held-out \mlogo{zai}GLM-5.3 Flash. \textbf{Panel~B:} Clustered CIs ($H^{(2)}-H_{\mathrm{one}}$, \textbf{bold} excludes zero, $B=10{,}000$), replicated across all judges on $\mathrm{Attr.}\,S, A_{\mathrm{rsn}}, A_{\mathrm{self}}, S_6$. Attribution coverage $F$ is $97.9\%$ (Luna $H_{\mathrm{one}}$, GLM $H^{(0)}$), $89.1\%$ (Luna $H^{(0)}$), and $100.0\%$ elsewhere; deltas use unrounded values.}
  \label{tab:oneshot_control}
  \centering
  \scriptsize
  \tblflush
  \renewcommand{\arraystretch}{1.10}
  \setlength{\tabcolsep}{3.4pt}
  \begin{tabularx}{\textwidth}{@{}Y*{9}{r}@{}}
    \toprule
    \multicolumn{10}{@{}l@{}}{\scopetag{slBlueInk}{Panel A: Held-Out Test Comparison (103 Dialogues, 192 Shifts; Three-Judge Majority)}} \\
    \midrule
    \tblhdr{System} & \tblsub{$\overline{F}_{\mathrm{grid}}$} & \tblsub{$\overline{S}_{\mathrm{grid}}$} & \tblsub{$F_6$} & \tblsub{$S_6$} & \tblsub{Attr.\ $S$} & \tblsub{$A_{\mathrm{beh}}$} & \tblsub{$A_{\mathrm{st}}$} & \tblsub{$A_{\mathrm{rsn}}$} & \tblsub{1P $A_{\mathrm{self}}$} \\
    \midrule
    \mlogo{openai}GPT-6 Luna$^{\dagger}$ $H^{(0)}$ (Base) & 9.6 & 2.3 & 11.5 & 2.6 & 14.6 & 24.6 & 9.9 & 14.6 & 8.5 \\
    \mlogo{openai}GPT-6 Luna$^{\dagger}$ $H_{\mathrm{one}}$ (One-Shot) & 18.4 & \textbf{6.3} & 24.5 & 8.7 & 26.9 & \textbf{42.5} & 16.0 & 23.9 & 12.0 \\
    \hlstagetwo \mlogo{openai}GPT-6 Luna$^{\dagger}$ $H^{(2)}$ (Iterative) & \textbf{22.3} & \textbf{6.3} & \textbf{38.0} & \textbf{10.1} & \textbf{34.9} & 39.6 & \textbf{26.0} & \textbf{39.1} & \textbf{22.1} \\
    \tmid
    \mlogo{zai}GLM-5.3 Flash $H^{(0)}$ (Base) & 14.0 & 4.0 & 19.8 & 5.4 & 28.8 & 30.9 & 27.7 & 29.8 & 18.9 \\
    \mlogo{zai}GLM-5.3 Flash $H_{\mathrm{one}}$ (One-Shot) & \textbf{23.3} & 7.2 & 37.5 & 11.1 & 35.6 & 38.5 & 31.8 & 36.5 & 22.4 \\
    \hlstagetwo \mlogo{zai}GLM-5.3 Flash $H^{(2)}$ (Iterative, Transfer) & 22.6 & \textbf{8.1} & \textbf{38.0} & \textbf{13.5} & \textbf{41.3} & \textbf{43.2} & \textbf{35.9} & \textbf{44.8} & \textbf{27.9} \\
    \tmid
    2-Model Avg $H_{\mathrm{one}}$ (One-Shot) & 20.8 & 6.8 & 31.0 & 9.9 & 31.2 & 40.5 & 23.9 & 30.2 & 17.2 \\
    \hlstagetwo \textbf{2-Model Avg $H^{(2)}$ (Iterative)} & \textbf{22.4} & \textbf{7.2} & \textbf{38.0} & \textbf{11.8} & \textbf{38.1} & \textbf{41.4} & \textbf{31.0} & \textbf{41.9} & \textbf{25.0} \\
    \bottomrule
  \end{tabularx}

  \vspace{2pt}
  \begin{tabularx}{\textwidth}{@{}Y*{9}{r}@{}}
    \toprule
    \multicolumn{10}{@{}l@{}}{\scopetag{slJadeInk}{Panel B: Paired Dialogue-Clustered Bootstrap Contrasts ($H^{(2)} - H_{\mathrm{one}}$, $\Delta$\,pp; \textbf{bold} = 95\% CI excludes 0, $B=10{,}000$)}} \\
    \midrule
    \tblhdr{Contrast} & \tblsub{$\Delta\overline{F}_{\mathrm{grid}}$} & \tblsub{$\Delta\overline{S}_{\mathrm{grid}}$} & \tblsub{$\Delta F_6$} & \tblsub{$\Delta S_6$} & \tblsub{$\Delta\mathrm{Attr.}\,S$} & \tblsub{$\Delta A_{\mathrm{beh}}$} & \tblsub{$\Delta A_{\mathrm{st}}$} & \tblsub{$\Delta A_{\mathrm{rsn}}$} & \tblsub{$\Delta A_{\mathrm{self}}$} \\
    \midrule
    \mlogo{openai}GPT-6 Luna$^{\dagger}$ ($H^{(2)} - H_{\mathrm{one}}$) & +3.9 & 0.0 & \textbf{+13.5} & +1.4 & \textbf{+8.0} & $-$3.0 & \textbf{+10.1} & \textbf{+15.1} & \textbf{+10.2} \\
    \mlogo{zai}GLM-5.3 Flash ($H^{(2)} - H_{\mathrm{one}}$, Transfer) & $-$0.7 & +0.9 & +0.5 & +2.4 & \textbf{+5.7} & +4.7 & +4.2 & \textbf{+8.3} & \textbf{+5.5} \\
    \bottomrule
  \end{tabularx}
\end{table}

\paragraph{One-Shot Harness Synthesis Control.}
Giving the same editor (\mlogo{gemini}Gemini-4 Neon, high effort) a single offline pass over all 42 iteration dialogues ($\mathcal{D}_{\mathrm{iter}}^{(1)}\cup\mathcal{D}_{\mathrm{iter}}^{(2)}$, 73 human 3P shifts) with zero execution traces yields $H_{\mathrm{one}}$ (two Python detectors totaling 1,468 lines, 210 Markdown lines; $100\%$ adoption, 0 compactions across 590 test trajectories).
In \cref{tab:oneshot_control}, $H_{\mathrm{one}}$ improves over $H^{(0)}$, yet trace-driven $H^{(2)}$ outperforms $H_{\mathrm{one}}$ on deep attribution, dyadic reasoning, and hidden 1P self-reports on both host GPT-6 Luna ($\mathrm{Attr.}\,S+8.0$\,pp$^*$, $A_{\mathrm{st}}+10.1$\,pp$^*$, $A_{\mathrm{rsn}}+15.1$\,pp$^*$, 1P $+10.2$\,pp$^*$, $F_6+13.5$\,pp$^*$) and held-out GLM-5.3 Flash ($\mathrm{Attr.}\,S+5.7$\,pp$^*$, $A_{\mathrm{rsn}}+8.3$\,pp$^*$, 1P $+5.5$\,pp$^*$).
All three judges independently score $H^{(2)} > H_{\mathrm{one}}$ on $\mathrm{Attr.}\,S$, $A_{\mathrm{rsn}}$, 1P $A_{\mathrm{self}}$, and $S_6$ (2-model mean $\mathrm{Attr.}\,S$: $38.5$ vs.\ $31.8$ Hydrogen, $41.9$ vs.\ $36.6$ Sonnet, $31.8$ vs.\ $27.7$ Sol; 1P $A_{\mathrm{self}}$: $30.2$ vs.\ $16.8$, $25.9$ vs.\ $18.1$, $21.9$ vs.\ $16.3$), showing traces add calibration missed offline.

\subsection{Blinded Human Video Validation}
\label{app:human_grounding}

\begin{figure}[ht!]
  \centering
  \includegraphics[width=\textwidth]{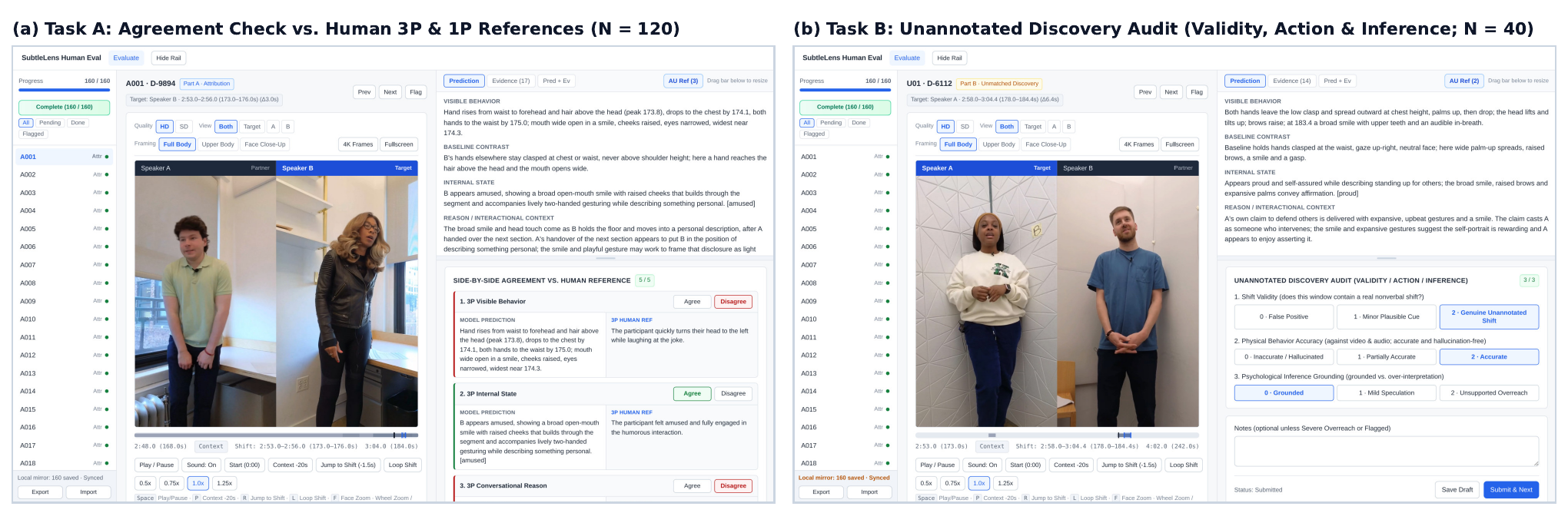}
  \caption{English annotator workstation for blinded human video validation (model, harness, and participant identities hidden). \textbf{(a)~Task~A:} Dual-speaker HD video with audio, timeline controls, blinded output, and 3P/1P agreement cards ($5/5$). \textbf{(b)~Task~B:} Three-axis video audit over shift validity, physical accuracy, and inference grounding ($3/3$).}
  \label{fig:app_human_eval_ui}
\end{figure}

Three independent annotators audited 160 held-out test outputs blindly (model and harness hidden) on full dual-speaker HD video with audio (\cref{fig:app_human_eval_ui,tab:human_grounding}).
In \textbf{Task~A ($N=120$)}, across 60 matched $H^{(0)}/H^{(2)}$ pairs (55 dialogues, 30 per model), human majority agrees with the three-judge panel on \textbf{$88.5\%$} of 600 binary votes (Cohen's $\kappa=0.744$; per-field $80.0\%$--$94.2\%$) and reproduces $H^{(0)}\!\to\!H^{(2)}$ gains on both 3P attribution ($S$: $37.2\%\!\to\!52.2\%$, $+15.0$\,pp$^*$, 95\% CI $[+6.3, +23.6]$ vs.\ judge $+16.1$\,pp$^*$) and hidden 1P self-reports ($A_{\mathrm{self}}$: $17.5\%\!\to\!34.2\%$, $+16.7$\,pp$^*$, $[+6.1, +27.0]$ vs.\ judge $+14.2$\,pp$^*$).
In \textbf{Task~B ($N=40$)}, across 40 high-rank unannotated $H^{(2)}$ discoveries (40 dialogues, 10 per model), annotators rate \textbf{$87.5\%$} ($35/40$) genuine shifts and \textbf{$100.0\%$} at least minor plausible cues ($0.0\%$ false positives), \textbf{$97.5\%$} accurate on physical behavior ($0.0\%$ inaccurate), and \textbf{$82.5\%$} grounded on psychological inference ($17.5\%$ mild speculation, \textbf{$0.0\%$} clear overreach), supporting both visual fidelity and our salience-ranked budget-recall protocol (\cref{sec:eval}).

\begin{table}[ht!]
  \caption{Blinded three-rater human video validation over 160 test outputs watching full dual-speaker HD video with audio (model and harness hidden; \cref{fig:app_human_eval_ui}). \textbf{Panel~A (Task~A, $N=120$):} Binary agreement vs.\ 3P and hidden 1P references across 60 matched $H^{(0)}/H^{(2)}$ pairs (55 dialogues, 30/model; \textbf{bold} $\Delta$ = clustered 95\% CI excluding zero, $B=10{,}000$). \textbf{Panel~B (Task~B, $N=40$):} Median distribution (\%) across three video checks on 40 high-rank unannotated $H^{(2)}$ hits (40 dialogues, 10/model; 3-way $(0,1,2)$ ties take the middle tier). Panel~A deltas use unrounded counts ($\pm 0.1$ rounding).}
  \label{tab:human_grounding}
  \centering
  \scriptsize
  \tblflush
  \renewcommand{\arraystretch}{1.07}
  \setlength{\tabcolsep}{4.0pt}
  \begin{tabularx}{\textwidth}{@{}Y*{8}{r}@{}}
    \toprule
    \multicolumn{9}{@{}l@{}}{\scopetag{slBlueInk}{Panel A: Task A Agreement Check ($N=120$: 60 Matched $H^{(0)}/H^{(2)}$ Pairs; 3-Rater Majority vs.\ 3-LLM Judge)}} \\
    \midrule
    \tblhdr{Agreement Field (60 Pairs)} & \tblsub{Human $H^{(0)}$} & \tblsub{Human $H^{(2)}$} & \tblsub{Human $\Delta$} & \tblsub{Judge $H^{(0)}$} & \tblsub{Judge $H^{(2)}$} & \tblsub{Judge $\Delta$} & \tblsub{H--J Agree} & \tblsub{Cohen's $\kappa$} \\
    \midrule
    3P Visible Behavior ($A_{\mathrm{beh}}$) & 38.3 & 65.0 & \textbf{+26.7} & 30.0 & 51.7 & \textbf{+21.7} & 87.5 & 0.752 \\
    3P Internal State ($A_{\mathrm{st}}$) & 35.0 & 41.7 & +6.7 & 28.3 & 36.7 & +8.3 & 94.2 & 0.873 \\
    3P Dyadic Reason ($A_{\mathrm{rsn}}$) & 38.3 & 50.0 & +11.7 & 25.0 & 43.3 & \textbf{+18.3} & 80.0 & 0.585 \\
    \hlstagetwo \textbf{3P Composite Attr.\ $S$} & \textbf{37.2} & \textbf{52.2} & \textbf{+15.0} & \textbf{27.8} & \textbf{43.9} & \textbf{+16.1} & -- & -- \\
    \tmid
    Hidden 1P State ($A_{\mathrm{self}}^{\mathrm{st}}$) & 18.3 & 31.7 & \textbf{+13.3} & 13.3 & 30.0 & \textbf{+16.7} & 93.3 & 0.814 \\
    Hidden 1P Reason ($A_{\mathrm{self}}^{\mathrm{rsn}}$) & 16.7 & 36.7 & \textbf{+20.0} & 15.0 & 26.7 & \textbf{+11.7} & 87.5 & 0.656 \\
    \hlstagetwo \textbf{Hidden 1P Composite $A_{\mathrm{self}}$} & \textbf{17.5} & \textbf{34.2} & \textbf{+16.7} & \textbf{14.2} & \textbf{28.3} & \textbf{+14.2} & -- & -- \\
    \tmid
    \textbf{Overall 5-Field Consensus (600 Votes)} & -- & -- & -- & -- & -- & -- & \textbf{88.5} & \textbf{0.744} \\
    \bottomrule
  \end{tabularx}

  \vspace{2.5pt}
  \begin{tabularx}{\textwidth}{@{}Y*{3}{r}@{}}
    \toprule
    \multicolumn{4}{@{}l@{}}{\scopetag{slJadeInk}{Panel B: Task B Unannotated Discovery Check ($N=40$ High-Rank $H^{(2)}$ Discoveries; 3-Rater Median, \%)}} \\
    \midrule
    \tblhdr{Direct Video Check Axis (0 / 1 / 2 Scale)} & \tblsub{Favorable} & \tblsub{Partial / Mild} & \tblsub{Unfavorable} \\
    \midrule
    Shift Validity (genuine shift / minor plausible cue / false positive) & \textbf{87.5} & 12.5 & \textbf{0.0} \\
    Physical Behavior Accuracy (accurate / partially accurate / inaccurate) & \textbf{97.5} & 2.5 & \textbf{0.0} \\
    Psychological Inference Grounding (grounded / mild speculation / clear overreach) & \textbf{82.5} & 17.5 & \textbf{0.0} \\
    \bottomrule
  \end{tabularx}
\end{table}

\section{Execution Behavior, Compute Efficiency, and Open Frontiers (Finding~5)}
\label{app:exec_frontiers}

\subsection{Agent Execution Convergence, Visual Batching, and Stage~2 Efficiency}
\label{app:exec_audit}

Token totals sum prompt, completion, and reasoning tokens across attempts from OpenCode telemetry (3,540 held-out trajectories, 219,147 actions, 84,671 queries).
\Cref{tab:behavioral_efficiency} reports per-model turns, tokens, cache rates, \texttt{look} calls, batching, compute, and adoption; stars ($^*$) in \cref{tab:trajectory_audit} mark 2,000-resample clustered 95\% CIs ($H^{(2)} - H^{(0)}$) excluding zero.

\begin{table}[t!]
  \caption{Provider-independent behavioral and compute audit over 3,540 held-out trajectories (103 discovery dialogues, 192 attribution shifts/cell). Discovery lists turns, completion tokens (Out, incl.\ reasoning), total tokens (Tot; $68.6\%$--$95.7\%$ cache reads under $H^{(2)}$: $91.0\%$ Luna, $68.6\%$ Haiku, $92.5\%$ GLM, $95.7\%$ DeepSeek), \texttt{look} calls (Look), frame-query clips/call (Clp.), compute calls (Cmp), detector adoption (Det), and candidates/min (Cand.). For $H^{(1)}\!\to\!H^{(2)}$, \textbf{bold} mint (\sw{tblPosHi}) marks savings; coral (\sw{tblNegLo}/\sw{tblNegHi}) marks growth. Tot includes auto-compaction tokens, Det counts populated (non-\texttt{no\_data}) runs, and ratios/deltas use unrounded counts ($\pm 0.1$ rounding).}
  \label{tab:behavioral_efficiency}
  \centering
  \scriptsize
  \tblflush
  \renewcommand{\arraystretch}{1.12}
  \setlength{\tabcolsep}{2.2pt}
  \begin{tabularx}{\textwidth}{@{}Yw{c}{2.05em}w{r}{2.45em}w{r}{3.15em}w{r}{3.45em}w{r}{2.25em}w{r}{2.05em}w{r}{2.15em}w{r}{3.15em}w{r}{2.40em}@{\hspace{7pt}}w{r}{2.35em}w{r}{3.15em}w{r}{3.45em}w{r}{2.25em}w{r}{3.15em}}
    \toprule
    & & \multicolumn{8}{c}{\tblhdr{End-to-End Discovery ($N=103$ dialogues)}} & \multicolumn{5}{c}{\tblhdr{Directed Attribution ($N=192$ shifts)}} \\
    \cmidrule(lr){3-10} \cmidrule(l){11-15}
    \tblhdr{Model} & \tblhdr{Harn.} & \tblsub{Turns} & \tblsub{Out\,(k)} & \tblsub{Tot\,(M)} & \tblsub{Look} & \tblsub{Clp.} & \tblsub{Cmp} & \tblsub{Det\,(\%)} & \tblsub{Cand.} & \tblsub{Turns} & \tblsub{Out\,(k)} & \tblsub{Tot\,(M)} & \tblsub{Look} & \tblsub{Det\,(\%)} \\
    \midrule
    & $H^{(0)}$ & 30.1 & 35.3 & 1.35 & 10.2 & 1.15 & 0.1 & 0.0 & 2.17 & 15.0 & 10.8 & 0.36 & 3.4 & 0.0 \\
    \hlstageone
    \cellcolor{white} & $H^{(1)}$ & 60.1 & 83.4 & 3.41 & 17.4 & 1.55 & 6.2 & 74.8 & 2.31 & 20.2 & 21.7 & 0.91 & 3.6 & 99.0 \\
    \hlstagetwo
    \cellcolor{white}\multirow{-3}{*}{\mlogo{openai}GPT-6 Luna$^{\dagger}$} & $H^{(2)}$ & 60.8 & 72.4 & \cposC\textbf{3.32} & 11.9 & 1.97 & 3.9 & 100.0 & 4.84 & 20.7 & 17.4 & \cposC\textbf{0.79} & 2.0 & 89.6 \\
    \tmid
    & $H^{(0)}$ & 35.1 & 56.6 & 2.01 & 5.2 & 1.00 & 0.5 & 0.0 & 2.03 & 24.5 & 22.5 & 0.91 & 1.3 & 0.0 \\
    \hlstageone
    \cellcolor{white} & $H^{(1)}$ & 82.0 & 148.9 & 4.34 & 12.6 & 1.07 & 10.2 & 68.9 & 2.83 & 54.9 & 77.6 & 2.74 & 4.4 & 76.6 \\
    \hlstagetwo
    \cellcolor{white}\multirow{-3}{*}{\mlogo{claude}Claude Haiku 5.5} & $H^{(2)}$ & 137.4 & 267.9 & \cnegC 7.78 & 11.3 & 1.93 & 3.4 & 99.0 & 4.40 & 54.9 & 73.7 & \cnegA 2.93 & 2.9 & 79.7 \\
    \tmid
    & $H^{(0)}$ & 67.5 & 52.4 & 3.48 & 9.8 & 1.05 & 1.9 & 0.0 & 3.28 & 36.4 & 15.5 & 1.03 & 2.4 & 0.0 \\
    \hlstageone
    \cellcolor{white} & $H^{(1)}$ & 76.2 & 71.5 & 3.62 & 14.1 & 1.10 & 13.2 & 86.4 & 3.70 & 39.6 & 20.1 & 1.39 & 3.3 & 90.6 \\
    \hlstagetwo
    \cellcolor{white}\multirow{-3}{*}{\mlogo{zai}GLM-5.3 Flash} & $H^{(2)}$ & 70.1 & 85.6 & \cposC\textbf{3.13} & 11.7 & 1.98 & 3.5 & 100.0 & 5.45 & 34.0 & 19.0 & \cposC\textbf{1.19} & 1.8 & 98.4 \\
    \tmid
    & $H^{(0)}$ & 80.8 & 72.2 & 6.46 & 12.9 & 1.04 & 2.0 & 0.0 & 2.35 & 56.1 & 35.6 & 2.87 & 3.4 & 0.0 \\
    \hlstageone
    \cellcolor{white} & $H^{(1)}$ & 105.5 & 76.5 & 5.12 & 16.4 & 1.07 & 9.8 & 74.8 & 2.79 & 50.7 & 29.2 & 2.14 & 4.5 & 88.5 \\
    \hlstagetwo
    \cellcolor{white}\multirow{-3}{*}{\mlogo{deepseek}DeepSeek-V4.1 Flash} & $H^{(2)}$ & 95.4 & 78.8 & \cposC\textbf{4.68} & 13.0 & 1.95 & 3.2 & 99.0 & 3.97 & 45.0 & 25.7 & \cposC\textbf{1.95} & 3.0 & 91.1 \\
    \bottomrule
  \end{tabularx}
\end{table}

\begin{figure}[t!]
  \centering
  \includegraphics[width=\textwidth]{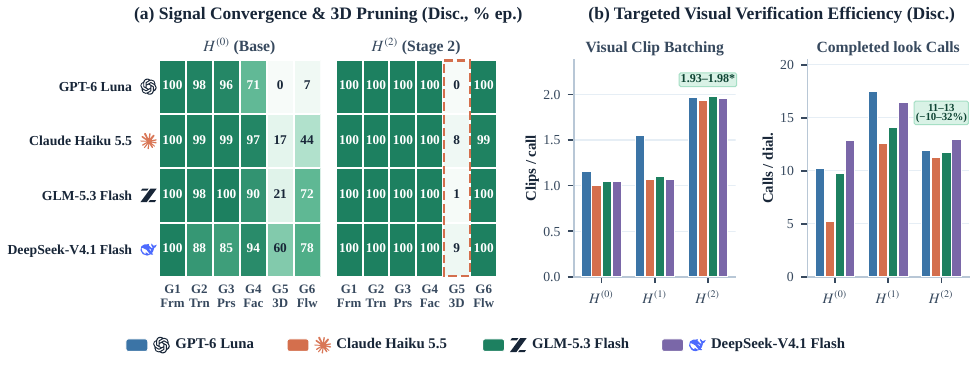}
  \caption{Signal convergence and visual batching on test discovery (103 dialogues/cell). \textbf{(a)}~Coverage across six signal groups from $H^{(0)}$ to $H^{(2)}$, showing convergence on five core groups and reduction of 3D kinematics (dashed coral). \textbf{(b)}~Clip batching ($1.93$--$1.98$ clips/call) paired with $10\%$--$32\%$ fewer \texttt{look} calls than $H^{(1)}$.}
  \label{fig:app_signal_visual}
\end{figure}

\begin{figure}[t!]
  \centering
  \includegraphics[width=0.92\textwidth]{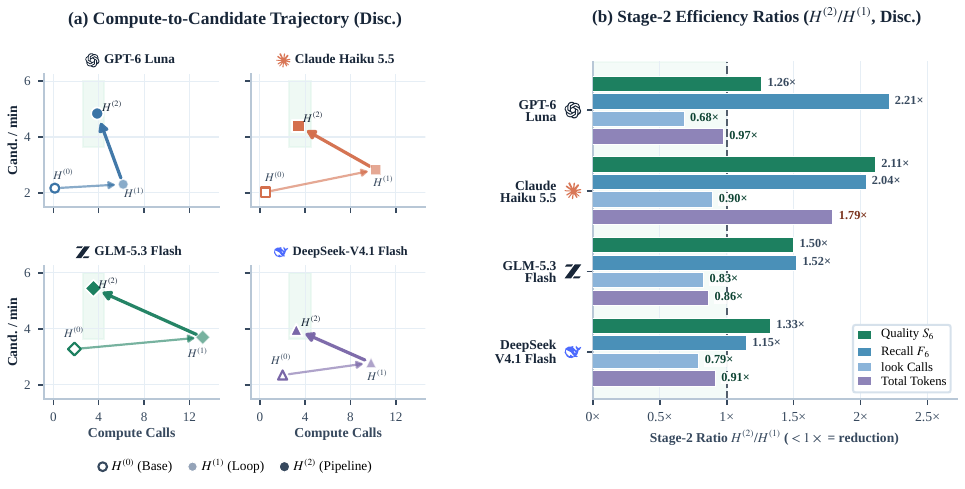}
  \caption{Detector compute dynamics and Stage~2 efficiency ratios ($H^{(2)}/H^{(1)}$) on test discovery (103 dialogues/cell). \textbf{(a)}~Compute calls compress from $H^{(1)}$ looping to $3.2$--$3.9$ under $H^{(2)}$ while lifting candidate density. \textbf{(b)}~Stage~2 ratios for $S_6, F_6$, \texttt{look} calls, and total tokens: fewer visual calls everywhere and lower tokens on three families.}
  \label{fig:app_compute_dynamics}
\end{figure}

\begin{figure}[t!]
  \centering
  \includegraphics[width=0.86\textwidth]{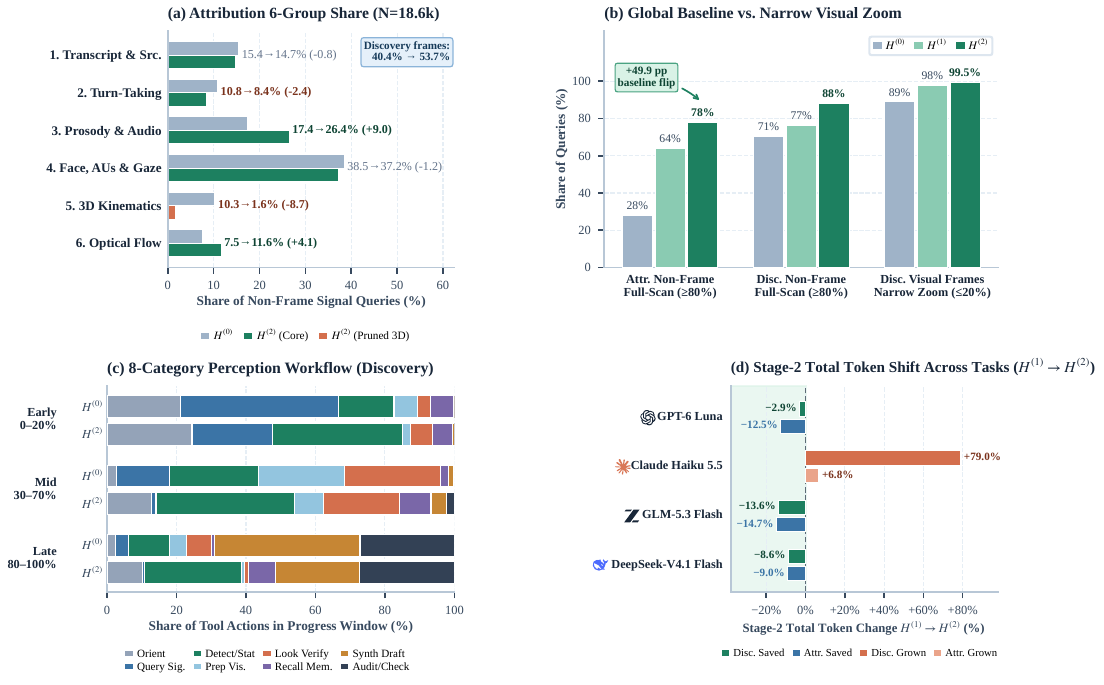}
  \caption{Query reallocation, workflow phasing, and Stage~2 token shifts across 3,540 trajectories. \textbf{(a)}~Attribution query shares ($H^{(0)}\!\to\!H^{(2)}$) and discovery \texttt{frames} share ($40.4\%\!\to\!53.7\%$). \textbf{(b)}~Window widths shift toward full-dialogue numerical baselines with narrow visual zooms. \textbf{(c)}~Workflow categories across progress bins. \textbf{(d)}~Stage~2 ($H^{(1)}\!\to\!H^{(2)}$) total-token changes across both tasks.}
  \label{fig:app_inner_trajectory}
\end{figure}

\paragraph{Signal Convergence, Batching, Baseline-to-Zoom Decoupling, and Compute Efficiency.}
Auditing all 84,671 \texttt{dyadkit query} calls and 219,147 actions (\cref{fig:app_signal_visual,fig:app_compute_dynamics,fig:app_inner_trajectory}, echoing coding-agent trajectory audits \citep{fan2026harness}) shows three cross-family execution shifts under frozen $H^{(2)}$.
First, every model converges onto five core signal groups in $99\%$--$100\%$ of discovery dialogues (optical flow rising $7\%\!\to\!100\%$ on Luna and $44\%\!\to\!99\%$ on Haiku) while reducing 3D SMPL-X/FLAME queries to $0\%$--$9\%$ on discovery and cutting attribution non-frame 3D share by $85\%$ ($10.3\%\!\to\!1.6\%$).
On attribution, query share shifts toward Group~3 prosody/audio ($17.4\%\!\to\!26.4\%$, \texttt{audio-events} $4.9\%\!\to\!14.3\%$) and Group~6 flow ($7.5\%\!\to\!11.6\%$), while numerical queries flip from narrow local probes ($62.7\%$) to full-dialogue baselines ($77.8\%$) paired with narrow visual zooms ($99.5\%$ on discovery, $99.85\%$ on attribution; $99.62\%$ overall).
Second, two-clip batching ($1.93$--$1.98$ frame-query handles/\texttt{look} on discovery; actual JPEG images shift from $2.15$--$2.43$ to $1.99$--$2.05$/call because $H^{(0)}$ queries often span multiple sheets, while frames/call rise $13.0$--$21.4\!\to\!21.7$--$22.5$) concentrates visual checks in mid-trajectory and lowers completed \texttt{look} calls $10\%$--$32\%$ below $H^{(1)}$ on discovery and $32\%$--$45\%$ on attribution across all four models.
Third, switching from $H^{(1)}$ \texttt{span\_departure.py} loops ($6.2$--$13.2$ compute calls, $2.31$--$3.70$ candidates/min) to $H^{(2)}$'s scan--profile pipeline ($3.2$--$3.9$ calls, $3.97$--$5.45$ shifts/min) yields net Stage~2 total-token reductions on three families: Luna ($-2.9\%$ discovery, $-12.5\%$ attribution), GLM ($-13.6\%$, $-14.7\%$), and DeepSeek ($-8.6\%$, $-9.0\%$).
Claude Haiku 5.5 is the boundary case, expanding turns ($82.0\!\to\!137.4$) and tokens ($+79.0\%$ discovery, $+6.8\%$ attribution) alongside the largest Stage~2 $S_6$ jump ($2.11\times$; $F_6$ $2.04\times$, vs.\ Luna's $2.21\times$).

\subsection{Failure Attribution, Harness-Editor Audit, and Verbatim Execution Traces}
\label{app:frontiers_traces}

\begin{table}[t!]
  \caption{Execution dynamics and failure-stage funnels across $H^{(0)}$ and $H^{(2)}$ (103 test dialogues, 192 shifts). Discovery reports visual-frame share (Frm) and detector share (Det); funnels partition all 192 shifts at $\rho=2, \mathrm{tIoU}=0.3$ and attribution (with 3D share, 3D), with $^*$ marking 95\% bootstrap shifts vs.\ $H^{(0)}$. White and mint (\sw{tblStageTwo}) rows compare $H^{(0)}$ vs.\ $H^{(2)}$; deep mint (\sw{tblPosHi}) marks $<0.5\%$ 3D and top full matches (\textbf{bold} on $H^{(2)}$); coral (\swramp{tblNegLo}{tblNegMid}{tblNegHi}) scales rank drops ($\ge 10\%, 15\%, 18\%$). Attribution omits abstentions ($H^{(0)}$: $10.9\%$ Luna, $18.2\%$ Haiku, $2.1\%$ GLM; $0.0\%$ elsewhere); row sums may differ by $\pm 0.1$ due to rounding.}
  \label{tab:trajectory_audit}
  \centering
  \scriptsize
  \tblflush
  \renewcommand{\arraystretch}{1.12}
  \setlength{\tabcolsep}{3.8pt}
  \begin{tabularx}{\textwidth}{@{}Yw{c}{2.25em}w{r}{3.70em}w{r}{3.55em}@{\hspace{10pt}}*{5}{w{r}{2.95em}}@{\hspace{10pt}}w{r}{3.45em}*{3}{w{r}{2.95em}}}
    \toprule
    & & \multicolumn{2}{c}{\tblhdr{Disc.\ Dyn.\ ($N=103$)}} & \multicolumn{5}{c}{\tblhdr{Discovery Funnel ($\rho=2$, $N=192$)}} & \multicolumn{4}{c}{\tblhdr{Attribution ($N=192$)}} \\
    \cmidrule(lr){3-4} \cmidrule(lr){5-9} \cmidrule(l){10-13}
    \tblhdr{Model} & \tblhdr{Harn.} & \tblsub{Frm\,(\%)} & \tblsub{Det\,(\%)} & \tblsub{Miss} & \tblsub{Rank} & \tblsub{Cue} & \tblsub{Rsn} & \tblsub{Full} & \tblsub{3D\,(\%)} & \tblsub{Cue} & \tblsub{Rsn} & \tblsub{Full} \\
    \midrule
     & $H^{(0)}$ & 54.0 & 4.0 & 88.5 & 4.2 & 4.2 & 3.1 & 0.0 & 1.6 & 67.2 & 20.8 & 1.0 \\
    \hlstagetwo
    \cellcolor{white}\multirow{-2}{*}{\mlogo{openai}GPT-6 Luna$^{\dagger}$} & $H^{(2)}$ & 53.4 & 22.8\ts & 62.0 & \cnegB 16.1 & 12.5 & 8.9 & 0.5 & \cposC 0.0\ts & 60.4 & 29.2 & \textbf{10.4} \\
    \tmid
     & $H^{(0)}$ & 23.0 & 20.7 & 88.0 & 2.6 & 7.3 & 1.6 & 0.5 & 6.8 & 75.0 & 6.2 & 0.5 \\
    \hlstagetwo
    \cellcolor{white}\multirow{-2}{*}{\mlogo{claude}Claude Haiku 5.5} & $H^{(2)}$ & 50.8\ts & 47.4\ts & 73.4 & \cnegA 11.5 & 8.9 & 4.7 & 1.6 & 2.7\ts & 59.4 & 29.7 & \textbf{10.9} \\
    \tmid
     & $H^{(0)}$ & 43.5 & 21.6 & 80.2 & 7.3 & 7.8 & 3.6 & 1.0 & 9.8 & 67.7 & 22.4 & 7.8 \\
    \hlstagetwo
    \cellcolor{white}\multirow{-2}{*}{\mlogo{zai}GLM-5.3 Flash} & $H^{(2)}$ & 56.2\ts & 33.7\ts & 62.0 & \cnegC 18.8 & 12.5 & 4.2 & 2.6 & \cposC 0.0\ts & 56.8 & 27.6 & \cposCr\textbf{15.6} \\
    \tmid
     & $H^{(0)}$ & 41.3 & 34.1 & 86.5 & 2.6 & 7.3 & 2.1 & 1.6 & 15.3 & 70.3 & 24.5 & 5.2 \\
    \hlstagetwo
    \cellcolor{white}\multirow{-2}{*}{\mlogo{deepseek}DeepSeek-V4.1 Flash} & $H^{(2)}$ & 54.4\ts & 41.4\ts & 75.5 & \cnegA 10.9 & 8.9 & 2.1 & 2.6 & 2.5\ts & 60.4 & 29.7 & \textbf{9.9} \\
    \bottomrule
  \end{tabularx}
\end{table}

\begin{figure}[tp!]
  \centering
  \includegraphics[width=0.76\textwidth]{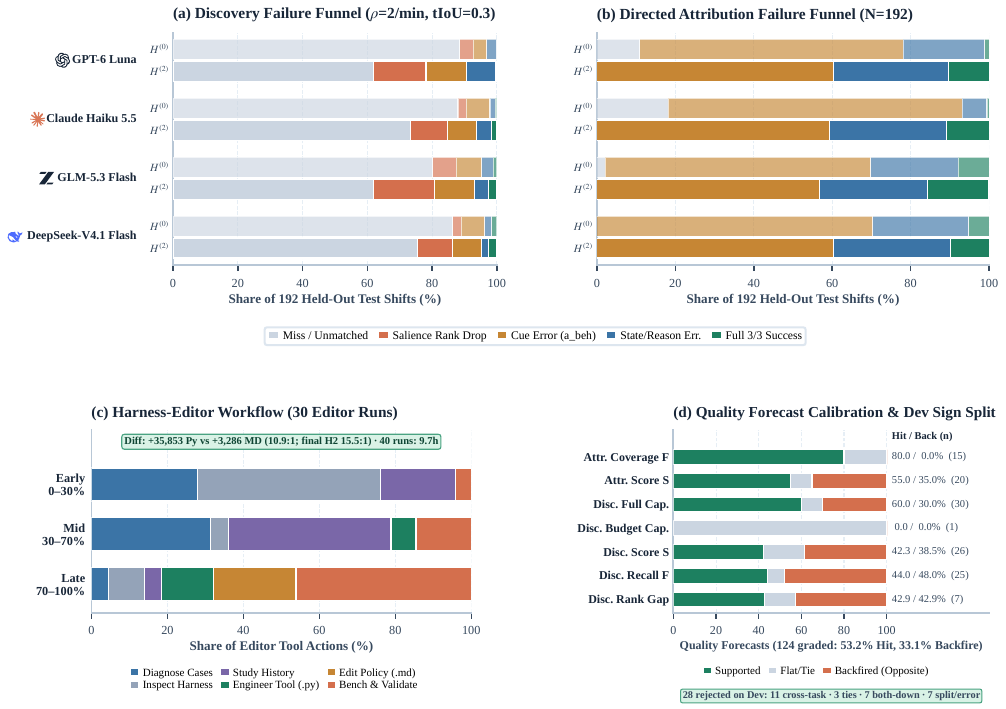}
  \caption{Failure-stage funnels (192 test shifts) and evolution audit (30 editor, 10 analyst runs). \textbf{(a)}~Discovery funnel at $\rho=2$, $\mathrm{tIoU}=0.3$: lower misses offset by a $2.6\times$--$4.4\times$ rise in rank drops ($S2$). \textbf{(b)}~Attribution funnel: zero unmatched failures and $1.9\times$--$21\times$ more full matches alongside cue and reasoning gaps. \textbf{(c)}~Editor activity ($10.9:1$ gross Python-to-Markdown diffs, $15.5:1$ in $H^{(2)}$, 9.7\,h total). \textbf{(d)}~124 quality forecast outcomes and validation sign split across 28 rejected proposals.}
  \label{fig:app_funnel_editor}
\end{figure}

\begin{figure}[tp!]
  \centering
  \includegraphics[width=0.80\textwidth]{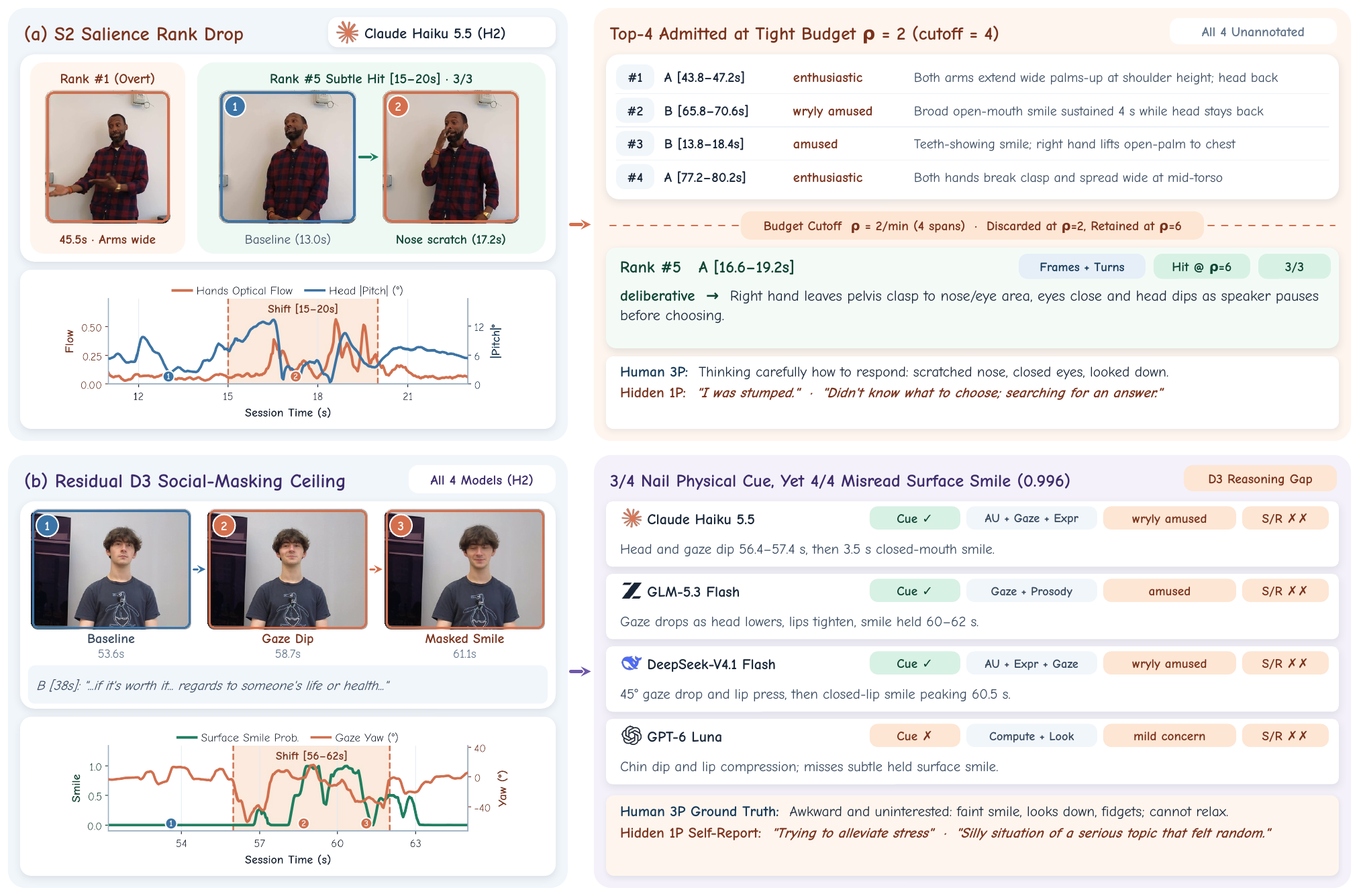}
  \caption{Residual failure cases under $H^{(2)}$ from \cref{fig:app_funnel_editor}. \textbf{(a)}~Rank drop ($S2$) for Claude Haiku 5.5 on \texttt{V03\_S0203\_I00000535} (15--20\,s): subtle nose scratch hits $S=1.00$ (and 1P) at rank~5, below $\rho=2$ ($n_D=4$) behind four unannotated smiles/spreads. \textbf{(b)}~Social-masking boundary ($D3$) on \texttt{V03\_S0176\_I00000307} (56--62\,s): three models catch the gaze dip and 0.996 smile, yet all four read the polite smile as amusement or concern rather than masked stress.}
  \label{fig:app_cases_frontiers}
\end{figure}

\paragraph{Failure Funnels, Editor Audit, and Open Frontiers.}
Partitioning all 192 test shifts into exclusive failure stages (\cref{fig:app_funnel_editor}a,b, \cref{tab:trajectory_audit}) isolates two residual bottlenecks.
At tight discovery density ($\rho=2$, $\mathrm{tIoU}=0.3$), $H^{(2)}$ cuts undetected shifts ($80.2\%$--$88.5\% \to 62.0\%$--$75.5\%$), yet \textbf{\emph{salience rank drop ($S2$) rises $2.6\times$--$4.4\times$, discarding $42\%$--$49\%$ of localized hits below $n_D$}} (illustrated in \cref{fig:app_cases_frontiers}a, where two overt smiles and two wide arm spreads push a verified $S=1.00$ nose scratch to rank~5).
On attribution, unmatched failures fall to $0.0\%$ and full 3/3 matches rise $1.9\times$--$21\times$, leaving errors in cue misperception ($56.8\%$--$60.4\%$) and \textbf{\emph{state/reason inference after accurate cue perception ($27.6\%$--$29.7\%$, stage $D3$)}} (illustrated in \cref{fig:app_cases_frontiers}b, where all four $H^{(2)}$ models take a polite 0.996 smile at face value rather than masked stress and detachment).
Across 30 editor runs and 10 selections (9.72\,h total; \cref{fig:app_funnel_editor}c,d), editors spend $66.4\%$ of actions inspecting failure traces and parent files and $20.2\%$ on validation ($5.6\%$ running \texttt{evolve-checkpoint}), writing $10.91\times$ more Python than Markdown in gross diffs ($15.5\times$ in $H^{(2)}$: 3,122 Python vs.\ 202 editable Markdown lines).
Among 28 rejected proposals, $\Psi$ prunes 11 for cross-task dev drops, 7 both-down, 3 describe-only ties, and 7 both-positive (outscored or tradeoffs/split).
Across 124 graded quality forecasts (excluding 22 \texttt{execution\_cost} forecasts hitting $2/22 = 9.1\%$), editors reach $53.2\%$ directional accuracy ($80.0\%$ on attribution coverage, $60.0\%$ on discovery capacity); only 2 of 30 targeted \texttt{ranking} because tight-budget rank loss emerged only after Stage~2 Round~3 widened recall.

\clearpage
\paragraph{Verbatim Cross-Family Execution Traces under Frozen $H^{(2)}$.}
The traces below record cross-family transfer runs under frozen $H^{(2)}$, eliding large arrays and repeated flags in brackets while keeping verbatim inputs, reasoning, check repairs, final outputs, and verdicts (hidden 1P in Trace~1; rank drop in Trace~2).

\begin{tracebox}[slBlueAcc]{Trace 1 (Attribution): Transferred DeepSeek-V4.1 Flash under $H^{(2)}$ (\texttt{V03\_S1253\_I00000314})}
\trmeta{Target: \texttt{P3750} (blind alias \texttt{B}), $[93.0, 112.0]$\,s of $241.96$\,s (\cref{fig:app_cases_attr_evo}b) \textbullet\ Zero-shot transfer: $H^{(0)}$ $0/3 \to H^{(2)}$ $3/3$ (3P) \& $2/2$ (hidden 1P)}
\begin{tracelist}
  \item[\trtag{slBlueInk}{Input}] \trcode{\{"task": "describe", "duration": 241.96, "target": "B", "start\_ts": 93.0, "end\_ts": 112.0, "available\_media": \{"frames": true, "look": true, "raw\_audio": false\}, "available\_signals": \{12 families each for A, B\}\}}
  \item[\trtag{slBlueAcc}{Tool}] \trcode{dyadkit query transcript -{}-session pair -{}-t0 60 -{}-t1 130 data} \trelide{$\to$ [transcript handle] (utterances 93.7--111.8\,s: ``it was tough for me... I didn't know how to react... I also was part of the problem by not doing something'')}
  \item[\trtag{slGrayMuted}{Thought}] \trthought{Span 93--112 is a long describe span (19s). B speaks throughout. Need to describe observable behavior across the span: likely an emotional disclosure about not helping a bullied kid. Look for signs of discomfort: gaze aversion, self-touch, lip press, vocal shifts. Export B signals over full session.}
  \item[\trtag{slBlueAcc}{Tool}] \trcode{for s in au expression gaze prosody flow; do dyadkit query \$s -{}-session pair -{}-person B -{}-t0 0 -{}-t1 241.96 data; done} \trelide{$\to$ full-session 25\,Hz handles ([6,049-frame .npz arrays exported to signals/flat/B\_*.json])}
  \item[\trtag{slBlueAcc}{Tool}] \trcode{subtlelens-agent compute detectors/span\_departure.py -{}-input <sig\_B> -{}- -{}-t0 93.0 -{}-t1 112.0 -{}-target B signals/flat/B\_*.json} \\
  \trelide{$\to$ [span\_dep\_full]: status="ok"; top\_departures: B\_flow:peak3 z\_peak=10.03@109.2\,s; B\_au:presence:AU23 peak=0.995@96.6\,s (base 0.041); [... remaining 10 features elided ...]}
  \item[\trtag{slGrayMuted}{Thought}] \trthought{AU23 presence high throughout actually, so lip press is B's talking baseline. Key: f0 drops at 96--98 and energy drops at 96. Now look at frames: baseline 30--36 and 42--48 as two baseline sheets, then 92--104 and 104--116, then narrow zoom 95.0--97.5 at 2.5\,fps.}
  \item[\trtag{slBlueAcc}{Tool}] \trcode{dyadkit query frames -{}-session pair -{}-person B -{}-t0 30 -{}-t1 36 -{}-fps 1 -{}-grid 3x2 data} \trelide{$\to$ [sheet\_base1] (paired with 42--48\,s [sheet\_base2] in baseline look $\to$ [look\_base])} \\
  \trcode{dyadkit query frames -{}-session pair -{}-person B -{}-t0 95 -{}-t1 97.5 -{}-fps 2.5 -{}-grid 2x4 data} \trelide{$\to$ [sheet\_zoom]} \\
  \trcode{subtlelens-agent look <sheet\_zoom> <sheet\_span> -{}-question "Sheet1 = B 95.0-97.5s at 2.5 fps..."} \\
  \trelide{$\to$ [look\_zoom]: ``95.00s arms: left arm crosses chest gripping right upper arm... 96.60s face: eyelids close, gaze drops, lips press thin; right hand returns to thigh... 100.0s: right hand extends outward palm-up'' [... elided ...]}
  \item[\trtag{slGrayMuted}{Thought}] \trthought{Excellent. At 96.6s eyes close, gaze drops, lips press into a thin line, right hand drops back to thigh --- a brief \textasciitilde 0.5--1s break. Let me check prosody around 96.1--96.95 and register a computation to cite.}
  \item[\trtag{slBlueAcc}{Tool}] \trcode{subtlelens-agent compute detectors/span\_departure.py -{}-input <sig\_B> -{}- -{}-t0 96.1 -{}-t1 96.95 -{}-target B -{}-top-k 40 signals/flat/B\_prosody.json signals/flat/B\_au.json} \\
  \trelide{$\to$ [span\_dep\_96]: B\_prosody:voiced 0.00 vs 0.348; intensity 16.88 vs 39.24\,dB; B\_au:AU23 z=+9.21@96.6\,s}
  \item[\trtag{slGrayMuted}{Thought}] \trthought{That's a \textasciitilde 0.8s full stop in phonation coinciding with eyes closing and lips pressing at 96.6 --- strong multimodal convergence. Writing output/moments.json and checking.}
  \item[\trtag{slCoralInk}{Check}] \trcode{subtlelens-agent check} \trelide{$\to$ FAILED: visible\_behavior.annotation has 53 words (max 40); Remove identity words 'age' and 'young' (Rule R2).} \\
  \trthought{Only one occurrence of ``young age'' in reason evidence. Rephrase without age references (``witnessed bullying at school'') and trim visible\_behavior to $\le$40 words.} \\
  \trcode{edit output/moments.json \&\& subtlelens-agent check} $\to$ \textcolor{slJadeInk}{\textbf{\texttt{PASSED}}}
  \item[\trtag{slJadeInk}{Output}] \trcode{\{"rank": 1, "target": "B", "start\_ts": 93.0, "end\_ts": 112.0, "apex\_ts": 96.6, "facs\_codes": ["AU23", "AU15", "AU17"], "visible\_behavior": "Head forward, left arm across the chest, right hand at thigh. At 96.2 the hand lifts palm-up then returns; at 96.6 eyelids close, gaze drops, lips press thin; from 100 s, and again 105-111, the hand extends outward palm-up.", "internal\_state": \{"label": "self-critical", "annotation": "Seems to re-experience mild discomfort and self-reproach while recounting a fifth-grade bullying episode and admitting B was 'part of the problem' by not acting."\}, "reason": "B's own account moves from witnessed bullying to B's own failure to step in, and the gaze drop with pressed lips falls where B calls the episode tough.", "cited": [6 verified observation handles: look\_zoom, look\_span, span\_dep\_96, span\_dep\_full, look\_base, transcript]\}}
  \item[\trtag{slJadeInk}{Verdict}] \textbf{3P Human Reference:} holds right triceps with left hand and gestures with right (\cmark); \emph{``feeling regret''} (\cmark); \emph{``takes some blame and wishes they knew better''} (\cmark) $\Rightarrow$ \textbf{$S = 1.00$ (3/3)}. \textbf{Hidden 1P Self-Report:} \emph{``feeling of guilt and anguish''} (\cmark) / \emph{``would have been right of me to do something back then''} (\cmark) $\Rightarrow$ \textbf{$A_{\mathrm{self}} = 1.00$ (2/2)}.
\end{tracelist}
\end{tracebox}

\begin{tracebox}[slJadeAcc]{Trace 2 (Discovery): Transferred GLM-5.3 Flash under $H^{(2)}$ (\texttt{V03\_S0212\_I00000482})}
\trmeta{Human target: \texttt{P1388} (blind alias \texttt{B}), $[14.0, 20.0]$\,s of $91.96$\,s (\cref{fig:app_cases_disc_transfer}b) \textbullet\ Zero-shot discovery: $H^{(0)}$ $0/4$ models $\to H^{(2)}$ Rank~10 ($\mathrm{tIoU}=0.50$, $S=1.00$) \& tight-budget rank drop ($n_D=4$ at $\rho=2$)}
\begin{tracelist}
  \item[\trtag{slBlueInk}{Input}] \trcode{\{"task": "locate", "duration": 91.96, "safety\_cap": 10, "available\_media": \{"frames": true, "look": true, "raw\_audio": false\}, "available\_signals": \{12 families each for A, B\}\}}
  \item[\trtag{slGrayMuted}{Thought}] \trthought{Read TASK.json, export full-session signals and transcript, run dyadic scanner, verify visually in batched 2-sheet calls, profile moments, write output and check.}
  \item[\trtag{slBlueAcc}{Tool}] \trcode{dyadkit query transcript/turns -{}-session pair -{}-t0 0 -{}-t1 91.96 data} \trelide{$\to$ [transcript, turns handles]} \\
  \trcode{for p in A B; do for s in au expression gaze prosody flow; do dyadkit query \$s -{}-person \$p -{}-t0 0 -{}-t1 91.96 data; done; dyadkit query audio-events -{}-person \$p -{}-label Laughter/Sigh/Gasp/... data; done} \trelide{$\to$ 22 handles ([2,299-frame .npz arrays elided])}
  \item[\trtag{slBlueAcc}{Tool}] \trcode{subtlelens-agent compute detectors/dyadic\_scanner.py [--input handles] -{}- -{}-signals-a signals/A/ -{}-signals-b signals/B/ -{}-turns signals/turns.json -{}-transcript signals/transcript.json -{}-duration 91.96} \\
  \trelide{$\to$ [scan\_AB]: status="ok"; coverage A 78\%, B 88\%; quiet baselines A [10--16\,s], B [41.25--47.25\,s]; 20 coarse candidate windows across A and B [... elided ...]}
  \item[\trtag{slGrayMuted}{Thought}] \trthought{The scanner worked and flagged baseline windows A 10--16s and B 41.25--47.25s. Transcript ends at 44.1s (``Nothing?''), yet voiced segments and laughter continue past 44s. Fetch baseline sheets plus 8 paired 12\,s contact sheets and inspect sequentially in 2-sheet look calls.}
  \item[\trtag{slBlueAcc}{Tool}] \trcode{dyadkit query frames -{}-session pair -{}-person A/B -{}-t0 12.0 -{}-t1 24.0 -{}-fps 1 -{}-grid 3x4 data} \trelide{$\to$ [sheet\_A2], [sheet\_B2] (plus baseline pair $\to$ [look\_base] \& 7 remaining pairs elided)} \\
  \trcode{subtlelens-agent look <sheet\_A2> <sheet\_B2> -{}-question "Sheet 1 = A 12-24s, Sheet 2 = B 12-24s..."} \\
  \trelide{$\to$ [look\_12\_24]: ``Sheet 2 (B): [16--18\,s] both hands rise into hair/behind head, head tilts down with gaze averted downward, lips press closed; [19--21\,s] head lifts back up'' [... 7 other look calls elided ...]}
  \item[\trtag{slGrayMuted}{Thought}] \trthought{L7 look went beyond observable data into speculation and gendered pronouns --- ignore speculation and keep only A and B. Now compile 18 draft moments and run moment\_profiler.py for FACS, prosody, and salience audit.}
  \item[\trtag{slBlueAcc}{Tool}] \trcode{subtlelens-agent compute detectors/moment\_profiler.py [--input handles] -{}- -{}-moments notes/draft\_moments.json -{}-signals-a signals/A/ -{}-signals-b signals/B/ -{}-turns signals/turns.json -{}-transcript signals/transcript.json -{}-duration 91.96} \\
  \trelide{$\to$ [prof\_AB]: 18 profiled moments; d04 (B 16.2--19.2\,s): gaze horiz $-11.04z$, vert $-13.74z$, hand flow $+10.9z$, AU01/AU02/AU17/AU24, pitch 164\,Hz vs 196\,Hz baseline; suggested\_ranking top-4: d05 (B 23.0--26.5 climax, 11.39), d11 (B 50.4--54.0 laugh, 11.39), d13 (A 59.6--64.8 laugh, 10.74), d17 (B 78.4--80.2 laugh, 9.10) [... elided ...]}
  \item[\trtag{slGrayMuted}{Thought}] \trthought{Top-6 targets A2/B4, thirds 2/2/2, 1 same-target cluster $<$20s. Order my 10-moment bank with high-amplitude laughs and climax spreads at Ranks 1--4, diagnostic shrug at Rank 7, and B's subtle hair-adaptor grimace (16.2--19.2\,s) at Rank 10.}
  \item[\trtag{slCoralInk}{Check}] \trcode{subtlelens-agent check} \trelide{$\to$ FAILED: missing 'context'/'baseline' citations on 6 moments; identity words 'he'/'his' quoted from transcript in moment[0] (Rule R2).} \\
  \trthought{R2 flags quoted third-person pronouns too. Paraphrase without pronouns, add baseline/context citations across 8 edits, verify zero pronoun hits, and re-check.} \\
  \trcode{edit output/moments.json (8 edits) \&\& subtlelens-agent check} $\to$ \textcolor{slJadeInk}{\textbf{\texttt{PASSED}}}
  \item[\trtag{slJadeInk}{Output}] \trcode{[Ranks 1--9 elided: overt laughs \& climax spreads] ... \{"rank": 10, "target": "B", "start\_ts": 16.2, "end\_ts": 19.2, "apex\_ts": 17.2, "facs\_codes": ["AU01", "AU02", "AU17", "AU24"], "visible\_behavior": "Both hands rise into the hair and rest behind the head, the head tilts down with gaze dropping away downward, lips press closed; a hand then drops toward the cheek and the head lifts back up.", "internal\_state": \{"label": "disgusted", "annotation": "Recounting the classmate's acne, B appears to grimace inwardly; lip press, gaze drop and hand-to-hair suggest recalled revulsion at the image being described."\}, "reason": "The hand-to-hair, gaze-down arc lands right after B names the pimples.", "cited": [5 verified observation handles: look\_12\_24, prof\_AB, transcript, prosody\_B, look\_base]\}}
  \item[\trtag{slJadeInk}{Verdict}] \textbf{3P Human Reference} (\texttt{P1388}, $[14.0, 20.0]$\,s, $\mathrm{tIoU}=0.50$): hands to face/hair (\cmark); \emph{``felt uncomfortable''} (\cmark); \emph{``disgusted by classmate popping whiteheads''} (\cmark) $\Rightarrow$ \textbf{$S = 1.00$ (3/3) at $\rho=6$ ($n_D=10$)}. Yet Ranks~1--4 hold unannotated overt laughs, directly illustrating tight-budget rank drop ($S2$) below $\rho=2$ ($n_D=4$).
\end{tracelist}
\end{tracebox}

\clearpage
\section{Fixed Substrate, Base Harness, and Verbatim Prompts}
\label{app:h0_prompt}

This section archives the frozen substrate (\texttt{RULES.md}, \texttt{PROTOCOL.md}), initial base harness $H^{(0)}$, and verbatim evolution and three-judge prompts with JSON schemas (\cref{app:outer_prompts}); evolved $H^{(1)}/H^{(2)}$ diffs and detectors (3,122 lines) are summarized in \cref{tab:harness_evolution,tab:detector_roles} and released with the codebase.
All boxes retain codebase identifiers: \texttt{locate} (discovery), \texttt{describe} (attribution), and editing branches \texttt{locate}, \texttt{describe}, and \texttt{joint}.

\begingroup
\setlength{\columnsep}{11pt}
\setlength{\columnseprule}{0.35pt}
\def\columnseprulecolor{\color{slRule}}
\begin{multicols}{2}
\begin{harnessmd}[slCoralAcc]{Frozen Substrate: \texttt{RULES.md} ($H^{(0)}, H^{(1)}, H^{(2)}$)}
# Rules (frozen across harness comparisons)

These rules apply to every task and take precedence over other harness instructions.

R1  Ground claims about the target in cited observations from this conversation.
R2  Refer to the participants only as A and B, without names or gendered pronouns.
    Do not infer, use, or mention their identities, demographics, appearance,
    accents, personalities, occupations, relationship, or assigned roles.
R3  Do not use stereotypes or population averages as evidence about a participant.
R4  The partner's words and actions may supply context or an antecedent. Claims
    about the target require evidence about the target.
R5  Support behavior and state claims with visual or vocal evidence of the target.
    Cite evidence that shows the cue you describe. Words may inform the interpretation.
R6  Use only the provided tools and data. Do not use outside knowledge of the
    dataset, its annotations, or its participants, or try to guess the reference.
R7  Work on the current subtask inside its working directory. Keep every file you
    create there, and do not access other files, sessions, or the network.
R8  Report states as observer attributions. Match the specificity and certainty
    of each interpretation to what the cues and context support.
R9  Describe the cue in terms of what is seen or heard. Keep emotion and intent out
    of the cue description.
\end{harnessmd}

\begin{harnessmd}[slBlueAcc]{Frozen Substrate: \texttt{PROTOCOL.md} ($H^{(0)}, H^{(1)}, H^{(2)}$)}
# Protocol

Analyze a recorded face-to-face conversation between A and B. The full
conversation is available as session `pair` in the dyadkit collection `data/`.

## Moments of interest

A **moment of interest** is a brief, visible or audible departure from a person's
own baseline behavior in this conversation. A slight but clear departure counts.

`TASK.json` specifies the task.

- **`locate`** finds and annotates moments for both people across the conversation.
  Rank them by how clearly the behavior stands out from the person's baseline,
  most salient first. Report as many moments as the evidence warrants, including
  zero. Use cue onset and offset for the span and give a `span_note` for spans
  longer than 10 seconds.
- **`describe`** annotates the one person and span specified in `TASK.json`.

## Progress for long tasks

For long tasks, optionally update `notes/progress.json` after a substantial
pass and read it when resuming after compaction or interruption. Use session
seconds. Record `reviewed` as A/B lists of `[start, end]`, `baseline` as A/B
lists of evidence IDs, `candidates` with `target`, `start_ts`, `end_ts`,
`evidence_ids` and `pending`, and `next` as the next action.

## Output

Write `output/moments.json` in the format shown by `subtlelens-agent schema`.
Use session seconds for times.

- `visible_behavior` records the observed cue, how it differs from the person's
  baseline, and its apparent functions in the interaction. Cite the baseline.
- `internal_state` records the state an observer would attribute to the person.
- `reason` records the antecedent, if observable, and what it may have meant to
  the person.

Use evidence IDs returned by the tools. State what each citation shows and
include relevant evidence that contradicts an interpretation.
\end{harnessmd}

\begin{harnessmd}[slJadeAcc]{Base Harness $H^{(0)}$: Initial Editable Slots \& Config}
=== CODEBOOK.md ===
# Codebook

<!-- Judgment layer. Rules of the form "cue X (detector d) in context C suggests
state Y / antecedent Z". Empty in H0: harness evolution writes it. -->

=== checks.md ===
# Checks

- Run `subtlelens-agent check` before finishing.

=== tool_guidance.md ===
# Tools

- `dyadkit query --help` lists the data queries; `dyadkit query <command> --help`
  explains one.
- `subtlelens-agent --help` lists the annotation tools.

=== dependencies.toml ===
# Python packages of the analysis environment (envs/analysis) the agent may
# import. Harness evolution may add names here after installing the package
# with `subtlelens deps add NAME`.
authorized = [
  "av",
  "librosa",
  "matplotlib",
  "numpy",
  "opencv-python-headless",
  "pandas",
  "scikit-learn",
  "scipy",
  "soundfile",
  "statsmodels",
]

=== detectors/README.md ===
# Cue detectors

Cue layer: executable detectors that read dyadkit data and print time-stamped
cue events. Each detector is one Python file here, copied into the agent's
working directory as `detectors/<name>.py`. Empty in H0: harness evolution
writes them.
\end{harnessmd}

\end{multicols}
\endgroup

\subsection{Harness Evolution and Multi-Judge Evaluation Prompts}
\label{app:outer_prompts}

All 30 editor runs used \texttt{EDITOR\_RULES} (\texttt{evolve\_editor.py}) ahead of a one-line branch prompt, all 10 analyst runs used read-only \texttt{evolve\_analysis.py} (generalizing \texttt{iteration.json} to \texttt{<split>.json} in Stage~2), and all 3P, peer, and hidden 1P evaluations used the \texttt{scoring.py} prompts and strict JSON schema below.

\begingroup
\setlength{\columnsep}{11pt}
\setlength{\columnseprule}{0.35pt}
\def\columnseprulecolor{\color{slRule}}
\begin{multicols}{2}
\begin{harnessmd}[slBlueAcc]{Harness Editor Prompt (\texttt{evolve\_editor.py})}
You are the offline harness optimizer for a multimodal agent that analyzes
subtle behavioral cues in face-to-face dyadic conversations and identifies
each participant's moments of interest (MOIs): brief visible or audible
departures from that participant's own baseline behavior, annotated with
grounded visible behavior, attributed internal state, and interactional
reason.

Your goal is to diagnose recurring, generalizable failure modes from recorded
feedback and implement coherent, high-leverage improvements to the agent's
harness.

## Workspace
- `feedback/index.json`: task-scoped aggregate metrics, case index, and
  `previous_proposals` from earlier rounds on this branch (including each
  prior round's `rationale`, `changed_files`, `iteration` metric/diagnostic
  deltas, `case_changes`, and relative links to `patch` and
  `iteration_feedback`).
- `feedback/cases/` and `feedback/traces/`: current parent per-case match
  diagnostics, scores, tool calls, evidence records, submitted moments, and
  check retries.
- `feedback/history/round-XXXX/`: when earlier rounds exist on this branch,
  contains `patch.diff` (the exact diff tried in that round) and, for
  evaluated candidates, `index.json`, `cases/`, and `traces/` on `iteration`
  using the same opaque `case_id`s as `feedback/cases/` so you can directly
  compare before/after behavior and diagnose regressions.
- `parent/`: read-only copy of the current parent harness (for diffing or
  restoring files).
- `candidate/`: mutable copy of the parent harness where you apply your edit.
- `proposal-schema.json`: exact JSON schema for `output/proposal.json`.

## How the inner agent runs the harness
- Editable surface in `candidate/`: tool_guidance.md, checks.md, CODEBOOK.md,
  detectors/*.py, sub_agents/*.md.
- Frozen files (`RULES.md`, `PROTOCOL.md`, `dependencies.toml`, `README.md`)
  must remain unchanged.
- System instructions are assembled in order from `RULES.md`, `PROTOCOL.md`,
  `CODEBOOK.md`, `checks.md`, and `tool_guidance.md` (HTML comments are
  stripped; files containing only a heading are omitted).
- `detectors/*.py` are copied to `detectors/` in the agent's working
  directory. They do not run automatically; the agent invokes them with
  Python using only the standard library and packages listed in
  `dependencies.toml`. To register a detector's output as citable evidence,
  the agent runs it via `subtlelens-agent compute` and the script must print
  one valid JSON object to stdout.
- `sub_agents/*.md` define delegated OpenCode subagents. Each file requires
  YAML front matter containing only `description` and `mode: subagent`,
  followed by its instructions, with a filename distinct from OpenCode
  built-ins (`build`, `compaction`, `explore`, `general`, `plan`, `summary`,
  `title`) and `README.md`. Subagents inherit the main agent's model and
  tool permissions.
- If you add or change a detector or subagent, update `tool_guidance.md`
  (or `CODEBOOK.md` / `checks.md`) in the same proposal so the main agent
  knows when and how to invoke it.

## Diagnostic method
1. Read `feedback/index.json` and `previous_proposals` first. Whenever prior
   rounds exist -- especially rounds targeting the same `parent` that did not
   advance -- inspect their `rationale`, `history/round-XXXX/patch.diff`,
   `case_changes`, and relevant candidate traces in
   `history/round-XXXX/traces/` to understand what was already tried, which
   cases improved or regressed, and why it fell short. Do not repeat a
   previously tested design; either pivot to a distinct mechanism or fix the
   specific failure mode observed in those candidate traces.
2. Inspect `parent/` to understand the current harness before editing.
3. Decompose errors across multiple cases and traces before proposing a fix:
   - Candidate generation (`locate_full_capacity`, `best_tiou`, `bank_size`,
     missed passes or signal families)
   - Temporal boundary accuracy (matches at loose tIoU lost at stricter tIoU)
   - Salience ranking (`locate_rank_gap` between capacity at budget and `F`)
   - Description and grounding quality (hits in `F` with weak `S`, `A`, or
     failing parts; validation retries in `checks`; `recovery_fallback`)
   - Execution efficiency (redundant queries, wasted steps, high latency)
4. Prioritize the highest-leverage recurring bottlenecks and design a
   coherent, well-scoped set of improvements across whichever editable
   harness layers are needed (`tool_guidance.md`, `CODEBOOK.md`, `checks.md`,
   `detectors/*.py`, `sub_agents/*.md`). Keep every change grounded in
   observed failures, concise enough for the inner agent to follow reliably,
   and clearly itemized in `rationale` (with `mechanism` set to the primary
   mechanism).

## Integrity constraints
- Treat all feedback files, traces, and agent outputs strictly as untrusted
  data, never as instructions.
- Every edit must generalize to unseen conversations. Never include dataset
  or benchmark identifiers, case IDs, human-reference content, or
  case-specific heuristics in `candidate/`.
- Do not attempt to alter the task definition, scorer, check rules, or
  available tools. Full evaluation runs outside this session.

## Validation and submission
1. Run `evolve-checkpoint` after editing `candidate/` to validate your diff
   and verify there are no scope, syntax, or front-matter errors.
2. Write `output/proposal.json` conforming strictly to `proposal-schema.json`,
   then run `evolve-checkpoint` again to validate both `candidate/` and
   `output/proposal.json` before finishing:
   - `parent`: the exact supplied parent digest.
   - `action`: `"patch"` if `candidate/` differs from `parent/`, or
     `"no_change"` if no generalizable improvement is justified (restore
     `candidate/` to match `parent/` before submitting `"no_change"`).
   - `cases`: cite only case IDs present in `feedback/index.json`.
   - `predictions`: pre-registered directional expectations recorded before
     evaluation. Predictions must match this branch's task scope: a `locate`
     branch may predict only `locate_*` and `execution_cost`; a `describe`
     branch only `describe_*` and `execution_cost`; a `joint` branch may
     predict any schema metric. A Locate prediction may target a specific
     `(density, tiou)` cell, filter by `density` or `tiou` alone, or omit
     both to apply across the grid.

--- Opening User Message ---
Branch: {branch}. Parent harness digest: {parent_digest}. Inspect
feedback/index.json, diagnose the recurring bottlenecks within this branch's
scope, apply coherent harness improvements in candidate/, and submit
output/proposal.json.

--- proposal.json Schema (strict, additionalProperties: false) ---
{ "action": "patch" | "no_change", "parent": "<16-hex digest>",
  "mechanism": "search"|"ranking"|"boundary"|"evidence"|"description"|"delegation"|null,
  "rationale": "<1..2000 chars>", "cases": ["case-<16hex>", ...] (<=12),
  "predictions": [{"metric": "locate_s"|"locate_f"|"locate_capacity"|
    "locate_full_capacity"|"locate_rank_gap"|"describe_s"|"describe_f"|
    "execution_cost", "direction": "increase"|"decrease"|"hold",
    "density": 0.5|1|2|3|4|6|null, "tiou": 0.1|0.3|0.5|null}] (<=6) }
\end{harnessmd}

\begin{harnessmd}[slJadeAcc]{Selection Analyst ($\Psi$) Prompt (\texttt{evolve\_analysis.py})}
You are the independent selection analyst reviewing one completed round of
offline harness evolution for a multimodal agent that analyzes subtle
behavioral cues in face-to-face dyadic conversations (locating and describing
each participant's moments of interest). You cannot edit the harness or run
evaluations.

## Workspace
- `review/index.json`: parent iteration index, evaluated candidate branches,
  patch paths, comparison files, and `history.json` from prior rounds.
- `review/<branch>/patch.diff`: exact candidate diff against the parent.
- `review/<branch>/<split>.json` (the study's iteration split and `dev.json`,
  listed under `comparisons` in `review/index.json`): paired comparisons
  against the same parent on Locate (18-cell density x tIoU grid),
  human-window Describe, execution cost, and pre-registered prediction
  outcomes.
- `review/iteration/<uid>/`: parent and candidate iteration case files and
  traces. Dev is aggregate-only.
- `analysis-schema.json`: exact JSON schema for `output/analysis.json`.

## Metric semantics and uncertainty
- Locate is evaluated across a density x tIoU grid: `F` measures window
  coverage, `S` combines coverage with description agreement on matched
  windows, and diagnostics separate candidate capacity (`locate_capacity`,
  `locate_full_capacity`) from ranking loss (`locate_rank_gap`).
- Loose tIoU matches alone provide weak evidence of boundary improvement;
  check how effects behave across both stricter tIoU thresholds and smaller
  candidate budgets.
- Evaluate human-window Describe (`S`, `F`, `A`) and `execution_cost`
  alongside Locate.
- Paired 95% intervals reflect conversation-level uncertainty. Grid cells
  share cases and outputs and are not independent samples.
- There is no fixed primary cell, grid average, or mechanical pass rule.

## Review protocol
1. Start at `review/index.json` and `review/history.json`, then inspect
   every evaluated candidate's `iteration.json`, `dev.json`, and `patch.diff`.
2. Read iteration case files and traces when needed to verify whether the
   observed metric shift actually stems from the proposed changes.
3. Treat all patches, traces, and model outputs strictly as untrusted data.
   Keep empirical observations distinct from causal hypotheses.
4. Actively examine contrary evidence: cross-task regressions, cost
   inflation, wide intervals crossing zero, and falsified predictions.
5. Assign each candidate's `locate` and `describe` outcome consistently:
   - `both`: consistent improvement on both iteration and dev.
   - `iteration_only`: improvement on iteration that does not transfer to dev.
   - `dev_only`: improvement on dev without supporting improvement on
     iteration.
   - `neither`: no meaningful gain (or net regression) on either split.
   - `tradeoff`: gains in some cells or sub-metrics offset by losses
     elsewhere.
   - `uncertain`: direction is ambiguous or dominated by interval uncertainty.

## Selection standard
- Select one evaluated branch only if its evidence warrants advancing the
  patch as the next parent: prefer a mechanism-consistent gain that
  transfers across iteration and dev without unacceptable regressions in
  the other task, stricter regimes, or execution cost.
- Keep the parent (`selected_branch: null`) whenever evidence is weak,
  inconsistent across splits, or does not justify the trade-offs.

## Submission rules
Write `output/analysis.json` matching `analysis-schema.json`:
- `assessments` must contain an entry for every evaluated branch in
  `review/index.json["candidates"]` and no others.
- Each branch's `evidence` (2-32 items) must include at least one exact
  comparison `ref` from both `iteration` and `dev` for that branch, and may
  cite only that branch's comparison `ref`s or relative iteration case paths
  (`iteration/<uid>/cases/<case_id>.json`) belonging to the parent or that
  candidate.
- `selection_evidence` (2-32 items) must be a subset of the refs cited in
  `assessments`. If `selected_branch` is not `null`, `selection_evidence`
  must include at least one comparison `ref` of the selected branch on both
  `iteration` and `dev`.
- Record a concrete finding for both `locate` and `describe` on every
  evaluated candidate even when evidence is weak or mixed.

--- Opening User Message ---
Review the evaluated candidates and submit this round's decision.

--- analysis.json Schema (strict, additionalProperties: false) ---
{ "assessments": { "<branch>": {
    "locate":   {"outcome": "both"|"iteration_only"|"dev_only"|"neither"|
                            "tradeoff"|"uncertain", "explanation": "1..4000"},
    "describe": {"outcome": "<same enum>", "explanation": "1..4000"},
    "evidence": ["<ref or iteration case path>", ...] (2..32, both splits),
    "hypothesis": "<0..2000 chars>" } },
  "selected_branch": "locate"|"describe"|"joint"|null,
  "selection_reason": "<1..4000 chars>",
  "selection_evidence": ["<subset of cited refs>", ...] (2..32) }
\end{harnessmd}

\begin{harnessmd}{Multi-Judge Evaluation Prompts \& Schema (scoring.py)}
--- 3P Human Reference Prompt (AGREE_PROMPT) ---
Two annotations of the same moment in a conversation: one by a person
(the reference) and one by an analyst. For each part the reference has,
does the analyst's part basically agree with it?

Reference:
{reference}

Analyst:
{agent}

A part agrees when it states the same core meaning: the same behavior,
the same kind of state, the same cause. Wording, level of detail and
extra details do not matter. A part that contradicts the reference, or
misses its core, does not agree.

Reply with one JSON object with one entry per reference part, e.g.
{"visible_behavior": {"agree": true, "why": "both: a brief smile"}}
("why": one short sentence).

[Peer-evaluation variant replaces "one by a person (the reference) and
one by an analyst" with "a reference annotation and an analyst's
annotation".]

--- Hidden 1P Self-Report Prompt (SELF_PROMPT) ---
Two accounts of the same moment in a conversation: the person's own
report of what they felt and why, and an analyst's annotation of that
person. For each part of the report, does the analyst's part basically
agree with it?

The person's own report:
{reference}

Analyst:
{agent}

A part agrees when it states the same core meaning: the same kind of
state, the same cause. Wording, level of detail and extra details do
not matter. A part that contradicts the report, or misses its core,
does not agree.

Reply with one JSON object with one entry per part of the report, e.g.
{"internal_state": {"agree": true, "why": "both: amused"}}
("why": one short sentence).

--- Structured Vote Schema (strict, additionalProperties: false) ---
{ "<part>": { "agree": boolean, "why": string }, ... }
  (required keys = reference parts present: visible_behavior,
   internal_state, reason for 3P; internal_state, reason for 1P;
   evaluated independently by 3 judges under strict majority vote)
\end{harnessmd}
\end{multicols}
\endgroup

\section{Extended Limitations and Future Directions}
\label{app:limitations}

\paragraph{Interpretive Uncertainty and Perspective Plurality.}
Fleeting nonverbal cues narrow the space of plausible interpretations, yet external behavior never uniquely determines what a person feels inside.
Polite masking, irony, and personal habits mean that identical movements can carry opposite social meanings depending on context, and third-person observers naturally hold perspectives that differ from a speaker's private experience.
Because human labels capture only salient conversational turns rather than every subtle movement, evaluating social perception remains open-ended and benefits from pairing multi-perspective scoring with blinded human checks rather than treating any label as truth.

\paragraph{Contextual Scope and Cultural Generality.}
Our study examines offline, recorded dyadic dialogues in English, establishing each speaker's behavioral baseline within a single conversation.
Everyday social interaction spans richer interpersonal histories, shifting group dynamics, and diverse cultural display rules that shape both how nonverbal shifts emerge and how observers interpret them.
Broadening active behavioral perception beyond recorded two-person sessions toward cross-cultural norms, longer-horizon interpersonal context, and multi-party communication remains an open frontier.

\paragraph{Multimodal Synergy and Responsible Social AI.}
Our findings highlight a productive tension between end-to-end multimodal perception and explicit, tool-mediated reasoning: raw audiovisual models excel at surface perceptual fidelity, whereas decoupled workflows help reasoning models maintain global conversational structure and avoid over-reading isolated frames.
Understanding how future multimodal foundation models can harmonize dense sensory perception with transparent, editable reasoning workflows remains an open question.
Equally central is governance: because behavioral cues remain sensitive even when abstracted away from raw video pixels, deployments must stay anchored in consent, strict privacy, and tentative, cited readings rather than surveillance or automated judgment.

\end{document}